\documentclass[10pt,twocolumn,letterpaper]{article}
\usepackage[pagenumbers]{cvpr}
\usepackage{amsmath,amssymb,amsthm,booktabs,tabularx,xcolor,microtype,graphicx}
\usepackage{colortbl,placeins,float,tikz,capt-of}
\usetikzlibrary{positioning,arrows.meta}
\definecolor{oursgray}{gray}{0.94}
\definecolor{gain}{RGB}{0,135,75}\definecolor{loss}{RGB}{190,45,45}\definecolor{neutral}{gray}{0.4}

\newsavebox{\mainresultbox}
\newcommand{\fitmaintable}[1]{\sbox{\mainresultbox}{#1}\ifdim\wd\mainresultbox>\textwidth\resizebox{\textwidth}{!}{\usebox{\mainresultbox}}\else\usebox{\mainresultbox}\fi}
\usepackage[colorlinks,allcolors=blue!55!black]{hyperref}
\newtheorem{proposition}{Proposition}

\title{GeoPilot: Pretrained Geometry Transformers as Endpoint Predictors\\for Iterative 3D Reconstruction}
\author{\resizebox{.97\textwidth}{!}{\large
  Qianliang Wu$^{1}$\quad Yaqing Ding$^{2}$\quad Guofeng Mei$^{3}$\quad
  Guangwei Gao$^{4}$\quad Weiping Ding$^{1}$\quad Hengrong Ju$^{1}$\quad Jianjun Qian$^{4}$}\\[4pt]
\resizebox{.97\textwidth}{!}{\small
  $^{1}$Nantong University\quad $^{2}$Southeast University\quad
  $^{3}$Fondazione Bruno Kessler (FBK)\quad $^{4}$Nanjing University of Science and Technology}}
\hypersetup{pdftitle={GeoPilot: Pretrained Geometry Transformers as Endpoint Predictors for Iterative 3D Reconstruction},pdfauthor={Qianliang Wu, Yaqing Ding, Guofeng Mei, Guangwei Gao, Weiping Ding, Hengrong Ju, Jianjun Qian}}
\begin{document}
\makeatletter
\let\SupplementTitle\@title
\let\SupplementAuthors\@author
\makeatother
\raggedbottom
\twocolumn[{
\renewcommand{\twocolumn}[1][]{#1}
\maketitle
\vspace{-12pt}
\begingroup\centering
\includegraphics[width=.95\textwidth]{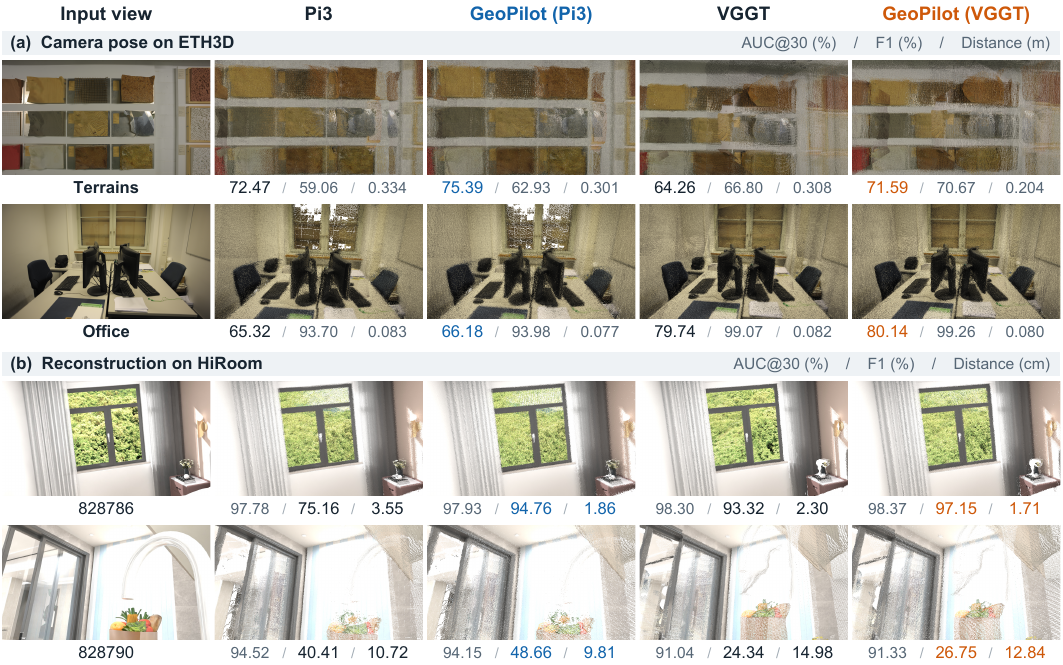}
\captionof{figure}{\textbf{Camera pose and reconstruction with GeoPilot.} Each row shows the same view across methods. GeoPilot uses uniform Euler (NFE=3).}
\label{fig:teaser}
\par\endgroup

\vspace{4pt}
}]
\begin{abstract}
\setlength{\baselineskip}{10.8pt}
Pretrained geometry transformers learn strong geometric priors for estimating camera poses and scene geometry from multiple images in a single forward pass. Can these same priors guide iterative refinement of the reconstruction? We introduce \textbf{GeoPilot}, which turns a frozen geometry transformer into a camera pose endpoint predictor. At each iteration, we use the current poses to transform local point maps into a common coordinate frame. We encode the resulting 3D coordinates as additional rotations in the positional encoding of cross-view attention. Given the images and this geometric feedback, the transformer predicts target poses. A separate sampler updates the current poses using these predictions. We analyze how geometric feedback and successive endpoint predictions affect pose refinement. We evaluate camera pose and reconstruction with Pi3 and VGGT and study where to apply feedback. With Pi3, we compare seven deterministic and stochastic samplers on uniform and nonuniform time grids and vary the number of predictor calls. Different trajectories can change later predictions for the same images and weights. With Pi3 and Euler, geometric feedback raises mean reconstruction F1 on HiRoom and ETH3D, while camera AUC@3 decreases on ETH3D. These findings suggest that pretrained geometry transformers can serve as endpoint predictors for iterative reconstruction without additional training.
\par\end{abstract}

\section{Introduction}
Pretrained geometry transformers have learned rich 3D geometric priors from large-scale training. Models such as Pi3~\cite{wang2025pi3}, VGGT~\cite{wang2025vggt}, DA3~\cite{he2025da3}, and VGGT-\(\Omega\)~\cite{chen2026omega} can estimate camera poses and scene geometry from multiple images in a single forward pass. The resulting camera poses provide a natural starting point for further refinement. We can search for camera poses that better align the reconstructed surfaces across views. This search takes place on a product of $\mathrm{SE}(3)$ manifolds. A key question is how to use the geometric priors already learned by these models to guide this search.

One way to guide this search is to predict a target at each iteration and use it to determine the update direction. This idea has been explored in point cloud registration. Diff-Reg~\cite{wu2024diffreg} and BridgeMatch~\cite{wu2026bridgematch} use geometry derived from the current correspondence estimates to guide refinement. In particular, BridgeMatch predicts the target matching matrix and derives iterative updates from this prediction. For multi-view reconstruction, we seek an endpoint predictor that estimates target camera poses from the images and the current reconstruction. PoseDiffusion~\cite{wang2023posediffusion}, for example, trains a network to recover camera parameters from noisy estimates and images. \emph{Can we turn a pretrained geometry transformer into such an endpoint predictor without additional training?}

We introduce GeoPilot, a training-free approach that turns pretrained geometry transformers into endpoint predictors for iterative reconstruction. \textbf{Our key observation is that the geometric priors learned for single-pass reconstruction can also guide iterative pose refinement when the model is given its current geometric estimate.} We encode the geometry of the current reconstruction into the positional embeddings of the transformer. This allows the original prediction heads to estimate target camera poses conditioned on both the images and the current geometry. The resulting endpoint predictor can be used with different deterministic and stochastic samplers without modifying the pretrained weights.

Consider two patches in different views of the same surface. Updating the camera poses can move their reconstructed points closer together or farther apart, yet their 2D image coordinates stay fixed. WorldRoPE~\cite{kim2026worldrope} builds positional embeddings from predicted geometry, and RayTun3R~\cite{sinitsyn2026raytun3r} adapts positional encodings in pretrained transformers. Inspired by these methods, we use the current poses to transform local point maps into a common frame. We encode the resulting 3D patch coordinates as additional rotations in cross-view attention. This lets the transformer use the relative positions of the patches in 3D while retaining its original 2D encoding.

Given the predicted targets, a sampler updates the camera poses. We then recompute the 3D patch coordinates for the next prediction. Separating these two operations lets us use the same frozen predictor with different deterministic and stochastic samplers and choose the time grid independently of the network.

How can the choice of sampler affect reconstruction if the predictor stays fixed? Two samplers can make different first updates from the same prediction. The next call then sees different geometry and may predict different targets. For Euler updates, we separate the motion toward the current target from the change in the target predicted at the next call. For a Brownian bridge, we also derive the variance introduced by a single step with the target held fixed.

We evaluate camera poses in static and dynamic scenes and reconstruction in static scenes. We test how Pi3 responds to pose perturbations and to geometry assigned to the wrong views. We study where to introduce feedback in Pi3 and VGGT and whether it complements the internal feature updates of LoopVGGT. With Pi3, we compare seven samplers on uniform and nonuniform grids and vary the number of predictor calls. The preferred sampler and grid depend on the dataset and metric.

Our contributions are as follows.
\begin{itemize}
\item We turn a pretrained geometry transformer into a pose endpoint predictor without additional training. We encode the current reconstruction in cross-view attention through 3D rotary increments, keeping the original weights and prediction heads.
\item We separate endpoint prediction from pose updates. This allows deterministic and stochastic samplers to use the same frozen predictor and lets us vary the time grid independently of the network.
\item We analyze how a changing target affects Euler refinement and derive the variance of a Brownian bridge step with a fixed target. We trace successive predictions in Pi3 and test how the choice of feedback layers affects pose and reconstruction accuracy in Pi3 and VGGT.
\end{itemize}

\section{Related Work}
\paragraph{Feed-forward visual geometry.}
DUSt3R~\cite{wang2024dust3r} predicts point maps for image pairs and aligns them in a common frame. MASt3R~\cite{leroy2024mast3r} adds dense descriptors and a matching objective. VGGT~\cite{wang2025vggt}, Pi3~\cite{wang2025pi3}, DA3~\cite{he2025da3}, and VGGT-$\Omega$~\cite{chen2026omega} estimate camera poses and scene geometry from multiple views. MapAnything~\cite{keetha2026mapanything} and Pi3X~\cite{pi3xRepository} can also take geometric inputs such as poses or depth. In GeoPilot, the model itself supplies the geometry for the next pass. We use the original Pi3 and VGGT checkpoints and retain their prediction heads.

\paragraph{Geometry-conditioned positional encoding.}
Rotary position embeddings~\cite{su2021roformer} encode relative positions through rotations of queries and keys. For multi-view attention, PRoPE~\cite{li2025prope} encodes the relative geometry of camera frustums using both intrinsics and extrinsics. WorldRoPE~\cite{kim2026worldrope} models several possible 3D locations for each patch and projects them into the query view at each layer. RayTun3R~\cite{sinitsyn2026raytun3r} learns corrections to positional encodings to adapt pretrained models to new camera geometries. GeoPilot recomputes one 3D position per valid patch between forward passes. These positions depend on the current pose estimates and modify cross-view attention without learning an adapter.

\paragraph{Learned iterative reconstruction.}
D\'ej\`a View~\cite{burzio2026dejaview} trains a shared transformer block to refine features recurrently. Solv3R~\cite{kwak2026solv3r} learns to update a reconstruction as new views arrive. LoopMap~\cite{pan2026loopmap} reintroduces the image features at each iteration and trains at varying loop depths. LoopViM~\cite{chen2026loopvim} exchanges information between a compact memory and dense features. In GeoPilot, the state passed between calls consists of camera poses and local point maps. We keep the transformer weights fixed throughout refinement.

\paragraph{Training-free transformer iteration.}
LoopVGGT~\cite{liu2026loopvggt} repeats a window of transformer layers and updates the features within a forward pass. GeoPilot updates camera poses between passes. The poses determine where the local points lie in a common frame and thus change the positional encoding at the next pass. The two operations can be combined by repeating the same layer window during initialization and each endpoint prediction.

\paragraph{Geometric refinement.}
Keystone~\cite{aung2026keystone} refines an initial reconstruction through triangulation, track refinement, and bundle adjustment. PointVGGT~\cite{jiang2026pointvggt} uses depth measurements to establish metric scale and refines camera poses by motion-only bundle adjustment on cross-view correspondences. GeoPilot uses the current poses to place predicted points in a common frame. The resulting coordinates condition the transformer, whose pose head supplies the target for each update.

\paragraph{Generative camera pose estimation.}
PoseDiffusion~\cite{wang2023posediffusion} models camera parameters conditioned on images and can use epipolar constraints during denoising. Ray Diffusion~\cite{zhang2024raydiffusion} represents each camera as a bundle of rays and denoises the rays jointly. PoseFM~\cite{kuczkowski2026posefm} learns a flow for relative poses between consecutive frames, while QuacamFM~\cite{tran2026quacamfm} keeps rotations on the unit quaternion sphere during multi-view pose estimation. GenSfM~\cite{duan2026gensfm} jointly denoises an object shape representation and per-view pose latents. GeoPilot starts from a feed-forward reconstruction and uses the original pose head to predict successive targets without training a camera denoiser.

\paragraph{Endpoint-guided updates.}
Diff-Reg~\cite{wu2024diffreg} and BridgeMatch~\cite{wu2026bridgematch} use the current correspondence geometry to refine a matching matrix. FUSER-DF~\cite{jiang2025fuser} builds a denoiser from a multi-view point cloud registration model to refine a set of rigid poses. We study whether a frozen image-based reconstruction model can supply the pose predictions needed by different samplers. Flow matching~\cite{lipman2023fm} learns a velocity field along prescribed paths. For our Euler update, we compute the direction from the current pose to the predicted endpoint. We also adapt DDIM~\cite{song2021ddim}, RES2~\cite{zhang2023res}, UniPC~\cite{zhao2023unipc}, DPM-Solver++~\cite{lu2022dpmpp}, and SA-Solver~\cite{xue2023sa} to use pose endpoints in coordinates relative to the initial cameras.

\section{Method}
\label{sec:method}
\begin{figure*}[t]
\centering
\includegraphics[width=\linewidth]{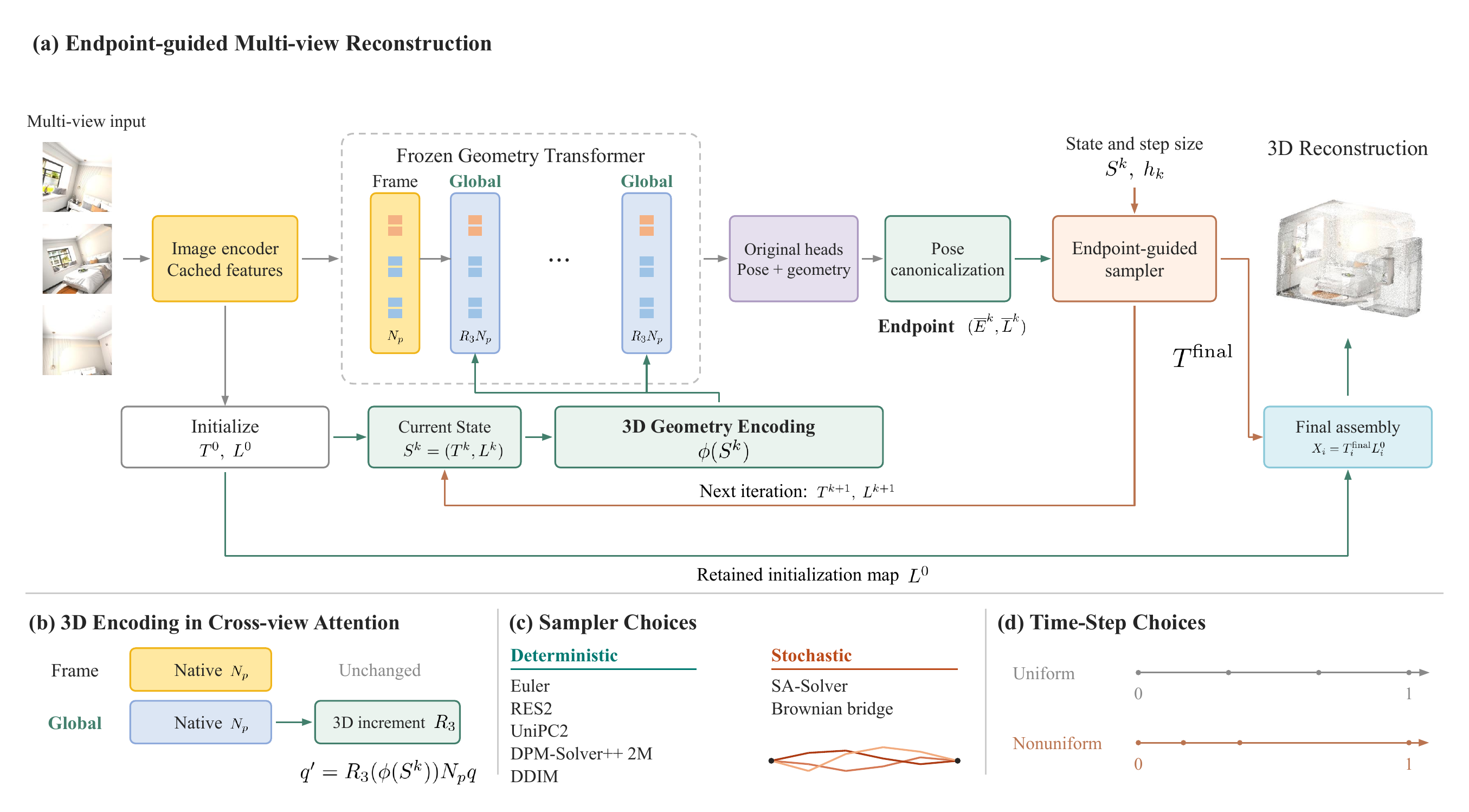}
\caption{GeoPilot with Pi3. Each update changes the poses and local maps used for feedback. The final poses place the initial maps in a common frame.}
\label{fig:framework}
\end{figure*}

GeoPilot alternates between predicting target poses and updating the current poses (Fig.~\ref{fig:framework}). We describe the method for Pi3. The image features stay fixed throughout refinement. The 3D coordinates supplied to attention change as we update the camera poses and local point maps.

\subsection{Overview and State Representation}
\label{sec:overview}
Given images $I=\{I_i\}_{i=1}^V$, we reconstruct camera-to-world poses $T_i$ and camera-local point maps $L_i$. Their common-frame points are $X_i=T_iL_i$, with homogeneous coordinates understood. 

A native pass produces camera-to-world poses $\widetilde T_i^0$, camera-local point maps $L_i^0$, and confidence maps. For Pi3, we cache the encoder output $F(I)$. We express poses relative to the first camera:
\begin{equation}
T_i^0=(\widetilde T_1^0)^{-1}\widetilde T_i^0.
\label{eq:canonical}
\end{equation}
The iterative state is $S^k=\{T_i^k,L_i^k\}_i$, where $T_i^k=(R_i^k,a_i^k)$. Canonicalization gives all poses the same first-camera reference frame; the point maps remain in their individual camera frames.

Each iteration consists of endpoint prediction and state update (Fig.~\ref{fig:framework}):
\begin{align}
(\overline E^k,\overline L^k)&=\mathcal D_\theta(F(I),S^k),\label{eq:interface_predictor}\\
S^{k+1}&=\mathcal U(S^k,\overline E^k,\overline L^k,
\mathcal H_k,h_k,\varepsilon_k).\label{eq:interface_sampler}
\end{align}
The predictor $\mathcal D_\theta$ encodes the current geometry, runs the pretrained transformer and its heads, and expresses the predicted poses in the first camera's frame. Time enters through the sampler. The update $\mathcal U$ uses the step size $h_k$, the prediction history $\mathcal H_k$ when needed, and a random increment $\varepsilon_k$ for stochastic methods.

We keep two sets of maps. The initial maps $L^0$ set the normalization and supply the points for final reconstruction. The current maps $L^k$ supply the 3D encoding. After each accepted Pi3 update, the predicted maps $\overline L^k$ replace the current maps. The image features and model weights stay fixed.

We count each full pass through the geometry transformer as one endpoint evaluation (NFE), including intermediate stages and the final readout. We count initialization separately.

\subsection{Geometry-Conditioned Endpoint Prediction}
\label{sec:predictor}
The same image patch has a fixed 2D location across calls. Its 3D position in the common frame depends on the current camera pose and local point map. We use this distinction to update cross-view attention while preserving the original within-frame encoding.

\paragraph{Patch coordinates in a common frame.}
We assign each image token a 3D point in the shared frame. Let $\mathcal P_p$ denote the pixels of patch $p$ on the preprocessed image grid, and let $v_{iu}^k$ indicate a finite local coordinate. We pool valid coordinates within each patch and transform them with the current pose:
\begin{align}
\ell_{ip}^k&=\frac{\sum_{u\in\mathcal P_p}v_{iu}^k L_{iu}^k}
{\sum_{u\in\mathcal P_p}v_{iu}^k},\\
x_{ip}^k&=R_i^k\ell_{ip}^k+a_i^k.
\end{align}
Patches with no valid pixels keep their native positional operation. Pooling uses the native patch size and token order, so each geometric coordinate corresponds to the correct image token.

We use a fixed normalization so that coordinate changes across calls reflect the geometric state. A coordinate-wise median $c_0$ and median radius $s_0$ are computed from the valid initial common-frame patch points. Attention receives
\begin{equation}
z_{ip}^k=(x_{ip}^k-c_0)/s_0.
\label{eq:coords}
\end{equation}
The center and radius are shared by all views and retained across calls.

\paragraph{3D rotary encoding in cross-view attention.}
We add geometric phases while retaining the native positional operation. Each backbone's rotation planes and frequencies $\omega_j$ are reused. Planes are sorted by decreasing frequency, with stable ties, and assigned cyclically to axes $a_j\in\{x,y,z\}$. The added phase on plane $j$ is
\begin{equation}
\phi_{ip,j}^k=\lambda m_0\omega_j z_{ip,a_j}^k.
\label{eq:phase}
\end{equation}
We calibrate $m_0$ once, using neighboring patches in the initial reconstruction. It matches a typical 3D phase difference to the native phase difference for a 2D patch step. We then apply the strength $\lambda=0.05$. With calibration disabled, $m_0=1$ and we normalize coordinates using Eq.~\eqref{eq:coords}.

Let $N_p$ denote the native positional operator at an adapted attention site. For each query and key, we apply
\begin{equation}
q'_{ip}=R_3(\phi_{ip}^k)N_p q_{ip},\qquad
\kappa'_{ip}=R_3(\phi_{ip}^k)N_p\kappa_{ip}.
\label{eq:rotation}
\end{equation}
Here $\kappa$ denotes a key vector. In Pi3, $N_p$ is its original 2D RoPE, and the increment is applied only to global decoder blocks. Within-frame attention, special tokens, and prediction-head positional operations retain their native behavior. This composition keeps the native rotation at full strength and adds a geometry-dependent phase. The composition changes relative attention phases and preserves query and key norms in exact arithmetic.

\paragraph{Endpoint prediction.}
For Pi3, each call runs the complete decoder and original heads from cached image features:
\begin{equation}
(\widetilde E^k,\widehat L^k)=D_\theta(F(I);\{z_{ip}^k\}).
\end{equation}
We first canonicalize the raw pose endpoint,
$E_i^{k,\mathrm{raw}}=(\widetilde E_1^k)^{-1}\widetilde E_i^k$.
This fixes the rigid reference frame. The predictor returns
\begin{equation}
\overline E_i^k=E_i^{k,\mathrm{raw}},\qquad
\overline L_i^k=\widehat L_i^k.
\label{eq:main_endpoint}
\end{equation}
Here $\widehat L^k$ is the raw local-map prediction and $\overline L^k$ is the map returned by the endpoint interface; they are identical in the main configuration. The sampler receives $\overline E^k$ in the first-camera reference frame and $\overline L^k$ in camera-local coordinates. Pose updating and local-map feedback are specified next.

\paragraph{Geometry outputs across backbones.}
Pi3 predicts camera-local point maps directly. For VGGT, we back-project the initial depth using the predicted intrinsics and retain these local maps throughout refinement. Both models recompute the common-frame patch coordinates with the current poses. Only Pi3 refreshes the local maps after each accepted update in our main experiments.

\subsection{Endpoint-Guided Pose Updates}
\label{sec:sampling}
The pose head supplies a target for each camera. Direct replacement sets the current pose to that target. A sampler can instead use several predictions or add a random increment before the next call. We first specify the pose coordinates used by each rule.

\paragraph{Pose coordinates.}
Body Euler updates each pose directly on $\mathrm{SE}(3)$. The other six samplers express poses relative to their initial estimates in a fixed tangent space. We map each updated pose back to $\mathrm{SE}(3)$ before computing the next geometric input.

Body-frame Euler computes the displacement from the current pose to its predicted endpoint:
\begin{align}
\xi_i^k&=\frac{\operatorname{Log}((T_i^k)^{-1}\overline E_i^k)}{1-t_k},\\
T_i^{k+1}&=T_i^k\operatorname{Exp}\!\left(\alpha_k\operatorname{Log}((T_i^k)^{-1}\overline E_i^k)\right),
\quad\alpha_k=\frac{h_k}{1-t_k}.\label{eq:update}
\end{align}
The coupled $\mathrm{SE}(3)$ exponential includes the translation Jacobian.

In the fixed initial chart, write
\begin{equation}
T_i=T_i^0\operatorname{Exp}(s_0u_{i,\mathrm{tr}},u_{i,\mathrm{rot}}).
\label{eq:chart}
\end{equation}
The chart coordinate is $u_i\in\mathbb R^6$; $s_0$ fixes translation units. The predicted endpoint in this chart is $D_i$. Camera 1 has zero coordinates throughout. The chart uses a consistent rotation-logarithm branch, with an explicit check at its boundary. Chart Euler uses these same coordinates; body Euler applies the group update in Eq.~\eqref{eq:update}.

\paragraph{Deterministic endpoint updates.}
The endpoint field in bridge time is $du/dt=(D-u)/(1-t)$. With $\tau=-\log(1-t)$, it becomes
\begin{equation}
\frac{du}{d\tau}=D-u,\qquad
u_{+}=e^{-q}u+\int_0^q e^{-(q-s)}D(\tau+s)\,ds,
\label{eq:exponential_integral}
\end{equation}
where $q=\tau_+-\tau$. RES2, DPM-Solver++ 2M, and UniPC2 differ in how they approximate the integral from the available endpoint predictions.

\textbf{Euler} holds the endpoint fixed, giving $u_+=e^{-q}u+(1-e^{-q})D$. This equals endpoint Euler in $t$. \textbf{RES2} evaluates an intermediate endpoint within the interval. \textbf{DPM-Solver++ 2M} extrapolates from two endpoint predictions. \textbf{UniPC2} uses previous endpoints for prediction and the next available endpoint for correction. Their coefficients use the actual log-time nodes, including on nonuniform grids. Warm-up and fallback updates are included in the measured NFE.

Deterministic DDIM~\cite{song2021ddim} uses the same pose endpoint with a different update. It decomposes the current pose coordinates into a scaled endpoint and a residual, then recombines them with the coefficients at the next time (Appendix~\ref{app:solvers}).

\paragraph{Stochastic endpoint updates.}
The stochastic variants use the same endpoint interface. Let $S$ be diagonal, with separate translation and rotation noise units. The endpoint-guided Brownian bridge uses
\begin{equation}
du=\frac{D-u}{1-t}\,dt+S\,dW_t.
\label{eq:brownian}
\end{equation}
Holding $D$ fixed over an interval with $0<h<1-t$ gives
\begin{align}
u_+&=(1-\alpha)u+\alpha D+\epsilon,\\
\epsilon&\sim\mathcal N\!\left(0,
\frac{h(1-t-h)}{1-t}SS^\top\right).
\label{eq:brownian_transition}
\end{align}
The endpoint is refreshed at the next call. The drift uses the pose endpoint, and the stochastic increment is sampled analytically.

The SA-Solver adaptation uses $\sigma(\tau)=e^{-\tau}$ and a variance-control parameter $\eta$:
\begin{equation}
du=(1+\eta^2)(D-u)\,d\tau+\sqrt{2}\eta\sigma(\tau)S\,dW_\tau.
\label{eq:sa}
\end{equation}
We use its exponential predictor--corrector with the same random increment in the two updates. Both stochastic rules operate in the fixed pose chart.

\paragraph{Local-map feedback.}
In the main Pi3 configuration, an accepted pose update is followed by replacement of the feedback map:
\begin{equation}
L_i^{k+1}=\overline L_i^k.\label{eq:point_default}
\end{equation}
Optional interpolation instead uses
\begin{equation}
L_i^{k+1}=(1-\alpha_k)L_i^k+\alpha_k\overline L_i^k
\label{eq:point_optional}
\end{equation}
on jointly finite pixels. Within a two-stage RES update, both calls use the incoming local map; the accepted stage endpoint supplies the next map. Fixed-map configurations retain $L^0$ for conditioning. In either case, the current sampler pose transforms the feedback map when constructing the next 3D encoding. We select the map for final reconstruction independently of the feedback map.

\subsection{Time Allocation and Reconstruction}
\label{sec:time_readout}
With the predictor and update rule fixed, the time grid determines the update intervals. After the terminal endpoint call, the final poses place the selected local maps in a common frame.

\paragraph{Uniform and nonuniform time grids.}

For $M$ macro intervals including the terminal readout interval, uniform sampling uses $t_j=j/M$. Our backloaded grid uses
\begin{equation}
h_j=\begin{cases}
(1-t_j)/(2(M-j)),&j<M-1,\\
1-t_j,&j=M-1.
\end{cases}\label{eq:schedule}
\end{equation}
The backloaded grid takes smaller steps early and reserves a larger interval for the final readout. Each sampler makes its last prediction at $t_k<1$ and returns the canonicalized endpoint $T_i^{\rm final}=\overline E_i^k$. For body Euler, we evaluate Eq.~\eqref{eq:update} with $h_k=1-t_k$. This gives $\alpha_k=1$, so the update equals the predicted endpoint in exact arithmetic. We count calls and updates separately because a second-order RES2 update uses two calls.

\paragraph{Final reconstruction.} The configuration in Fig.~\ref{fig:framework} combines the final poses with the retained initialization map, $X_i=T_i^{\rm final}L_i^0$. Other readouts can use the final endpoint map.

\section{Analysis of Endpoint Updates}
\label{sec:theory}
Two Euler trajectories can start from the same poses and receive the same first prediction. When can their final poses differ? We first consider a fixed target, then allow the target to change as the transformer receives new geometry. For a Brownian bridge, we also quantify the variance introduced by a single random increment with the target held fixed.

\subsection{Fixed and Changing Pose Endpoints}
\begin{proposition}[Contraction toward a fixed endpoint]
\label{prop:contraction}
Let $E\in\mathrm{SE}(3)$ be fixed, $\zeta=\operatorname{Log}(T^{-1}E)$, and $T^+=T\operatorname{Exp}(\alpha\zeta)$, with $0\leq\alpha\leq1$. On a consistent logarithm branch,
\begin{equation}
\operatorname{Log}((T^+)^{-1}E)=(1-\alpha)\zeta.
\label{eq:contraction}
\end{equation}
For repeated updates toward this same endpoint, the endpoint-relative twist is multiplied by $\prod_k(1-\alpha_k)$.
\end{proposition}
The identity holds in twist coordinates and hence under any fixed norm on those coordinates. Rotation and translation units must remain fixed when interpreting such a norm. In Eq.~\eqref{eq:update}, $E$ is the canonicalized prediction $\overline E_i^k$. Contraction measures progress toward this prediction. Whether the camera moves closer to its true pose also depends on the prediction error. If every call returned the same canonicalized endpoint, both time grids would finish there because their final fraction equals one.

\paragraph{Changing pose endpoints.}
For one camera, write
$\zeta_k=\operatorname{Log}((T^k)^{-1}\overline E^k)$ and
$\eta_k=\operatorname{Log}((\overline E^k)^{-1}\overline E^{k+1})$.
The next endpoint-relative error satisfies the exact identity
\begin{equation}
\begin{split}
\operatorname{Log}((T^{k+1})^{-1}\overline E^{k+1})
=\operatorname{Log}\!\big(&\operatorname{Exp}((1-\alpha_k)\zeta_k)\\
&\operatorname{Exp}(\eta_k)\big).
\end{split}
\label{eq:changing}
\end{equation}
Equation~\eqref{eq:changing} applies to body Euler. The first factor is the remaining displacement to the current endpoint. The second is the change in the predicted endpoint in the same first-camera reference frame. These factors generally do not commute. For uniform steps, $\alpha_k=1/(M-k)$. Before the final readout, the backloaded grid halves this fraction to $1/[2(M-k)]$. At the same incoming state, body Euler therefore travels half as far in twist coordinates. With a constant endpoint the terminal readout cancels this difference. With feedback, the two paths supply different geometry to later calls. This can change the second factor in Eq.~\eqref{eq:changing}. The controls in Table~\ref{tab:pi3_core_design} test this dependence: on HiRoom, the no-geometry sampler controls match direct replacement at the reported precision, while current-state geometry changes the outcome. The fixed-initial-encoding control further separates geometric input from feedback that changes between calls.

\subsection{Stochastic Updates and Time Allocation}
\paragraph{The endpoint-only Brownian transition.}
The frozen-endpoint transition in Eq.~\eqref{eq:brownian_transition} gives both the mean update and its noise covariance. This is an exact finite-interval identity for the frozen endpoint when $0<h<1-t$. As $h$ approaches $1-t$, the transition converges to the endpoint with zero variance. Repeated calls change that endpoint through the current poses and local maps.

\paragraph{Effect of the time grid.}
For the Brownian bridge, halving the step at the same incoming state halves the mean displacement toward the endpoint. The variance in Eq.~\eqref{eq:brownian_transition} depends on both the step length and the time left after the step. It reaches its maximum at $h=(1-t)/2$ for fixed $t$ and $S$. We therefore compare each grid with and without random increments at the same drift settings (Table~\ref{tab:noise_increment_main}).

\subsection{Dependence on the Current Geometry}
For fixed images $I$ and local maps $L$, write the predicted poses as $E=F_I(T,L)$. Consider a small change $T'=T\operatorname{Exp}(\delta)$ in the non-anchor poses. Wherever the predictor is differentiable, its first-order response in local coordinates is
\begin{equation}
\operatorname{Log}\!\left(E^{-1}F_I(T',L)\right)
=J_T\delta+o(\|\delta\|),
\end{equation}
where the group operations act per camera and $J_T$ includes cross-view interactions. A small response along $\delta$ means that the two inputs yield similar endpoints. An image-only predictor has $J_T=0$ and returns the same cameras for both inputs. Its prediction can reduce the perturbation error by recovering the original poses. We measure the change in predicted poses alongside reconstruction accuracy.

\begin{table*}[t]\centering\small
\setlength{\tabcolsep}{3pt}
\renewcommand{\arraystretch}{1.08}
\caption{\textbf{Static camera pose.} AUC in \%. U = uniform, N = backloaded. Changes are relative to Native and LoopVGGT~\cite{liu2026loopvggt}, respectively.}
\label{tab:main_static_pose}
\fitmaintable{\begin{tabular}{@{}llrrrrrrrr@{}}\toprule
Pi3 method & Grid & \multicolumn{2}{c}{HiRoom} & \multicolumn{2}{c}{ETH3D} & \multicolumn{2}{c}{DTU} & \multicolumn{2}{c}{ScanNet++} \\
\cmidrule(lr){3-4}\cmidrule(lr){5-6}\cmidrule(lr){7-8}\cmidrule(lr){9-10}
 & & AUC@3 $\uparrow$ & AUC@30 $\uparrow$ & AUC@3 $\uparrow$ & AUC@30 $\uparrow$ & AUC@3 $\uparrow$ & AUC@30 $\uparrow$ & AUC@3 $\uparrow$ & AUC@30 $\uparrow$ \\
\midrule
\rowcolor{oursgray} Native & --- & 66.80 & 94.78 & 31.95 & 85.11 & 62.36 & 94.79 & 54.11 & 93.49 \\
\rowcolor{oursgray} LoopVGGT & --- & 66.94 & 94.79 & 32.22 & 85.80 & 62.42 & 94.90 & 54.15 & 93.80 \\
\midrule
Euler & U & 67.45\,{\scriptsize (\textcolor{gain}{+0.65}/\textcolor{gain}{+0.51})} & 94.88\,{\scriptsize (\textcolor{gain}{+0.10}/\textcolor{gain}{+0.09})} & 29.77\,{\scriptsize (\textcolor{loss}{-2.18}/\textcolor{loss}{-2.45})} & 85.21\,{\scriptsize (\textcolor{gain}{+0.10}/\textcolor{loss}{-0.59})} & 62.45\,{\scriptsize (\textcolor{gain}{+0.09}/\textcolor{gain}{+0.03})} & 94.84\,{\scriptsize (\textcolor{gain}{+0.05}/\textcolor{loss}{-0.06})} & 54.62\,{\scriptsize (\textcolor{gain}{+0.51}/\textcolor{gain}{+0.47})} & 93.55\,{\scriptsize (\textcolor{gain}{+0.06}/\textcolor{loss}{-0.25})} \\
\rowcolor{blue!3} Euler & N & 67.46\,{\scriptsize (\textcolor{gain}{+0.66}/\textcolor{gain}{+0.52})} & 94.89\,{\scriptsize (\textcolor{gain}{+0.11}/\textcolor{gain}{+0.10})} & 29.93\,{\scriptsize (\textcolor{loss}{-2.02}/\textcolor{loss}{-2.29})} & 85.25\,{\scriptsize (\textcolor{gain}{+0.14}/\textcolor{loss}{-0.55})} & 62.40\,{\scriptsize (\textcolor{gain}{+0.04}/\textcolor{loss}{-0.02})} & 94.82\,{\scriptsize (\textcolor{gain}{+0.03}/\textcolor{loss}{-0.08})} & 54.51\,{\scriptsize (\textcolor{gain}{+0.40}/\textcolor{gain}{+0.36})} & 93.54\,{\scriptsize (\textcolor{gain}{+0.05}/\textcolor{loss}{-0.26})} \\
\addlinespace[2pt]
RES2 & U & 67.43\,{\scriptsize (\textcolor{gain}{+0.63}/\textcolor{gain}{+0.49})} & 94.87\,{\scriptsize (\textcolor{gain}{+0.09}/\textcolor{gain}{+0.08})} & 29.74\,{\scriptsize (\textcolor{loss}{-2.21}/\textcolor{loss}{-2.48})} & 85.19\,{\scriptsize (\textcolor{gain}{+0.08}/\textcolor{loss}{-0.61})} & 62.47\,{\scriptsize (\textcolor{gain}{+0.11}/\textcolor{gain}{+0.05})} & 94.83\,{\scriptsize (\textcolor{gain}{+0.04}/\textcolor{loss}{-0.07})} & 54.57\,{\scriptsize (\textcolor{gain}{+0.46}/\textcolor{gain}{+0.42})} & 93.55\,{\scriptsize (\textcolor{gain}{+0.06}/\textcolor{loss}{-0.25})} \\
\rowcolor{blue!3} RES2 & N & 67.36\,{\scriptsize (\textcolor{gain}{+0.56}/\textcolor{gain}{+0.42})} & 94.87\,{\scriptsize (\textcolor{gain}{+0.09}/\textcolor{gain}{+0.08})} & 29.90\,{\scriptsize (\textcolor{loss}{-2.05}/\textcolor{loss}{-2.32})} & 85.23\,{\scriptsize (\textcolor{gain}{+0.12}/\textcolor{loss}{-0.57})} & 62.46\,{\scriptsize (\textcolor{gain}{+0.10}/\textcolor{gain}{+0.04})} & 94.83\,{\scriptsize (\textcolor{gain}{+0.04}/\textcolor{loss}{-0.07})} & 54.62\,{\scriptsize (\textcolor{gain}{+0.51}/\textcolor{gain}{+0.47})} & 93.54\,{\scriptsize (\textcolor{gain}{+0.05}/\textcolor{loss}{-0.26})} \\
\addlinespace[2pt]
UniPC2 & U & 67.42\,{\scriptsize (\textcolor{gain}{+0.62}/\textcolor{gain}{+0.48})} & 94.85\,{\scriptsize (\textcolor{gain}{+0.07}/\textcolor{gain}{+0.06})} & 29.80\,{\scriptsize (\textcolor{loss}{-2.15}/\textcolor{loss}{-2.42})} & 85.21\,{\scriptsize (\textcolor{gain}{+0.10}/\textcolor{loss}{-0.59})} & 62.51\,{\scriptsize (\textcolor{gain}{+0.15}/\textcolor{gain}{+0.09})} & 94.83\,{\scriptsize (\textcolor{gain}{+0.04}/\textcolor{loss}{-0.07})} & 54.60\,{\scriptsize (\textcolor{gain}{+0.49}/\textcolor{gain}{+0.45})} & 93.54\,{\scriptsize (\textcolor{gain}{+0.05}/\textcolor{loss}{-0.26})} \\
\rowcolor{blue!3} UniPC2 & N & 67.46\,{\scriptsize (\textcolor{gain}{+0.66}/\textcolor{gain}{+0.52})} & 94.90\,{\scriptsize (\textcolor{gain}{+0.12}/\textcolor{gain}{+0.11})} & 29.95\,{\scriptsize (\textcolor{loss}{-2.00}/\textcolor{loss}{-2.27})} & 85.25\,{\scriptsize (\textcolor{gain}{+0.14}/\textcolor{loss}{-0.55})} & 62.44\,{\scriptsize (\textcolor{gain}{+0.08}/\textcolor{gain}{+0.02})} & 94.82\,{\scriptsize (\textcolor{gain}{+0.03}/\textcolor{loss}{-0.08})} & 54.62\,{\scriptsize (\textcolor{gain}{+0.51}/\textcolor{gain}{+0.47})} & 93.54\,{\scriptsize (\textcolor{gain}{+0.05}/\textcolor{loss}{-0.26})} \\
\addlinespace[2pt]
DPM-Solver++ 2M & U & 67.67\,{\scriptsize (\textcolor{gain}{+0.87}/\textcolor{gain}{+0.73})} & 94.91\,{\scriptsize (\textcolor{gain}{+0.13}/\textcolor{gain}{+0.12})} & 29.74\,{\scriptsize (\textcolor{loss}{-2.21}/\textcolor{loss}{-2.48})} & 85.19\,{\scriptsize (\textcolor{gain}{+0.08}/\textcolor{loss}{-0.61})} & 62.50\,{\scriptsize (\textcolor{gain}{+0.14}/\textcolor{gain}{+0.08})} & 94.84\,{\scriptsize (\textcolor{gain}{+0.05}/\textcolor{loss}{-0.06})} & 54.48\,{\scriptsize (\textcolor{gain}{+0.37}/\textcolor{gain}{+0.33})} & 93.53\,{\scriptsize (\textcolor{gain}{+0.04}/\textcolor{loss}{-0.27})} \\
\rowcolor{blue!3} DPM-Solver++ 2M & N & 67.57\,{\scriptsize (\textcolor{gain}{+0.77}/\textcolor{gain}{+0.63})} & 94.89\,{\scriptsize (\textcolor{gain}{+0.11}/\textcolor{gain}{+0.10})} & 29.82\,{\scriptsize (\textcolor{loss}{-2.13}/\textcolor{loss}{-2.40})} & 85.23\,{\scriptsize (\textcolor{gain}{+0.12}/\textcolor{loss}{-0.57})} & 62.31\,{\scriptsize (\textcolor{loss}{-0.05}/\textcolor{loss}{-0.11})} & 94.81\,{\scriptsize (\textcolor{gain}{+0.02}/\textcolor{loss}{-0.09})} & 54.52\,{\scriptsize (\textcolor{gain}{+0.41}/\textcolor{gain}{+0.37})} & 93.54\,{\scriptsize (\textcolor{gain}{+0.05}/\textcolor{loss}{-0.26})} \\
\addlinespace[2pt]
SA-Solver & U & 67.34\,{\scriptsize (\textcolor{gain}{+0.54}/\textcolor{gain}{+0.40})} & 94.86\,{\scriptsize (\textcolor{gain}{+0.08}/\textcolor{gain}{+0.07})} & 29.83\,{\scriptsize (\textcolor{loss}{-2.12}/\textcolor{loss}{-2.39})} & 85.17\,{\scriptsize (\textcolor{gain}{+0.06}/\textcolor{loss}{-0.63})} & 62.38\,{\scriptsize (\textcolor{gain}{+0.02}/\textcolor{loss}{-0.04})} & 94.82\,{\scriptsize (\textcolor{gain}{+0.03}/\textcolor{loss}{-0.08})} & 54.53\,{\scriptsize (\textcolor{gain}{+0.42}/\textcolor{gain}{+0.38})} & 93.54\,{\scriptsize (\textcolor{gain}{+0.05}/\textcolor{loss}{-0.26})} \\
\rowcolor{blue!3} SA-Solver & N & 67.48\,{\scriptsize (\textcolor{gain}{+0.68}/\textcolor{gain}{+0.54})} & 94.87\,{\scriptsize (\textcolor{gain}{+0.09}/\textcolor{gain}{+0.08})} & 29.71\,{\scriptsize (\textcolor{loss}{-2.24}/\textcolor{loss}{-2.51})} & 85.20\,{\scriptsize (\textcolor{gain}{+0.09}/\textcolor{loss}{-0.60})} & 62.24\,{\scriptsize (\textcolor{loss}{-0.12}/\textcolor{loss}{-0.18})} & 94.80\,{\scriptsize (\textcolor{gain}{+0.01}/\textcolor{loss}{-0.10})} & 54.42\,{\scriptsize (\textcolor{gain}{+0.31}/\textcolor{gain}{+0.27})} & 93.52\,{\scriptsize (\textcolor{gain}{+0.03}/\textcolor{loss}{-0.28})} \\
Brownian bridge & U & 67.34\,{\scriptsize (\textcolor{gain}{+0.54}/\textcolor{gain}{+0.40})} & 94.86\,{\scriptsize (\textcolor{gain}{+0.08}/\textcolor{gain}{+0.07})} & 29.97\,{\scriptsize (\textcolor{loss}{-1.98}/\textcolor{loss}{-2.25})} & 85.24\,{\scriptsize (\textcolor{gain}{+0.13}/\textcolor{loss}{-0.56})} & 62.47\,{\scriptsize (\textcolor{gain}{+0.11}/\textcolor{gain}{+0.05})} & 94.83\,{\scriptsize (\textcolor{gain}{+0.04}/\textcolor{loss}{-0.07})} & 54.58\,{\scriptsize (\textcolor{gain}{+0.47}/\textcolor{gain}{+0.43})} & 93.54\,{\scriptsize (\textcolor{gain}{+0.05}/\textcolor{loss}{-0.26})} \\
\rowcolor{blue!3} Brownian bridge & N & 67.58\,{\scriptsize (\textcolor{gain}{+0.78}/\textcolor{gain}{+0.64})} & 94.91\,{\scriptsize (\textcolor{gain}{+0.13}/\textcolor{gain}{+0.12})} & 29.96\,{\scriptsize (\textcolor{loss}{-1.99}/\textcolor{loss}{-2.26})} & 85.26\,{\scriptsize (\textcolor{gain}{+0.15}/\textcolor{loss}{-0.54})} & 62.44\,{\scriptsize (\textcolor{gain}{+0.08}/\textcolor{gain}{+0.02})} & 94.83\,{\scriptsize (\textcolor{gain}{+0.04}/\textcolor{loss}{-0.07})} & 54.66\,{\scriptsize (\textcolor{gain}{+0.55}/\textcolor{gain}{+0.51})} & 93.55\,{\scriptsize (\textcolor{gain}{+0.06}/\textcolor{loss}{-0.25})} \\
\midrule
DDIM & U & 67.56\,{\scriptsize (\textcolor{gain}{+0.76}/\textcolor{gain}{+0.62})} & 94.88\,{\scriptsize (\textcolor{gain}{+0.10}/\textcolor{gain}{+0.09})} & 29.82\,{\scriptsize (\textcolor{loss}{-2.13}/\textcolor{loss}{-2.40})} & 85.20\,{\scriptsize (\textcolor{gain}{+0.09}/\textcolor{loss}{-0.60})} & 62.48\,{\scriptsize (\textcolor{gain}{+0.12}/\textcolor{gain}{+0.06})} & 94.83\,{\scriptsize (\textcolor{gain}{+0.04}/\textcolor{loss}{-0.07})} & 54.49\,{\scriptsize (\textcolor{gain}{+0.38}/\textcolor{gain}{+0.34})} & 93.53\,{\scriptsize (\textcolor{gain}{+0.04}/\textcolor{loss}{-0.27})} \\
\rowcolor{blue!3} DDIM & N & 67.38\,{\scriptsize (\textcolor{gain}{+0.58}/\textcolor{gain}{+0.44})} & 94.89\,{\scriptsize (\textcolor{gain}{+0.11}/\textcolor{gain}{+0.10})} & 29.85\,{\scriptsize (\textcolor{loss}{-2.10}/\textcolor{loss}{-2.37})} & 85.24\,{\scriptsize (\textcolor{gain}{+0.13}/\textcolor{loss}{-0.56})} & 62.41\,{\scriptsize (\textcolor{gain}{+0.05}/\textcolor{loss}{-0.01})} & 94.82\,{\scriptsize (\textcolor{gain}{+0.03}/\textcolor{loss}{-0.08})} & 54.68\,{\scriptsize (\textcolor{gain}{+0.57}/\textcolor{gain}{+0.53})} & 93.56\,{\scriptsize (\textcolor{gain}{+0.07}/\textcolor{loss}{-0.24})} \\
\bottomrule\end{tabular}}\end{table*}

\begin{table*}[t]\centering\small
\setlength{\tabcolsep}{3pt}
\renewcommand{\arraystretch}{1.08}
\caption{\textbf{Ten-frame camera pose.} AUC in \%. U = uniform, N = backloaded. Changes are relative to Native and LoopVGGT~\cite{liu2026loopvggt}, respectively.}
\label{tab:main_dynamic_pose}
\fitmaintable{\begin{tabular}{@{}llrrrrrr@{}}\toprule
Pi3 method & Grid & \multicolumn{2}{c}{NRGBD} & \multicolumn{2}{c}{Sintel} & \multicolumn{2}{c}{TUM-Dynamic} \\
\cmidrule(lr){3-4}\cmidrule(lr){5-6}\cmidrule(lr){7-8}
 & & AUC@3 $\uparrow$ & AUC@30 $\uparrow$ & AUC@3 $\uparrow$ & AUC@30 $\uparrow$ & AUC@3 $\uparrow$ & AUC@30 $\uparrow$ \\
\midrule
\rowcolor{oursgray} Native & --- & 76.38 & 96.96 & 16.93 & 59.34 & 20.65 & 67.43 \\
\rowcolor{oursgray} LoopVGGT & --- & 75.88 & 97.05 & 16.40 & 59.20 & 21.11 & 67.29 \\
\midrule
Euler & U & 76.95\,{\scriptsize (\textcolor{gain}{+0.57}/\textcolor{gain}{+1.07})} & 97.09\,{\scriptsize (\textcolor{gain}{+0.13}/\textcolor{gain}{+0.04})} & 16.93\,{\scriptsize (\textcolor{neutral}{+0.00}/\textcolor{gain}{+0.53})} & 60.24\,{\scriptsize (\textcolor{gain}{+0.90}/\textcolor{gain}{+1.04})} & 20.09\,{\scriptsize (\textcolor{loss}{-0.56}/\textcolor{loss}{-1.02})} & 66.96\,{\scriptsize (\textcolor{loss}{-0.47}/\textcolor{loss}{-0.33})} \\
\rowcolor{blue!3} Euler & N & 77.12\,{\scriptsize (\textcolor{gain}{+0.74}/\textcolor{gain}{+1.24})} & 97.12\,{\scriptsize (\textcolor{gain}{+0.16}/\textcolor{gain}{+0.07})} & 16.61\,{\scriptsize (\textcolor{loss}{-0.32}/\textcolor{gain}{+0.21})} & 60.21\,{\scriptsize (\textcolor{gain}{+0.87}/\textcolor{gain}{+1.01})} & 20.46\,{\scriptsize (\textcolor{loss}{-0.19}/\textcolor{loss}{-0.65})} & 66.71\,{\scriptsize (\textcolor{loss}{-0.72}/\textcolor{loss}{-0.58})} \\
\addlinespace[2pt]
RES2 & U & 77.28\,{\scriptsize (\textcolor{gain}{+0.90}/\textcolor{gain}{+1.40})} & 97.09\,{\scriptsize (\textcolor{gain}{+0.13}/\textcolor{gain}{+0.04})} & 16.88\,{\scriptsize (\textcolor{loss}{-0.05}/\textcolor{gain}{+0.48})} & 59.86\,{\scriptsize (\textcolor{gain}{+0.52}/\textcolor{gain}{+0.66})} & 20.09\,{\scriptsize (\textcolor{loss}{-0.56}/\textcolor{loss}{-1.02})} & 66.92\,{\scriptsize (\textcolor{loss}{-0.51}/\textcolor{loss}{-0.37})} \\
\rowcolor{blue!3} RES2 & N & 77.53\,{\scriptsize (\textcolor{gain}{+1.15}/\textcolor{gain}{+1.65})} & 97.12\,{\scriptsize (\textcolor{gain}{+0.16}/\textcolor{gain}{+0.07})} & 17.14\,{\scriptsize (\textcolor{gain}{+0.21}/\textcolor{gain}{+0.74})} & 59.78\,{\scriptsize (\textcolor{gain}{+0.44}/\textcolor{gain}{+0.58})} & 20.09\,{\scriptsize (\textcolor{loss}{-0.56}/\textcolor{loss}{-1.02})} & 67.08\,{\scriptsize (\textcolor{loss}{-0.35}/\textcolor{loss}{-0.21})} \\
\addlinespace[2pt]
UniPC2 & U & 77.20\,{\scriptsize (\textcolor{gain}{+0.82}/\textcolor{gain}{+1.32})} & 97.12\,{\scriptsize (\textcolor{gain}{+0.16}/\textcolor{gain}{+0.07})} & 16.46\,{\scriptsize (\textcolor{loss}{-0.47}/\textcolor{gain}{+0.06})} & 60.21\,{\scriptsize (\textcolor{gain}{+0.87}/\textcolor{gain}{+1.01})} & 20.37\,{\scriptsize (\textcolor{loss}{-0.28}/\textcolor{loss}{-0.74})} & 66.92\,{\scriptsize (\textcolor{loss}{-0.51}/\textcolor{loss}{-0.37})} \\
\rowcolor{blue!3} UniPC2 & N & 77.04\,{\scriptsize (\textcolor{gain}{+0.66}/\textcolor{gain}{+1.16})} & 97.10\,{\scriptsize (\textcolor{gain}{+0.14}/\textcolor{gain}{+0.05})} & 17.20\,{\scriptsize (\textcolor{gain}{+0.27}/\textcolor{gain}{+0.80})} & 60.42\,{\scriptsize (\textcolor{gain}{+1.08}/\textcolor{gain}{+1.22})} & 20.37\,{\scriptsize (\textcolor{loss}{-0.28}/\textcolor{loss}{-0.74})} & 67.11\,{\scriptsize (\textcolor{loss}{-0.32}/\textcolor{loss}{-0.18})} \\
\addlinespace[2pt]
DPM-Solver++ 2M & U & 77.53\,{\scriptsize (\textcolor{gain}{+1.15}/\textcolor{gain}{+1.65})} & 97.09\,{\scriptsize (\textcolor{gain}{+0.13}/\textcolor{gain}{+0.04})} & 16.77\,{\scriptsize (\textcolor{loss}{-0.16}/\textcolor{gain}{+0.37})} & 59.95\,{\scriptsize (\textcolor{gain}{+0.61}/\textcolor{gain}{+0.75})} & 20.74\,{\scriptsize (\textcolor{gain}{+0.09}/\textcolor{loss}{-0.37})} & 67.01\,{\scriptsize (\textcolor{loss}{-0.42}/\textcolor{loss}{-0.28})} \\
\rowcolor{blue!3} DPM-Solver++ 2M & N & 77.04\,{\scriptsize (\textcolor{gain}{+0.66}/\textcolor{gain}{+1.16})} & 97.09\,{\scriptsize (\textcolor{gain}{+0.13}/\textcolor{gain}{+0.04})} & 16.77\,{\scriptsize (\textcolor{loss}{-0.16}/\textcolor{gain}{+0.37})} & 60.28\,{\scriptsize (\textcolor{gain}{+0.94}/\textcolor{gain}{+1.08})} & 20.74\,{\scriptsize (\textcolor{gain}{+0.09}/\textcolor{loss}{-0.37})} & 67.06\,{\scriptsize (\textcolor{loss}{-0.37}/\textcolor{loss}{-0.23})} \\
\addlinespace[2pt]
SA-Solver & U & 77.37\,{\scriptsize (\textcolor{gain}{+0.99}/\textcolor{gain}{+1.49})} & 97.15\,{\scriptsize (\textcolor{gain}{+0.19}/\textcolor{gain}{+0.10})} & 16.56\,{\scriptsize (\textcolor{loss}{-0.37}/\textcolor{gain}{+0.16})} & 60.21\,{\scriptsize (\textcolor{gain}{+0.87}/\textcolor{gain}{+1.01})} & 21.02\,{\scriptsize (\textcolor{gain}{+0.37}/\textcolor{loss}{-0.09})} & 66.84\,{\scriptsize (\textcolor{loss}{-0.59}/\textcolor{loss}{-0.45})} \\
\rowcolor{blue!3} SA-Solver & N & 77.37\,{\scriptsize (\textcolor{gain}{+0.99}/\textcolor{gain}{+1.49})} & 97.15\,{\scriptsize (\textcolor{gain}{+0.19}/\textcolor{gain}{+0.10})} & 16.77\,{\scriptsize (\textcolor{loss}{-0.16}/\textcolor{gain}{+0.37})} & 60.05\,{\scriptsize (\textcolor{gain}{+0.71}/\textcolor{gain}{+0.85})} & 20.37\,{\scriptsize (\textcolor{loss}{-0.28}/\textcolor{loss}{-0.74})} & 67.09\,{\scriptsize (\textcolor{loss}{-0.34}/\textcolor{loss}{-0.20})} \\
Brownian bridge & U & 76.63\,{\scriptsize (\textcolor{gain}{+0.25}/\textcolor{gain}{+0.75})} & 97.04\,{\scriptsize (\textcolor{gain}{+0.08}/\textcolor{loss}{-0.01})} & 16.98\,{\scriptsize (\textcolor{gain}{+0.05}/\textcolor{gain}{+0.58})} & 60.53\,{\scriptsize (\textcolor{gain}{+1.19}/\textcolor{gain}{+1.33})} & 20.56\,{\scriptsize (\textcolor{loss}{-0.09}/\textcolor{loss}{-0.55})} & 67.24\,{\scriptsize (\textcolor{loss}{-0.19}/\textcolor{loss}{-0.05})} \\
\rowcolor{blue!3} Brownian bridge & N & 77.28\,{\scriptsize (\textcolor{gain}{+0.90}/\textcolor{gain}{+1.40})} & 97.14\,{\scriptsize (\textcolor{gain}{+0.18}/\textcolor{gain}{+0.09})} & 16.46\,{\scriptsize (\textcolor{loss}{-0.47}/\textcolor{gain}{+0.06})} & 60.17\,{\scriptsize (\textcolor{gain}{+0.83}/\textcolor{gain}{+0.97})} & 20.46\,{\scriptsize (\textcolor{loss}{-0.19}/\textcolor{loss}{-0.65})} & 67.30\,{\scriptsize (\textcolor{loss}{-0.13}/\textcolor{gain}{+0.01})} \\
\midrule
DDIM & U & 77.28\,{\scriptsize (\textcolor{gain}{+0.90}/\textcolor{gain}{+1.40})} & 97.13\,{\scriptsize (\textcolor{gain}{+0.17}/\textcolor{gain}{+0.08})} & 16.72\,{\scriptsize (\textcolor{loss}{-0.21}/\textcolor{gain}{+0.32})} & 60.37\,{\scriptsize (\textcolor{gain}{+1.03}/\textcolor{gain}{+1.17})} & 20.37\,{\scriptsize (\textcolor{loss}{-0.28}/\textcolor{loss}{-0.74})} & 67.22\,{\scriptsize (\textcolor{loss}{-0.21}/\textcolor{loss}{-0.07})} \\
\rowcolor{blue!3} DDIM & N & 76.95\,{\scriptsize (\textcolor{gain}{+0.57}/\textcolor{gain}{+1.07})} & 97.05\,{\scriptsize (\textcolor{gain}{+0.09}/\textcolor{neutral}{+0.00})} & 16.51\,{\scriptsize (\textcolor{loss}{-0.42}/\textcolor{gain}{+0.11})} & 60.28\,{\scriptsize (\textcolor{gain}{+0.94}/\textcolor{gain}{+1.08})} & 20.74\,{\scriptsize (\textcolor{gain}{+0.09}/\textcolor{loss}{-0.37})} & 67.12\,{\scriptsize (\textcolor{loss}{-0.31}/\textcolor{loss}{-0.17})} \\
\bottomrule\end{tabular}}\end{table*}

\section{Experiments}
\label{sec:experiments}
We evaluate pose and reconstruction accuracy, then ask two questions. Does the predicted target change when we vary the geometry but keep the images fixed? Do these changes improve the final reconstruction? We isolate the two effects with single-call tests and matched multi-step runs on Pi3. We then study where to apply feedback in Pi3 and VGGT, compare sampling rules at equal call budgets, measure runtime, and test whether feedback complements internal transformer loops.

\subsection{Evaluation Protocol}
\paragraph{Datasets and view selection.}
For each benchmark, we follow the scene splits and view selection of the corresponding Pi3 evaluation in LoopVGGT~\cite{liu2026loopvggt} (Tables~2--4). For both camera pose and unposed reconstruction, we use all 400 images from 30 HiRoom scenes, all 377 views from 11 ETH3D scenes, and 100 fixed frames from each of 20 ScanNet++ scenes (2,000 images).

DTU uses different splits for the two tasks. We evaluate camera pose on the mixed-view DTU$^\ast$ subset (13 scenes, 727 images) and reconstruction on 22 scans with 49 views each (1,078 images). For the ten-frame pose evaluation, we use 10 fixed frames per sequence from NRGBD (9 static sequences), Sintel (14), and TUM-Dynamic (8).

\paragraph{Metrics.}
We report camera AUC at $3^\circ$ and $30^\circ$ and reconstruction F1 as percentages. The F1 threshold is 5\,cm on HiRoom and ScanNet++ and 25\,cm on ETH3D. We report reconstruction distance in centimeters on HiRoom and meters on ETH3D and ScanNet++, and Chamfer distance in millimeters on DTU.

\paragraph{Pi3 configuration.}
The default Pi3 configuration uses NFE=3, rotary strength $\lambda=0.05$, and angular calibration. Native Pi3 initializes poses and local maps without random perturbation. Accepted endpoint maps provide the next geometric input, and final poses place the initial local maps for reconstruction. The main comparison evaluates seven samplers on uniform and backloaded grids. Euler uses body coordinates; the other six samplers use the fixed initial chart. Within each sampler, changing the grid leaves all other settings fixed. The geometry controls and comparisons of feedback layers use uniform grids; the feedback-map and attention-type controls use body Euler.

\paragraph{Comparisons and accounting.}
Native and LoopVGGT rows in the main tables are published Pi3 references. Parentheses give signed differences in the original units from Native and LoopVGGT, respectively. In Tables~\ref{tab:main_static_pose}--\ref{tab:main_reconstruction}, green indicates improvement and red indicates degradation. The feedback controls (A--E) share the same checkpoint, images, preprocessing, precision, validity masks, and output assembly. Native uses the original Pi3 forward pass. Table~\ref{tab:main_reconstruction} reports HiRoom uniform Euler from control D. We use the original paired runs to compare time grids, call budgets, and backbones. NFE counts full-transformer endpoint calls, including internal stages and terminal readout. Initialization is counted separately, including any extra pass used to obtain local maps. We measure latency separately because LoopVGGT repeats a subset of layers per loop.

\begin{table*}[t]\centering\small
\setlength{\tabcolsep}{3pt}
\renewcommand{\arraystretch}{1.08}
\caption{\textbf{Unposed reconstruction.} HiRoom uniform Euler uses row D of Table~\ref{tab:pi3_core_design}. U = uniform, N = backloaded. Changes are relative to Native and LoopVGGT~\cite{liu2026loopvggt}, respectively.}
\label{tab:main_reconstruction}
\fitmaintable{\begin{tabular}{@{}llrrrrrrr@{}}\toprule
Pi3 method & Grid & \multicolumn{2}{c}{HiRoom} & \multicolumn{2}{c}{ETH3D} & DTU & \multicolumn{2}{c}{ScanNet++} \\
\cmidrule(lr){3-4}\cmidrule(lr){5-6}\cmidrule(lr){7-7}\cmidrule(lr){8-9}
 & & F1 $\uparrow$ & Dist. (cm) $\downarrow$ & F1 $\uparrow$ & Dist. (m) $\downarrow$ & CD (mm) $\downarrow$ & F1 $\uparrow$ & Dist. (m) $\downarrow$ \\
\midrule
\rowcolor{oursgray} Native & --- & 80.41 & 3.69 & 73.41 & 0.4483 & 2.9933 & 65.75 & 0.0701 \\
\rowcolor{oursgray} LoopVGGT & --- & 81.70 & 3.68 & 71.36 & 0.4538 & 2.7703 & 66.46 & 0.0698 \\
Loop (rerun) & --- & 81.88 & 3.6552 & 70.68 & 0.4696 & 2.7539 & 66.07 & 0.0704 \\
\midrule
Euler & U & 82.74\,{\scriptsize (\textcolor{gain}{+2.33}/\textcolor{gain}{+1.04})} & 3.4595\,{\scriptsize (\textcolor{gain}{-0.2305}/\textcolor{gain}{-0.2205})} & 74.29\,{\scriptsize (\textcolor{gain}{+0.88}/\textcolor{gain}{+2.93})} & 0.4480\,{\scriptsize (\textcolor{gain}{-0.0003}/\textcolor{gain}{-0.0058})} & 2.8031\,{\scriptsize (\textcolor{gain}{-0.1902}/\textcolor{loss}{+0.0328})} & 66.43\,{\scriptsize (\textcolor{gain}{+0.68}/\textcolor{loss}{-0.03})} & 0.0685\,{\scriptsize (\textcolor{gain}{-0.0016}/\textcolor{gain}{-0.0013})} \\
\rowcolor{blue!3} Euler & N & 81.32\,{\scriptsize (\textcolor{gain}{+0.91}/\textcolor{loss}{-0.38})} & 3.5885\,{\scriptsize (\textcolor{gain}{-0.1015}/\textcolor{gain}{-0.0915})} & 74.35\,{\scriptsize (\textcolor{gain}{+0.94}/\textcolor{gain}{+2.99})} & 0.4434\,{\scriptsize (\textcolor{gain}{-0.0049}/\textcolor{gain}{-0.0104})} & 2.7230\,{\scriptsize (\textcolor{gain}{-0.2703}/\textcolor{gain}{-0.0473})} & 65.65\,{\scriptsize (\textcolor{loss}{-0.10}/\textcolor{loss}{-0.81})} & 0.0693\,{\scriptsize (\textcolor{gain}{-0.0008}/\textcolor{gain}{-0.0005})} \\
\addlinespace[2pt]
RES2 & U & 80.38\,{\scriptsize (\textcolor{loss}{-0.03}/\textcolor{loss}{-1.32})} & 3.6583\,{\scriptsize (\textcolor{gain}{-0.0317}/\textcolor{gain}{-0.0217})} & 74.54\,{\scriptsize (\textcolor{gain}{+1.13}/\textcolor{gain}{+3.18})} & 0.4559\,{\scriptsize (\textcolor{loss}{+0.0076}/\textcolor{loss}{+0.0021})} & 2.8629\,{\scriptsize (\textcolor{gain}{-0.1304}/\textcolor{loss}{+0.0926})} & 66.41\,{\scriptsize (\textcolor{gain}{+0.66}/\textcolor{loss}{-0.05})} & 0.0687\,{\scriptsize (\textcolor{gain}{-0.0014}/\textcolor{gain}{-0.0011})} \\
\rowcolor{blue!3} RES2 & N & 80.82\,{\scriptsize (\textcolor{gain}{+0.41}/\textcolor{loss}{-0.88})} & 3.6308\,{\scriptsize (\textcolor{gain}{-0.0592}/\textcolor{gain}{-0.0492})} & 73.97\,{\scriptsize (\textcolor{gain}{+0.56}/\textcolor{gain}{+2.61})} & 0.4548\,{\scriptsize (\textcolor{loss}{+0.0065}/\textcolor{loss}{+0.0010})} & 2.8518\,{\scriptsize (\textcolor{gain}{-0.1415}/\textcolor{loss}{+0.0815})} & 65.71\,{\scriptsize (\textcolor{loss}{-0.04}/\textcolor{loss}{-0.75})} & 0.0690\,{\scriptsize (\textcolor{gain}{-0.0011}/\textcolor{gain}{-0.0008})} \\
\addlinespace[2pt]
UniPC2 & U & 81.48\,{\scriptsize (\textcolor{gain}{+1.07}/\textcolor{loss}{-0.22})} & 3.5601\,{\scriptsize (\textcolor{gain}{-0.1299}/\textcolor{gain}{-0.1199})} & 74.19\,{\scriptsize (\textcolor{gain}{+0.78}/\textcolor{gain}{+2.83})} & 0.4553\,{\scriptsize (\textcolor{loss}{+0.0070}/\textcolor{loss}{+0.0015})} & 2.7973\,{\scriptsize (\textcolor{gain}{-0.1960}/\textcolor{loss}{+0.0270})} & 65.88\,{\scriptsize (\textcolor{gain}{+0.13}/\textcolor{loss}{-0.58})} & 0.0690\,{\scriptsize (\textcolor{gain}{-0.0011}/\textcolor{gain}{-0.0008})} \\
\rowcolor{blue!3} UniPC2 & N & 81.58\,{\scriptsize (\textcolor{gain}{+1.17}/\textcolor{loss}{-0.12})} & 3.5363\,{\scriptsize (\textcolor{gain}{-0.1537}/\textcolor{gain}{-0.1437})} & 74.15\,{\scriptsize (\textcolor{gain}{+0.74}/\textcolor{gain}{+2.79})} & 0.4562\,{\scriptsize (\textcolor{loss}{+0.0079}/\textcolor{loss}{+0.0024})} & 2.7084\,{\scriptsize (\textcolor{gain}{-0.2849}/\textcolor{gain}{-0.0619})} & 66.55\,{\scriptsize (\textcolor{gain}{+0.80}/\textcolor{gain}{+0.09})} & 0.0685\,{\scriptsize (\textcolor{gain}{-0.0016}/\textcolor{gain}{-0.0013})} \\
\addlinespace[2pt]
DPM-Solver++ 2M & U & 81.42\,{\scriptsize (\textcolor{gain}{+1.01}/\textcolor{loss}{-0.28})} & 3.5808\,{\scriptsize (\textcolor{gain}{-0.1092}/\textcolor{gain}{-0.0992})} & 74.25\,{\scriptsize (\textcolor{gain}{+0.84}/\textcolor{gain}{+2.89})} & 0.4528\,{\scriptsize (\textcolor{loss}{+0.0045}/\textcolor{gain}{-0.0010})} & 2.7872\,{\scriptsize (\textcolor{gain}{-0.2061}/\textcolor{loss}{+0.0169})} & 66.51\,{\scriptsize (\textcolor{gain}{+0.76}/\textcolor{gain}{+0.05})} & 0.0686\,{\scriptsize (\textcolor{gain}{-0.0015}/\textcolor{gain}{-0.0012})} \\
\rowcolor{blue!3} DPM-Solver++ 2M & N & 80.46\,{\scriptsize (\textcolor{gain}{+0.05}/\textcolor{loss}{-1.24})} & 3.6350\,{\scriptsize (\textcolor{gain}{-0.0550}/\textcolor{gain}{-0.0450})} & 74.11\,{\scriptsize (\textcolor{gain}{+0.70}/\textcolor{gain}{+2.75})} & 0.4531\,{\scriptsize (\textcolor{loss}{+0.0048}/\textcolor{gain}{-0.0007})} & 2.7580\,{\scriptsize (\textcolor{gain}{-0.2353}/\textcolor{gain}{-0.0123})} & 65.83\,{\scriptsize (\textcolor{gain}{+0.08}/\textcolor{loss}{-0.63})} & 0.0691\,{\scriptsize (\textcolor{gain}{-0.0010}/\textcolor{gain}{-0.0007})} \\
\addlinespace[2pt]
SA-Solver & U & 82.40\,{\scriptsize (\textcolor{gain}{+1.99}/\textcolor{gain}{+0.70})} & 3.5066\,{\scriptsize (\textcolor{gain}{-0.1834}/\textcolor{gain}{-0.1734})} & 74.15\,{\scriptsize (\textcolor{gain}{+0.74}/\textcolor{gain}{+2.79})} & 0.4557\,{\scriptsize (\textcolor{loss}{+0.0074}/\textcolor{loss}{+0.0019})} & 2.8018\,{\scriptsize (\textcolor{gain}{-0.1915}/\textcolor{loss}{+0.0315})} & 65.73\,{\scriptsize (\textcolor{loss}{-0.02}/\textcolor{loss}{-0.73})} & 0.0693\,{\scriptsize (\textcolor{gain}{-0.0008}/\textcolor{gain}{-0.0005})} \\
\rowcolor{blue!3} SA-Solver & N & 80.48\,{\scriptsize (\textcolor{gain}{+0.07}/\textcolor{loss}{-1.22})} & 3.6508\,{\scriptsize (\textcolor{gain}{-0.0392}/\textcolor{gain}{-0.0292})} & 74.23\,{\scriptsize (\textcolor{gain}{+0.82}/\textcolor{gain}{+2.87})} & 0.4564\,{\scriptsize (\textcolor{loss}{+0.0081}/\textcolor{loss}{+0.0026})} & 2.7625\,{\scriptsize (\textcolor{gain}{-0.2308}/\textcolor{gain}{-0.0078})} & 66.09\,{\scriptsize (\textcolor{gain}{+0.34}/\textcolor{loss}{-0.37})} & 0.0689\,{\scriptsize (\textcolor{gain}{-0.0012}/\textcolor{gain}{-0.0009})} \\
Brownian bridge & U & 80.18\,{\scriptsize (\textcolor{loss}{-0.23}/\textcolor{loss}{-1.52})} & 3.6616\,{\scriptsize (\textcolor{gain}{-0.0284}/\textcolor{gain}{-0.0184})} & 74.16\,{\scriptsize (\textcolor{gain}{+0.75}/\textcolor{gain}{+2.80})} & 0.4547\,{\scriptsize (\textcolor{loss}{+0.0064}/\textcolor{loss}{+0.0009})} & 2.7883\,{\scriptsize (\textcolor{gain}{-0.2050}/\textcolor{loss}{+0.0180})} & 66.05\,{\scriptsize (\textcolor{gain}{+0.30}/\textcolor{loss}{-0.41})} & 0.0687\,{\scriptsize (\textcolor{gain}{-0.0014}/\textcolor{gain}{-0.0011})} \\
\rowcolor{blue!3} Brownian bridge & N & 81.64\,{\scriptsize (\textcolor{gain}{+1.23}/\textcolor{loss}{-0.06})} & 3.5567\,{\scriptsize (\textcolor{gain}{-0.1333}/\textcolor{gain}{-0.1233})} & 73.85\,{\scriptsize (\textcolor{gain}{+0.44}/\textcolor{gain}{+2.49})} & 0.4592\,{\scriptsize (\textcolor{loss}{+0.0109}/\textcolor{loss}{+0.0054})} & 2.8046\,{\scriptsize (\textcolor{gain}{-0.1887}/\textcolor{loss}{+0.0343})} & 65.86\,{\scriptsize (\textcolor{gain}{+0.11}/\textcolor{loss}{-0.60})} & 0.0690\,{\scriptsize (\textcolor{gain}{-0.0011}/\textcolor{gain}{-0.0008})} \\
\midrule
DDIM & U & 80.73\,{\scriptsize (\textcolor{gain}{+0.32}/\textcolor{loss}{-0.97})} & 3.6161\,{\scriptsize (\textcolor{gain}{-0.0739}/\textcolor{gain}{-0.0639})} & 74.02\,{\scriptsize (\textcolor{gain}{+0.61}/\textcolor{gain}{+2.66})} & 0.4584\,{\scriptsize (\textcolor{loss}{+0.0101}/\textcolor{loss}{+0.0046})} & 2.8039\,{\scriptsize (\textcolor{gain}{-0.1894}/\textcolor{loss}{+0.0336})} & 65.89\,{\scriptsize (\textcolor{gain}{+0.14}/\textcolor{loss}{-0.57})} & 0.0691\,{\scriptsize (\textcolor{gain}{-0.0010}/\textcolor{gain}{-0.0007})} \\
\rowcolor{blue!3} DDIM & N & 82.15\,{\scriptsize (\textcolor{gain}{+1.74}/\textcolor{gain}{+0.45})} & 3.4972\,{\scriptsize (\textcolor{gain}{-0.1928}/\textcolor{gain}{-0.1828})} & 73.94\,{\scriptsize (\textcolor{gain}{+0.53}/\textcolor{gain}{+2.58})} & 0.4565\,{\scriptsize (\textcolor{loss}{+0.0082}/\textcolor{loss}{+0.0027})} & 2.7545\,{\scriptsize (\textcolor{gain}{-0.2388}/\textcolor{gain}{-0.0158})} & 65.88\,{\scriptsize (\textcolor{gain}{+0.13}/\textcolor{loss}{-0.58})} & 0.0689\,{\scriptsize (\textcolor{gain}{-0.0012}/\textcolor{gain}{-0.0009})} \\
\bottomrule\end{tabular}}\end{table*}

\begin{table*}[t]
\centering\small
\setlength{\tabcolsep}{5pt}
\caption{Pi3 after one call. Rotation rows report angular error in degrees and translation rows report normalized center error. Counts give scenes where Current has lower error than the indicated reference.}
\label{tab:endpoint_response_results}
\fitmaintable{\begin{tabular}{@{}llrrrrrrr@{}}\toprule
Dataset & Noise & Input & Native & No 3D & Fixed & Current & vs.\ input & vs.\ fixed\\\midrule
HiRoom & $\sigma_R=2^\circ$ & 3.091 & 0.580 & 0.580 & 0.565 & 0.568 & 30/30 & 11/30\\
HiRoom & $\sigma_R=5^\circ$ & 7.571 & 0.580 & 0.580 & 0.565 & 0.570 & 30/30 & 10/30\\
HiRoom & $\sigma_R=10^\circ$ & 15.088 & 0.580 & 0.580 & 0.565 & 0.574 & 30/30 & 12/30\\
HiRoom & $\sigma_t=0.01s$ & 0.0327 & 0.0272 & 0.0272 & 0.0276 & 0.0277 & 28/30 & 15/30\\
HiRoom & $\sigma_t=0.03s$ & 0.0586 & 0.0272 & 0.0272 & 0.0276 & 0.0276 & 29/30 & 15/30\\
HiRoom & $\sigma_t=0.05s$ & 0.0891 & 0.0272 & 0.0272 & 0.0276 & 0.0277 & 29/30 & 14/30\\
\midrule
ETH3D & $\sigma_R=2^\circ$ & 3.447 & 1.243 & 1.243 & 1.389 & 1.390 & 11/11 & 7/11\\
ETH3D & $\sigma_R=5^\circ$ & 7.975 & 1.243 & 1.243 & 1.389 & 1.384 & 11/11 & 6/11\\
ETH3D & $\sigma_R=10^\circ$ & 15.726 & 1.243 & 1.243 & 1.389 & 1.390 & 11/11 & 5/11\\
ETH3D & $\sigma_t=0.01s$ & 0.0941 & 0.0867 & 0.0867 & 0.0850 & 0.0849 & 8/11 & 7/11\\
ETH3D & $\sigma_t=0.03s$ & 0.1315 & 0.0867 & 0.0867 & 0.0850 & 0.0849 & 11/11 & 6/11\\
ETH3D & $\sigma_t=0.05s$ & 0.1797 & 0.0867 & 0.0867 & 0.0850 & 0.0849 & 11/11 & 9/11\\
\bottomrule\end{tabular}}
\end{table*}

\subsection{Camera Pose and Reconstruction}
Tables~\ref{tab:main_static_pose}--\ref{tab:main_reconstruction} compare seven deterministic and stochastic samplers on two time grids. All use the same frozen Pi3 endpoint predictor and three calls after initialization.

\paragraph{Static-scene camera pose.}
All fourteen configurations improve AUC@3 over both published references on HiRoom and ScanNet++. Uniform DPM-Solver++ 2M reaches 67.67\% on HiRoom, and backloaded DDIM reaches 54.68\% on ScanNet++. On ETH3D every configuration improves AUC@30 over Native Pi3 but trails both references at AUC@3. On DTU, AUC@3 varies by 0.27 points across configurations.

\paragraph{Ten-frame camera pose.}
All configurations improve NRGBD AUC@3 over both references, reaching 76.63--77.53\%. On Sintel, every configuration improves AUC@30 over both references; uniform Brownian gives the highest value, 60.53\%, compared with 59.34\% and 59.20\%. Strict-threshold improvements are smaller: backloaded UniPC2 reaches 17.20\% AUC@3 versus 16.93\% for Native Pi3. On TUM-Dynamic, some configurations exceed Native Pi3 at AUC@3, and LoopVGGT retains the highest score. All TUM-Dynamic configurations remain below Native at AUC@30.

\paragraph{Reconstruction.}
All fourteen configurations reduce HiRoom reconstruction distance relative to both references. Uniform Euler gives 82.74\% F1 and 3.4595\,cm in control D, used in Table~\ref{tab:main_reconstruction}, and 80.58\% and 3.6235\,cm in the original sweep. Three scenes account for nearly the entire F1 gap through differences in camera alignment (Appendix~\ref{app:protocols}). Uniform SA-Solver reaches 82.40\% F1 at 3.5066\,cm, while backloaded DDIM reaches 82.15\% at 3.4972\,cm. On ETH3D, all configurations improve F1 over both references. Uniform RES2 attains the highest F1, 74.54\%, whereas backloaded Euler gives the lowest distance, 0.4434\,m. F1 measures agreement at a fixed threshold. Distance measures the magnitude of the geometric error.

Every configuration improves DTU Chamfer distance over Native Pi3. Backloaded UniPC2 reaches 2.7084\,mm, reducing distance by 0.2849\,mm relative to Native Pi3 and 0.0619\,mm relative to LoopVGGT. On ScanNet++, all configurations reduce distance relative to both references. Two also exceed LoopVGGT in F1: uniform DPM-Solver++ 2M and backloaded UniPC2. The latter reaches 66.55\% F1 and 0.0685\,m. Across these comparisons, the final poses align the same initial local maps. Updated maps guide the intermediate predictions.

\paragraph{Reconstruction examples.}
Figure~\ref{fig:teaser} compares each native model with GeoPilot using feedback in all global layers. On \emph{terrains}, AUC@30 rises by 2.92 points for Pi3 and 7.33 for VGGT. Both models also improve on \emph{office}. On HiRoom 828786 and 828790, AUC@30 changes by less than 0.4 points, yet F1 rises by 2.41 to 19.60 points and reconstruction distance falls by 0.59 to 2.14\,cm.

\subsection{Endpoint Prediction and Geometric Sensitivity}
\paragraph{Recovery from pose perturbations.}
We perturb the native Pi3 poses while keeping images, initial local maps, and the first camera fixed. Table~\ref{tab:endpoint_response_results} compares one prediction using the disturbed poses (Current) with the same call using the original poses (Fixed). No 3D disables the rotary increment. We vary either the rotation or translation noise per axis. Center errors use the root-mean-square reference baseline as the unit of length.

At a rotation standard deviation of $10^\circ$ per axis, Current reduces mean error from $15.088^\circ$ to $0.574^\circ$ on HiRoom and from $15.726^\circ$ to $1.390^\circ$ on ETH3D. Fixed reaches $0.565^\circ$ and $1.389^\circ$, respectively. The image-only prediction matches the native scores and accounts for most of the error reduction.

\paragraph{Sensitivity to geometric input.}

We run two uniform body-Euler updates, then change only the geometry seen by the third call. We compare the current state with the initial state, no 3D increment, a $5^\circ$ per-axis rotation perturbation, and a cyclic shift of the geometry by one view. The shift moves each pose and its local map together while preserving image order. All outputs use the same initial maps for reconstruction. We compare the direct outputs of the pose head for all five inputs. Table~\ref{tab:state_sensitivity} reports the angular difference and the camera-center displacement relative to Current. We use the first camera as reference and divide displacements by the initial median scene radius $s$. We average over non-anchor views and then over scenes.
\begin{table}[H]
\centering\small
\caption{Changing only the final Pi3 input. Rotation and center shifts are relative to Current. Distance is in cm on HiRoom and m on ETH3D.}
\label{tab:state_sensitivity}
\resizebox{\columnwidth}{!}{\begin{tabular}{@{}llrrrr@{}}\toprule
Dataset & Geometry & Rot.\ ($^\circ$) & Center ($10^{-3}s_0$) & F1 (\%) & Dist.\\\midrule
HiRoom & No 3D & 0.1660 & 5.5169 & 81.21 & 3.5516\\
HiRoom & Initial & 0.0212 & 1.1499 & 81.75 & 3.5472\\
HiRoom & Current & 0.0000 & 0.0000 & 81.70 & 3.5505\\
HiRoom & Rotated & 0.0446 & 1.6486 & 80.11 & 3.6698\\
HiRoom & Shifted & 0.3079 & 7.7829 & 80.33 & 3.6618\\
\midrule
ETH3D & No 3D & 0.3888 & 11.6220 & 73.37 & 0.4452\\
ETH3D & Initial & 0.0184 & 0.6966 & 73.58 & 0.4616\\
ETH3D & Current & 0.0000 & 0.0000 & 74.45 & 0.4554\\
ETH3D & Rotated & 0.0570 & 1.6145 & 73.92 & 0.4522\\
ETH3D & Shifted & 0.6308 & 12.7053 & 73.22 & 0.4571\\
\bottomrule\end{tabular}}
\end{table}

\begin{table*}[t]
\centering\small
\setlength{\tabcolsep}{4pt}
\caption{Pi3 geometry and update controls across all evaluation datasets. AUC and F1 are percentages; distance units are in the headers. Direct denotes endpoint replacement. Parentheses show absolute changes from the local Native (Ref.) row in each panel; green indicates improvement, red degradation, and gray a tie.}
\label{tab:pi3_core_design}
\textbf{(a) HiRoom and ETH3D}\par\smallskip
\fitmaintable{\begin{tabular}{@{}llllrrrrrrrr@{}}\toprule
ID & 3D encoding & Update & NFE & \multicolumn{4}{c}{HiRoom} & \multicolumn{4}{c}{ETH3D} \\
 & & & & AUC@3$\uparrow$ & AUC@30$\uparrow$ & F1$\uparrow$ & Dist.(cm)$\downarrow$ & AUC@3$\uparrow$ & AUC@30$\uparrow$ & F1$\uparrow$ & Dist.(m)$\downarrow$ \\\midrule
Ref. & Native & Native & 0 & 66.59 & 94.76 & 80.00 & 3.6879 & 31.75 & 85.07 & 72.42 & 0.4558 \\
A & None & Direct & 3 & 66.57\,{\scriptsize (\textcolor{loss}{-0.02})} & 94.76\,{\scriptsize (\textcolor{neutral}{+0.00})} & 81.21\,{\scriptsize (\textcolor{gain}{+1.21})} & 3.5544\,{\scriptsize (\textcolor{gain}{-0.1335})} & 31.75\,{\scriptsize (\textcolor{neutral}{+0.00})} & 85.07\,{\scriptsize (\textcolor{neutral}{+0.00})} & 72.72\,{\scriptsize (\textcolor{gain}{+0.30})} & 0.4570\,{\scriptsize (\textcolor{loss}{+0.0012})} \\
B & None & Euler & 3 & 66.57\,{\scriptsize (\textcolor{loss}{-0.02})} & 94.76\,{\scriptsize (\textcolor{neutral}{+0.00})} & 81.21\,{\scriptsize (\textcolor{gain}{+1.21})} & 3.5544\,{\scriptsize (\textcolor{gain}{-0.1335})} & 31.75\,{\scriptsize (\textcolor{neutral}{+0.00})} & 85.07\,{\scriptsize (\textcolor{neutral}{+0.00})} & 72.71\,{\scriptsize (\textcolor{gain}{+0.29})} & 0.4615\,{\scriptsize (\textcolor{loss}{+0.0057})} \\
C & Current & Direct & 3 & 67.68\,{\scriptsize (\textcolor{gain}{+1.09})} & 94.91\,{\scriptsize (\textcolor{gain}{+0.15})} & 81.91\,{\scriptsize (\textcolor{gain}{+1.91})} & 3.5451\,{\scriptsize (\textcolor{gain}{-0.1428})} & 29.81\,{\scriptsize (\textcolor{loss}{-1.94})} & 85.20\,{\scriptsize (\textcolor{gain}{+0.13})} & 74.36\,{\scriptsize (\textcolor{gain}{+1.94})} & 0.4565\,{\scriptsize (\textcolor{loss}{+0.0007})} \\
\rowcolor{oursgray}
D & Current & Euler & 3 & 67.42\,{\scriptsize (\textcolor{gain}{+0.83})} & 94.87\,{\scriptsize (\textcolor{gain}{+0.11})} & 82.74\,{\scriptsize (\textcolor{gain}{+2.74})} & 3.4595\,{\scriptsize (\textcolor{gain}{-0.2284})} & 29.87\,{\scriptsize (\textcolor{loss}{-1.88})} & 85.24\,{\scriptsize (\textcolor{gain}{+0.17})} & 74.28\,{\scriptsize (\textcolor{gain}{+1.86})} & 0.4482\,{\scriptsize (\textcolor{gain}{-0.0076})} \\
E & Fixed initial & Euler & 3 & 67.54\,{\scriptsize (\textcolor{gain}{+0.95})} & 94.89\,{\scriptsize (\textcolor{gain}{+0.13})} & 81.68\,{\scriptsize (\textcolor{gain}{+1.68})} & 3.5587\,{\scriptsize (\textcolor{gain}{-0.1292})} & 29.86\,{\scriptsize (\textcolor{loss}{-1.89})} & 85.21\,{\scriptsize (\textcolor{gain}{+0.14})} & 74.07\,{\scriptsize (\textcolor{gain}{+1.65})} & 0.4581\,{\scriptsize (\textcolor{loss}{+0.0023})} \\
B2 & None & RES2 & 3 & 66.57\,{\scriptsize (\textcolor{loss}{-0.02})} & 94.76\,{\scriptsize (\textcolor{neutral}{+0.00})} & 81.21\,{\scriptsize (\textcolor{gain}{+1.21})} & 3.5544\,{\scriptsize (\textcolor{gain}{-0.1335})} & 31.75\,{\scriptsize (\textcolor{neutral}{+0.00})} & 85.07\,{\scriptsize (\textcolor{neutral}{+0.00})} & 72.70\,{\scriptsize (\textcolor{gain}{+0.28})} & 0.4567\,{\scriptsize (\textcolor{loss}{+0.0009})} \\
D2 & Current & RES2 & 3 & 67.43\,{\scriptsize (\textcolor{gain}{+0.84})} & 94.87\,{\scriptsize (\textcolor{gain}{+0.11})} & 80.38\,{\scriptsize (\textcolor{gain}{+0.38})} & 3.6583\,{\scriptsize (\textcolor{gain}{-0.0296})} & 29.74\,{\scriptsize (\textcolor{loss}{-2.01})} & 85.19\,{\scriptsize (\textcolor{gain}{+0.12})} & 74.54\,{\scriptsize (\textcolor{gain}{+2.12})} & 0.4531\,{\scriptsize (\textcolor{gain}{-0.0027})} \\
B3 & None & UniPC2 & 3 & 66.57\,{\scriptsize (\textcolor{loss}{-0.02})} & 94.76\,{\scriptsize (\textcolor{neutral}{+0.00})} & 81.21\,{\scriptsize (\textcolor{gain}{+1.21})} & 3.5544\,{\scriptsize (\textcolor{gain}{-0.1335})} & 31.75\,{\scriptsize (\textcolor{neutral}{+0.00})} & 85.07\,{\scriptsize (\textcolor{neutral}{+0.00})} & 72.74\,{\scriptsize (\textcolor{gain}{+0.32})} & 0.4604\,{\scriptsize (\textcolor{loss}{+0.0046})} \\
D3 & Current & UniPC2 & 3 & 67.42\,{\scriptsize (\textcolor{gain}{+0.83})} & 94.85\,{\scriptsize (\textcolor{gain}{+0.09})} & 81.48\,{\scriptsize (\textcolor{gain}{+1.48})} & 3.5601\,{\scriptsize (\textcolor{gain}{-0.1278})} & 29.80\,{\scriptsize (\textcolor{loss}{-1.95})} & 85.21\,{\scriptsize (\textcolor{gain}{+0.14})} & 74.22\,{\scriptsize (\textcolor{gain}{+1.80})} & 0.4485\,{\scriptsize (\textcolor{gain}{-0.0073})} \\
\bottomrule\end{tabular}}
\par\medskip
\textbf{(b) DTU and ScanNet++}\par\smallskip
\fitmaintable{\begin{tabular}{@{}llllrrrrrrr@{}}\toprule
ID & 3D encoding & Update & NFE & \multicolumn{2}{c}{DTU pose} & \multicolumn{1}{c}{DTU reconstruction} & \multicolumn{4}{c}{ScanNet++} \\
 & & & & AUC@3$\uparrow$ & AUC@30$\uparrow$ & CD(mm)$\downarrow$ & AUC@3$\uparrow$ & AUC@30$\uparrow$ & F1$\uparrow$ & Dist.(m)$\downarrow$ \\\midrule
Ref. & Native & Native & 0 & 62.31 & 94.79 & 3.0272 & 54.16 & 93.50 & 66.06 & 0.0700 \\
A & None & Direct & 3 & 62.30\,{\scriptsize (\textcolor{loss}{-0.01})} & 94.79\,{\scriptsize (\textcolor{neutral}{+0.00})} & 2.7957\,{\scriptsize (\textcolor{gain}{-0.2315})} & 54.13\,{\scriptsize (\textcolor{loss}{-0.03})} & 93.50\,{\scriptsize (\textcolor{neutral}{+0.00})} & 66.65\,{\scriptsize (\textcolor{gain}{+0.59})} & 0.0688\,{\scriptsize (\textcolor{gain}{-0.0012})} \\
B & None & Euler & 3 & 62.30\,{\scriptsize (\textcolor{loss}{-0.01})} & 94.79\,{\scriptsize (\textcolor{neutral}{+0.00})} & 2.7957\,{\scriptsize (\textcolor{gain}{-0.2315})} & 54.13\,{\scriptsize (\textcolor{loss}{-0.03})} & 93.50\,{\scriptsize (\textcolor{neutral}{+0.00})} & 66.69\,{\scriptsize (\textcolor{gain}{+0.63})} & 0.0687\,{\scriptsize (\textcolor{gain}{-0.0013})} \\
C & Current & Direct & 3 & 62.26\,{\scriptsize (\textcolor{loss}{-0.05})} & 94.81\,{\scriptsize (\textcolor{gain}{+0.02})} & 2.8240\,{\scriptsize (\textcolor{gain}{-0.2032})} & 54.53\,{\scriptsize (\textcolor{gain}{+0.37})} & 93.55\,{\scriptsize (\textcolor{gain}{+0.05})} & 66.25\,{\scriptsize (\textcolor{gain}{+0.19})} & 0.0691\,{\scriptsize (\textcolor{gain}{-0.0009})} \\
\rowcolor{oursgray}
D & Current & Euler & 3 & 62.45\,{\scriptsize (\textcolor{gain}{+0.14})} & 94.84\,{\scriptsize (\textcolor{gain}{+0.05})} & 2.8031\,{\scriptsize (\textcolor{gain}{-0.2241})} & 54.47\,{\scriptsize (\textcolor{gain}{+0.31})} & 93.53\,{\scriptsize (\textcolor{gain}{+0.03})} & 65.75\,{\scriptsize (\textcolor{loss}{-0.31})} & 0.0692\,{\scriptsize (\textcolor{gain}{-0.0008})} \\
E & Fixed initial & Euler & 3 & 62.48\,{\scriptsize (\textcolor{gain}{+0.17})} & 94.83\,{\scriptsize (\textcolor{gain}{+0.04})} & 2.8214\,{\scriptsize (\textcolor{gain}{-0.2058})} & 54.57\,{\scriptsize (\textcolor{gain}{+0.41})} & 93.55\,{\scriptsize (\textcolor{gain}{+0.05})} & 65.71\,{\scriptsize (\textcolor{loss}{-0.35})} & 0.0691\,{\scriptsize (\textcolor{gain}{-0.0009})} \\
B2 & None & RES2 & 3 & 62.30\,{\scriptsize (\textcolor{loss}{-0.01})} & 94.79\,{\scriptsize (\textcolor{neutral}{+0.00})} & 2.7957\,{\scriptsize (\textcolor{gain}{-0.2315})} & 54.13\,{\scriptsize (\textcolor{loss}{-0.03})} & 93.50\,{\scriptsize (\textcolor{neutral}{+0.00})} & 66.69\,{\scriptsize (\textcolor{gain}{+0.63})} & 0.0687\,{\scriptsize (\textcolor{gain}{-0.0013})} \\
D2 & Current & RES2 & 3 & 62.47\,{\scriptsize (\textcolor{gain}{+0.16})} & 94.83\,{\scriptsize (\textcolor{gain}{+0.04})} & 2.8629\,{\scriptsize (\textcolor{gain}{-0.1643})} & 54.54\,{\scriptsize (\textcolor{gain}{+0.38})} & 93.54\,{\scriptsize (\textcolor{gain}{+0.04})} & 65.97\,{\scriptsize (\textcolor{loss}{-0.09})} & 0.0692\,{\scriptsize (\textcolor{gain}{-0.0008})} \\
B3 & None & UniPC2 & 3 & 62.30\,{\scriptsize (\textcolor{loss}{-0.01})} & 94.79\,{\scriptsize (\textcolor{neutral}{+0.00})} & 2.7957\,{\scriptsize (\textcolor{gain}{-0.2315})} & 54.13\,{\scriptsize (\textcolor{loss}{-0.03})} & 93.50\,{\scriptsize (\textcolor{neutral}{+0.00})} & 66.71\,{\scriptsize (\textcolor{gain}{+0.65})} & 0.0686\,{\scriptsize (\textcolor{gain}{-0.0014})} \\
D3 & Current & UniPC2 & 3 & 62.51\,{\scriptsize (\textcolor{gain}{+0.20})} & 94.83\,{\scriptsize (\textcolor{gain}{+0.04})} & 2.7973\,{\scriptsize (\textcolor{gain}{-0.2299})} & 54.56\,{\scriptsize (\textcolor{gain}{+0.40})} & 93.54\,{\scriptsize (\textcolor{gain}{+0.04})} & 65.65\,{\scriptsize (\textcolor{loss}{-0.41})} & 0.0695\,{\scriptsize (\textcolor{gain}{-0.0005})} \\
\bottomrule\end{tabular}}
\par\medskip
\textbf{(c) Ten-frame camera pose}\par\smallskip
\fitmaintable{\begin{tabular}{@{}llllrrrrrr@{}}\toprule
ID & 3D encoding & Update & NFE & \multicolumn{2}{c}{NRGBD} & \multicolumn{2}{c}{Sintel} & \multicolumn{2}{c}{TUM-Dynamic} \\
 & & & & AUC@3$\uparrow$ & AUC@30$\uparrow$ & AUC@3$\uparrow$ & AUC@30$\uparrow$ & AUC@3$\uparrow$ & AUC@30$\uparrow$ \\\midrule
Ref. & Native & Native & 0 & 76.54 & 97.02 & 16.98 & 59.44 & 21.02 & 67.88 \\
A & None & Direct & 3 & 76.54\,{\scriptsize (\textcolor{neutral}{+0.00})} & 97.02\,{\scriptsize (\textcolor{neutral}{+0.00})} & 16.98\,{\scriptsize (\textcolor{neutral}{+0.00})} & 59.44\,{\scriptsize (\textcolor{neutral}{+0.00})} & 21.02\,{\scriptsize (\textcolor{neutral}{+0.00})} & 67.89\,{\scriptsize (\textcolor{gain}{+0.01})} \\
B & None & Euler & 3 & 76.54\,{\scriptsize (\textcolor{neutral}{+0.00})} & 97.02\,{\scriptsize (\textcolor{neutral}{+0.00})} & 16.98\,{\scriptsize (\textcolor{neutral}{+0.00})} & 59.44\,{\scriptsize (\textcolor{neutral}{+0.00})} & 21.02\,{\scriptsize (\textcolor{neutral}{+0.00})} & 67.89\,{\scriptsize (\textcolor{gain}{+0.01})} \\
C & Current & Direct & 3 & 77.45\,{\scriptsize (\textcolor{gain}{+0.91})} & 97.14\,{\scriptsize (\textcolor{gain}{+0.12})} & 16.77\,{\scriptsize (\textcolor{loss}{-0.21})} & 60.11\,{\scriptsize (\textcolor{gain}{+0.67})} & 21.20\,{\scriptsize (\textcolor{gain}{+0.18})} & 67.24\,{\scriptsize (\textcolor{loss}{-0.64})} \\
\rowcolor{oursgray}
D & Current & Euler & 3 & 76.95\,{\scriptsize (\textcolor{gain}{+0.41})} & 97.09\,{\scriptsize (\textcolor{gain}{+0.07})} & 16.46\,{\scriptsize (\textcolor{loss}{-0.52})} & 60.26\,{\scriptsize (\textcolor{gain}{+0.82})} & 20.83\,{\scriptsize (\textcolor{loss}{-0.19})} & 67.13\,{\scriptsize (\textcolor{loss}{-0.75})} \\
E & Fixed initial & Euler & 3 & 77.20\,{\scriptsize (\textcolor{gain}{+0.66})} & 97.12\,{\scriptsize (\textcolor{gain}{+0.10})} & 16.56\,{\scriptsize (\textcolor{loss}{-0.42})} & 59.97\,{\scriptsize (\textcolor{gain}{+0.53})} & 20.83\,{\scriptsize (\textcolor{loss}{-0.19})} & 66.88\,{\scriptsize (\textcolor{loss}{-1.00})} \\
B2 & None & RES2 & 3 & 76.54\,{\scriptsize (\textcolor{neutral}{+0.00})} & 97.02\,{\scriptsize (\textcolor{neutral}{+0.00})} & 16.98\,{\scriptsize (\textcolor{neutral}{+0.00})} & 59.44\,{\scriptsize (\textcolor{neutral}{+0.00})} & 21.02\,{\scriptsize (\textcolor{neutral}{+0.00})} & 67.89\,{\scriptsize (\textcolor{gain}{+0.01})} \\
D2 & Current & RES2 & 3 & 77.28\,{\scriptsize (\textcolor{gain}{+0.74})} & 97.09\,{\scriptsize (\textcolor{gain}{+0.07})} & 16.83\,{\scriptsize (\textcolor{loss}{-0.15})} & 59.95\,{\scriptsize (\textcolor{gain}{+0.51})} & 20.37\,{\scriptsize (\textcolor{loss}{-0.65})} & 67.19\,{\scriptsize (\textcolor{loss}{-0.69})} \\
B3 & None & UniPC2 & 3 & 76.54\,{\scriptsize (\textcolor{neutral}{+0.00})} & 97.02\,{\scriptsize (\textcolor{neutral}{+0.00})} & 16.98\,{\scriptsize (\textcolor{neutral}{+0.00})} & 59.44\,{\scriptsize (\textcolor{neutral}{+0.00})} & 21.02\,{\scriptsize (\textcolor{neutral}{+0.00})} & 67.89\,{\scriptsize (\textcolor{gain}{+0.01})} \\
D3 & Current & UniPC2 & 3 & 77.20\,{\scriptsize (\textcolor{gain}{+0.66})} & 97.12\,{\scriptsize (\textcolor{gain}{+0.10})} & 16.93\,{\scriptsize (\textcolor{loss}{-0.05})} & 60.28\,{\scriptsize (\textcolor{gain}{+0.84})} & 20.46\,{\scriptsize (\textcolor{loss}{-0.56})} & 67.05\,{\scriptsize (\textcolor{loss}{-0.83})} \\
\bottomrule\end{tabular}}
\par\medskip
\end{table*}

Shifting the geometry changes the predicted rotations by $0.308^\circ$ on HiRoom and $0.631^\circ$ on ETH3D. Current exceeds Shifted by 1.37 and 1.23 F1 points, respectively. The paired 95\% scene bootstrap intervals are $[-1.12,3.85]$ and $[0.24,2.33]$ (50,000 resamples, seed 1212). Switching from initial to current geometry changes the rotations by only $0.021^\circ$ and $0.018^\circ$. The corresponding F1 differences are $-0.05$ and $+0.87$ points, with both intervals including zero. The predicted rotations change more when we assign geometry to the wrong views than when we switch from the initial to the current geometry.

We evaluate all five predictions directly from the pose head, before the terminal Euler update.

\subsection{Geometric Feedback and Pose Updates}
\paragraph{Geometric input and update rule.}
Table~\ref{tab:pi3_core_design} compares update rules at three calls. On all 30 HiRoom scenes, we also assembled the cloud from Pi3's initial poses and local maps using GeoPilot's assembly code, without refinement. Both AUC scores matched row B exactly in every scene. F1 and distance differed by less than 0.001 points and 0.0001\,cm, respectively. We therefore compare B with D to isolate geometric feedback under Euler. A versus C tests feedback under direct replacement, and C versus D tests the update rule. B2/D2 and B3/D3 test feedback under RES2 and UniPC2.

Row E computes the rotary increment once from the initial poses and maps. Comparing D with E isolates the effect of refreshing this encoding. Table~\ref{tab:pi3_core_design} covers ten controls on seven datasets, with separate DTU protocols for pose and reconstruction.

\paragraph{Geometric feedback.}
In the HiRoom control series, adding current-state geometry to direct replacement raises AUC@3 from 66.57\% to 67.68\% and F1 from 81.21\% to 81.91\% (A versus C). With Euler, current-state geometry raises F1 from 81.21\% to 82.74\% and lowers distance from 3.5544 to 3.4595\,cm (B versus D). Compared with fixed initial encoding, D improves F1 by 1.06 points and lowers distance by 0.0992\,cm relative to E.

On ETH3D, adding feedback to Euler raises F1 from 72.71\% to 74.28\% and reduces distance from 0.4615 to 0.4482\,m. AUC@3 falls from 31.75\% to 29.87\%. Refreshing the encoding also improves reconstruction over keeping it fixed (E, 74.07\% and 0.4581\,m).

\begin{figure*}[t]
\centering
\includegraphics[width=.96\textwidth]{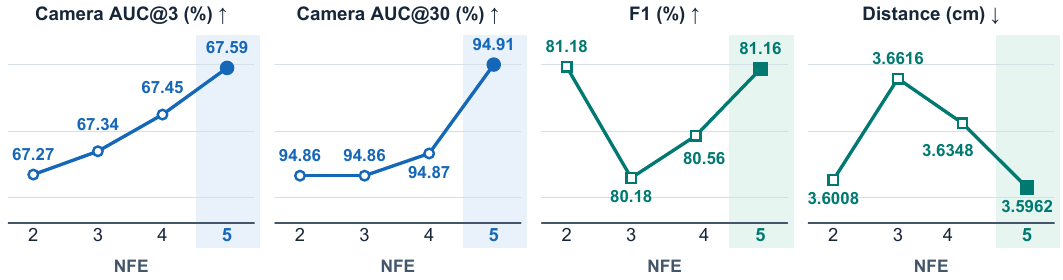}
\caption{\textbf{Pi3 on HiRoom with a uniform Brownian bridge.} Each point averages a separate run over 30 scenes with seed 0. Shading marks NFE=5, with four pose updates and a final endpoint prediction after initialization.}
\label{fig:endpoint_budget_brownian}
\end{figure*}

\begin{figure}[t]
\centering
\includegraphics[width=\columnwidth]{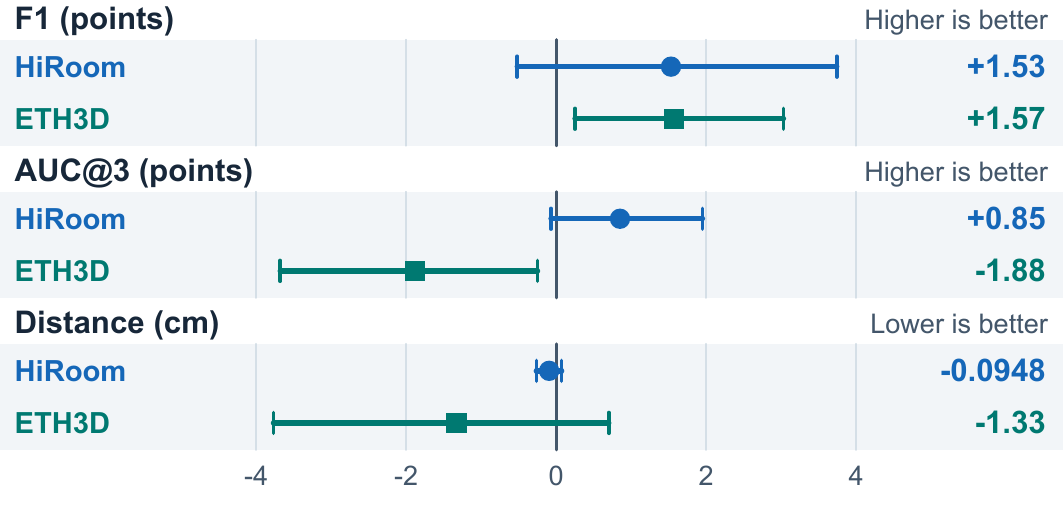}
\caption{\textbf{Adding geometric feedback to Pi3.} Mean changes with uniform Euler at NFE=3 (D minus B in Table~\ref{tab:pi3_core_design}). Bars show paired 95\% bootstrap intervals.}
\label{fig:feedback_intervals}
\end{figure}

\paragraph{Sampling versus direct replacement.}
On HiRoom, with geometric feedback enabled, Euler improves reconstruction over direct replacement: F1 rises from 81.91\% to 82.74\% and distance falls from 3.5451 to 3.4595\,cm (C versus D), although AUC@3 decreases from 67.68\% to 67.42\%. Adding geometry to RES2 raises camera AUC and lowers F1. With UniPC2, AUC and F1 rise along with a small increase in distance. On ETH3D, replacing C with D lowers distance from 0.4565 to 0.4482\,m but slightly lowers F1 from 74.36\% to 74.28\%. On DTU, the same replacement improves AUC@3 and Chamfer distance, whereas ScanNet++ favors direct replacement in both F1 and distance. For Euler versus direct replacement (D versus C), the paired 95\% bootstrap interval for the HiRoom F1 difference spans $-0.75$ to $+2.65$ points.

\paragraph{Results across datasets.}
On DTU, current-state Euler improves AUC@3 over no-feedback Euler (62.30\% to 62.45\%), but slightly increases Chamfer distance (2.7957 to 2.8031\,mm). On ScanNet++, it improves AUC@3 from 54.13\% to 54.47\% while reducing reconstruction F1 from 66.69\% to 65.75\%. On NRGBD, both camera AUC thresholds improve; on Sintel, AUC@30 improves while AUC@3 declines. TUM-Dynamic shows declines at both thresholds. 
\paragraph{Uncertainty across scenes.}
Figure~\ref{fig:feedback_intervals} compares Euler with and without feedback on HiRoom and ETH3D. On ETH3D, the 95\% bootstrap intervals for the F1 gain and the AUC@3 loss lie on opposite sides of zero. On HiRoom, mean F1 rises by 1.53 points, but the interval spans $-0.52$ to $+3.74$ points. The distance intervals include zero on both datasets.

\newpage
\paragraph{Pose and reconstruction accuracy.}
Pose and reconstruction accuracy can favor different budgets. In Fig.~\ref{fig:endpoint_budget_brownian}, the uniform Brownian bridge gives its highest AUC@3 and AUC@30 at five calls. Its F1 is nearly the same at two and five calls (81.18\% and 81.16\%).

\paragraph{Attention placement and feedback maps.}
Table~\ref{tab:core_geometry_placement} compares feedback in Pi3. Global attention uses the current poses to place points in a shared frame. Frame attention uses camera-local points without applying the poses. Each uses its own angular calibration. With updated maps, global feedback alone scores 7.16 F1 points above frame-only feedback and 6.59 above the combination. With global feedback, updating the maps raises F1 by 1.98 points and reduces distance by 0.1862\,cm. All four runs assemble the final cloud from the initial maps.
\begin{table}[H]
\centering\small
\caption{Pi3 feedback on HiRoom with uniform Euler (NFE=3). F1 is in percent and distance in cm.}
\label{tab:core_geometry_placement}
\setlength{\tabcolsep}{2.4pt}
\begin{tabular}{@{}lllrr@{}}\toprule
Attention & Coordinates & Maps & F1$\uparrow$ & Dist.$\downarrow$\\\midrule
Global & Shared & Updated & 82.74 & 3.4595 \\
Global & Shared & Fixed & 80.76 & 3.6457 \\
Frame & Local & Updated & 75.58 & 3.9747 \\
Both & Local + shared & Updated & 76.15 & 3.9641 \\
\bottomrule\end{tabular}\end{table}

\paragraph{Poses and local maps at readout.}
In a separate run we reconstruct each scene four ways from the same trajectory (Table~\ref{tab:readout_result_grid}). Holding initial maps fixed, the final poses raise F1 from 81.21 to 81.70 on HiRoom and from 73.33 to 74.52 on ETH3D. With final poses, switching to final maps lowers HiRoom F1 to 81.19 but raises ETH3D F1 to 75.29.

\begin{table*}[t]
\centering
\caption{\textbf{Feedback placement in Pi3 and VGGT.} We apply feedback to all global layers or the last two. Parentheses show changes from each model's published native scores~\cite{liu2026loopvggt}. AUC and F1 are percentages. Dataset headers give distance units.}
\label{tab:backbone_transfer_design}
\fontsize{8.7}{10.1}\selectfont
\setlength{\tabcolsep}{1.7pt}
\renewcommand{\arraystretch}{1.08}
\fitmaintable{\begin{tabular}{@{}l*{15}{c}@{}}\toprule
& \multicolumn{4}{c}{HiRoom (cm)} & \multicolumn{4}{c}{ETH3D (m)} & \multicolumn{3}{c}{DTU (mm)} & \multicolumn{4}{c}{ScanNet++ (m)} \\
\cmidrule(lr){2-5}\cmidrule(lr){6-9}\cmidrule(lr){10-12}\cmidrule(lr){13-16}
Sampler / layers & AUC$_{3}$ & AUC$_{30}$ & F1 & Dist. & AUC$_{3}$ & AUC$_{30}$ & F1 & Dist. & AUC$_{3}$ & AUC$_{30}$ & CD & AUC$_{3}$ & AUC$_{30}$ & F1 & Dist. \\\midrule
\rowcolor{oursgray}\textbf{Pi3 native} & 66.80 & 94.78 & 80.41 & 3.69 & 31.95 & 85.11 & 73.41 & 0.4483 & 62.36 & 94.79 & 2.9933 & 54.11 & 93.49 & 65.75 & 0.0701 \\
Euler / all & \shortstack[c]{67.45\\[-1pt]{\scriptsize (\textcolor{gain}{+0.65})}} & \shortstack[c]{94.88\\[-1pt]{\scriptsize (\textcolor{gain}{+0.10})}} & \shortstack[c]{80.58\\[-1pt]{\scriptsize (\textcolor{gain}{+0.17})}} & \shortstack[c]{3.6235\\[-1pt]{\scriptsize (\textcolor{gain}{-0.0665})}} & \shortstack[c]{29.77\\[-1pt]{\scriptsize (\textcolor{loss}{-2.18})}} & \shortstack[c]{85.21\\[-1pt]{\scriptsize (\textcolor{gain}{+0.10})}} & \shortstack[c]{74.29\\[-1pt]{\scriptsize (\textcolor{gain}{+0.88})}} & \shortstack[c]{0.4480\\[-1pt]{\scriptsize (\textcolor{gain}{-0.0003})}} & \shortstack[c]{62.45\\[-1pt]{\scriptsize (\textcolor{gain}{+0.09})}} & \shortstack[c]{94.84\\[-1pt]{\scriptsize (\textcolor{gain}{+0.05})}} & \shortstack[c]{2.8031\\[-1pt]{\scriptsize (\textcolor{gain}{-0.1902})}} & \shortstack[c]{54.62\\[-1pt]{\scriptsize (\textcolor{gain}{+0.51})}} & \shortstack[c]{93.55\\[-1pt]{\scriptsize (\textcolor{gain}{+0.06})}} & \shortstack[c]{66.43\\[-1pt]{\scriptsize (\textcolor{gain}{+0.68})}} & \shortstack[c]{0.0685\\[-1pt]{\scriptsize (\textcolor{gain}{-0.0016})}} \\
\rowcolor{blue!3}Euler / last 2 & \shortstack[c]{67.42\\[-1pt]{\scriptsize (\textcolor{gain}{+0.62})}} & \shortstack[c]{94.89\\[-1pt]{\scriptsize (\textcolor{gain}{+0.11})}} & \shortstack[c]{80.39\\[-1pt]{\scriptsize (\textcolor{loss}{-0.02})}} & \shortstack[c]{3.6572\\[-1pt]{\scriptsize (\textcolor{gain}{-0.0328})}} & \shortstack[c]{30.60\\[-1pt]{\scriptsize (\textcolor{loss}{-1.35})}} & \shortstack[c]{84.95\\[-1pt]{\scriptsize (\textcolor{loss}{-0.16})}} & \shortstack[c]{72.79\\[-1pt]{\scriptsize (\textcolor{loss}{-0.62})}} & \shortstack[c]{0.4601\\[-1pt]{\scriptsize (\textcolor{loss}{+0.0118})}} & \shortstack[c]{62.48\\[-1pt]{\scriptsize (\textcolor{gain}{+0.12})}} & \shortstack[c]{94.81\\[-1pt]{\scriptsize (\textcolor{gain}{+0.02})}} & \shortstack[c]{2.8170\\[-1pt]{\scriptsize (\textcolor{gain}{-0.1763})}} & \shortstack[c]{54.98\\[-1pt]{\scriptsize (\textcolor{gain}{+0.87})}} & \shortstack[c]{93.59\\[-1pt]{\scriptsize (\textcolor{gain}{+0.10})}} & \shortstack[c]{67.05\\[-1pt]{\scriptsize (\textcolor{gain}{+1.30})}} & \shortstack[c]{0.0683\\[-1pt]{\scriptsize (\textcolor{gain}{-0.0018})}} \\
UniPC2 / all & \shortstack[c]{67.42\\[-1pt]{\scriptsize (\textcolor{gain}{+0.62})}} & \shortstack[c]{94.85\\[-1pt]{\scriptsize (\textcolor{gain}{+0.07})}} & \shortstack[c]{81.48\\[-1pt]{\scriptsize (\textcolor{gain}{+1.07})}} & \shortstack[c]{3.5601\\[-1pt]{\scriptsize (\textcolor{gain}{-0.1299})}} & \shortstack[c]{29.80\\[-1pt]{\scriptsize (\textcolor{loss}{-2.15})}} & \shortstack[c]{85.21\\[-1pt]{\scriptsize (\textcolor{gain}{+0.10})}} & \shortstack[c]{74.19\\[-1pt]{\scriptsize (\textcolor{gain}{+0.78})}} & \shortstack[c]{0.4553\\[-1pt]{\scriptsize (\textcolor{loss}{+0.0070})}} & \shortstack[c]{62.51\\[-1pt]{\scriptsize (\textcolor{gain}{+0.15})}} & \shortstack[c]{94.83\\[-1pt]{\scriptsize (\textcolor{gain}{+0.04})}} & \shortstack[c]{2.7973\\[-1pt]{\scriptsize (\textcolor{gain}{-0.1960})}} & \shortstack[c]{54.60\\[-1pt]{\scriptsize (\textcolor{gain}{+0.49})}} & \shortstack[c]{93.54\\[-1pt]{\scriptsize (\textcolor{gain}{+0.05})}} & \shortstack[c]{65.88\\[-1pt]{\scriptsize (\textcolor{gain}{+0.13})}} & \shortstack[c]{0.0690\\[-1pt]{\scriptsize (\textcolor{gain}{-0.0011})}} \\
\rowcolor{blue!3}UniPC2 / last 2 & \shortstack[c]{67.39\\[-1pt]{\scriptsize (\textcolor{gain}{+0.59})}} & \shortstack[c]{94.88\\[-1pt]{\scriptsize (\textcolor{gain}{+0.10})}} & \shortstack[c]{80.39\\[-1pt]{\scriptsize (\textcolor{loss}{-0.02})}} & \shortstack[c]{3.6565\\[-1pt]{\scriptsize (\textcolor{gain}{-0.0335})}} & \shortstack[c]{30.51\\[-1pt]{\scriptsize (\textcolor{loss}{-1.44})}} & \shortstack[c]{84.94\\[-1pt]{\scriptsize (\textcolor{loss}{-0.17})}} & \shortstack[c]{72.69\\[-1pt]{\scriptsize (\textcolor{loss}{-0.72})}} & \shortstack[c]{0.4608\\[-1pt]{\scriptsize (\textcolor{loss}{+0.0125})}} & \shortstack[c]{62.49\\[-1pt]{\scriptsize (\textcolor{gain}{+0.13})}} & \shortstack[c]{94.81\\[-1pt]{\scriptsize (\textcolor{gain}{+0.02})}} & \shortstack[c]{2.8166\\[-1pt]{\scriptsize (\textcolor{gain}{-0.1767})}} & \shortstack[c]{54.99\\[-1pt]{\scriptsize (\textcolor{gain}{+0.88})}} & \shortstack[c]{93.59\\[-1pt]{\scriptsize (\textcolor{gain}{+0.10})}} & \shortstack[c]{67.10\\[-1pt]{\scriptsize (\textcolor{gain}{+1.35})}} & \shortstack[c]{0.0683\\[-1pt]{\scriptsize (\textcolor{gain}{-0.0018})}} \\
SA-Solver / all & \shortstack[c]{67.34\\[-1pt]{\scriptsize (\textcolor{gain}{+0.54})}} & \shortstack[c]{94.86\\[-1pt]{\scriptsize (\textcolor{gain}{+0.08})}} & \shortstack[c]{82.40\\[-1pt]{\scriptsize (\textcolor{gain}{+1.99})}} & \shortstack[c]{3.5066\\[-1pt]{\scriptsize (\textcolor{gain}{-0.1834})}} & \shortstack[c]{29.83\\[-1pt]{\scriptsize (\textcolor{loss}{-2.12})}} & \shortstack[c]{85.17\\[-1pt]{\scriptsize (\textcolor{gain}{+0.06})}} & \shortstack[c]{74.17\\[-1pt]{\scriptsize (\textcolor{gain}{+0.76})}} & \shortstack[c]{0.4508\\[-1pt]{\scriptsize (\textcolor{loss}{+0.0025})}} & \shortstack[c]{62.38\\[-1pt]{\scriptsize (\textcolor{gain}{+0.02})}} & \shortstack[c]{94.82\\[-1pt]{\scriptsize (\textcolor{gain}{+0.03})}} & \shortstack[c]{2.8018\\[-1pt]{\scriptsize (\textcolor{gain}{-0.1915})}} & \shortstack[c]{54.53\\[-1pt]{\scriptsize (\textcolor{gain}{+0.42})}} & \shortstack[c]{93.54\\[-1pt]{\scriptsize (\textcolor{gain}{+0.05})}} & \shortstack[c]{65.77\\[-1pt]{\scriptsize (\textcolor{gain}{+0.02})}} & \shortstack[c]{0.0692\\[-1pt]{\scriptsize (\textcolor{gain}{-0.0009})}} \\
\rowcolor{blue!3}SA-Solver / last 2 & \shortstack[c]{67.41\\[-1pt]{\scriptsize (\textcolor{gain}{+0.61})}} & \shortstack[c]{94.89\\[-1pt]{\scriptsize (\textcolor{gain}{+0.11})}} & \shortstack[c]{80.37\\[-1pt]{\scriptsize (\textcolor{loss}{-0.04})}} & \shortstack[c]{3.6585\\[-1pt]{\scriptsize (\textcolor{gain}{-0.0315})}} & \shortstack[c]{30.54\\[-1pt]{\scriptsize (\textcolor{loss}{-1.41})}} & \shortstack[c]{84.94\\[-1pt]{\scriptsize (\textcolor{loss}{-0.17})}} & \shortstack[c]{72.66\\[-1pt]{\scriptsize (\textcolor{loss}{-0.75})}} & \shortstack[c]{0.4604\\[-1pt]{\scriptsize (\textcolor{loss}{+0.0121})}} & \shortstack[c]{62.46\\[-1pt]{\scriptsize (\textcolor{gain}{+0.10})}} & \shortstack[c]{94.81\\[-1pt]{\scriptsize (\textcolor{gain}{+0.02})}} & \shortstack[c]{2.8089\\[-1pt]{\scriptsize (\textcolor{gain}{-0.1844})}} & \shortstack[c]{54.99\\[-1pt]{\scriptsize (\textcolor{gain}{+0.88})}} & \shortstack[c]{93.59\\[-1pt]{\scriptsize (\textcolor{gain}{+0.10})}} & \shortstack[c]{67.06\\[-1pt]{\scriptsize (\textcolor{gain}{+1.31})}} & \shortstack[c]{0.0683\\[-1pt]{\scriptsize (\textcolor{gain}{-0.0018})}} \\
\midrule
\rowcolor{oursgray}\textbf{VGGT native} & 48.19 & 88.02 & 53.79 & 10.33 & 29.42 & 81.68 & 62.86 & 0.5748 & 79.66 & 85.26 & 1.9405 & 59.55 & 94.37 & 67.40 & 0.0791 \\
Euler / all & \shortstack[c]{48.18\\[-1pt]{\scriptsize (\textcolor{loss}{-0.01})}} & \shortstack[c]{88.02\\[-1pt]{\scriptsize (\textcolor{neutral}{+0.00})}} & \shortstack[c]{56.11\\[-1pt]{\scriptsize (\textcolor{gain}{+2.32})}} & \shortstack[c]{9.9662\\[-1pt]{\scriptsize (\textcolor{gain}{-0.3638})}} & \shortstack[c]{27.85\\[-1pt]{\scriptsize (\textcolor{loss}{-1.57})}} & \shortstack[c]{82.16\\[-1pt]{\scriptsize (\textcolor{gain}{+0.48})}} & \shortstack[c]{62.44\\[-1pt]{\scriptsize (\textcolor{loss}{-0.42})}} & \shortstack[c]{0.5793\\[-1pt]{\scriptsize (\textcolor{loss}{+0.0045})}} & \shortstack[c]{79.54\\[-1pt]{\scriptsize (\textcolor{loss}{-0.12})}} & \shortstack[c]{85.26\\[-1pt]{\scriptsize (\textcolor{neutral}{+0.00})}} & \shortstack[c]{1.8871\\[-1pt]{\scriptsize (\textcolor{gain}{-0.0534})}} & \shortstack[c]{58.37\\[-1pt]{\scriptsize (\textcolor{loss}{-1.18})}} & \shortstack[c]{94.17\\[-1pt]{\scriptsize (\textcolor{loss}{-0.20})}} & \shortstack[c]{66.79\\[-1pt]{\scriptsize (\textcolor{loss}{-0.61})}} & \shortstack[c]{0.0802\\[-1pt]{\scriptsize (\textcolor{loss}{+0.0011})}} \\
\rowcolor{blue!3}Euler / last 2 & \shortstack[c]{48.20\\[-1pt]{\scriptsize (\textcolor{gain}{+0.01})}} & \shortstack[c]{88.04\\[-1pt]{\scriptsize (\textcolor{gain}{+0.02})}} & \shortstack[c]{56.45\\[-1pt]{\scriptsize (\textcolor{gain}{+2.66})}} & \shortstack[c]{9.9907\\[-1pt]{\scriptsize (\textcolor{gain}{-0.3393})}} & \shortstack[c]{29.25\\[-1pt]{\scriptsize (\textcolor{loss}{-0.17})}} & \shortstack[c]{81.75\\[-1pt]{\scriptsize (\textcolor{gain}{+0.07})}} & \shortstack[c]{62.95\\[-1pt]{\scriptsize (\textcolor{gain}{+0.09})}} & \shortstack[c]{0.5563\\[-1pt]{\scriptsize (\textcolor{gain}{-0.0185})}} & \shortstack[c]{79.65\\[-1pt]{\scriptsize (\textcolor{loss}{-0.01})}} & \shortstack[c]{85.26\\[-1pt]{\scriptsize (\textcolor{neutral}{+0.00})}} & \shortstack[c]{1.9322\\[-1pt]{\scriptsize (\textcolor{gain}{-0.0083})}} & \shortstack[c]{59.61\\[-1pt]{\scriptsize (\textcolor{gain}{+0.06})}} & \shortstack[c]{94.39\\[-1pt]{\scriptsize (\textcolor{gain}{+0.02})}} & \shortstack[c]{67.75\\[-1pt]{\scriptsize (\textcolor{gain}{+0.35})}} & \shortstack[c]{0.0790\\[-1pt]{\scriptsize (\textcolor{gain}{-0.0001})}} \\
UniPC2 / all & \shortstack[c]{48.20\\[-1pt]{\scriptsize (\textcolor{gain}{+0.01})}} & \shortstack[c]{88.04\\[-1pt]{\scriptsize (\textcolor{gain}{+0.02})}} & \shortstack[c]{55.60\\[-1pt]{\scriptsize (\textcolor{gain}{+1.81})}} & \shortstack[c]{9.8568\\[-1pt]{\scriptsize (\textcolor{gain}{-0.4732})}} & \shortstack[c]{27.94\\[-1pt]{\scriptsize (\textcolor{loss}{-1.48})}} & \shortstack[c]{82.06\\[-1pt]{\scriptsize (\textcolor{gain}{+0.38})}} & \shortstack[c]{62.92\\[-1pt]{\scriptsize (\textcolor{gain}{+0.06})}} & \shortstack[c]{0.5682\\[-1pt]{\scriptsize (\textcolor{gain}{-0.0066})}} & \shortstack[c]{79.59\\[-1pt]{\scriptsize (\textcolor{loss}{-0.07})}} & \shortstack[c]{85.27\\[-1pt]{\scriptsize (\textcolor{gain}{+0.01})}} & \shortstack[c]{1.8776\\[-1pt]{\scriptsize (\textcolor{gain}{-0.0629})}} & \shortstack[c]{58.43\\[-1pt]{\scriptsize (\textcolor{loss}{-1.12})}} & \shortstack[c]{94.18\\[-1pt]{\scriptsize (\textcolor{loss}{-0.19})}} & \shortstack[c]{66.59\\[-1pt]{\scriptsize (\textcolor{loss}{-0.81})}} & \shortstack[c]{0.0804\\[-1pt]{\scriptsize (\textcolor{loss}{+0.0013})}} \\
\rowcolor{blue!3}UniPC2 / last 2 & \shortstack[c]{48.09\\[-1pt]{\scriptsize (\textcolor{loss}{-0.10})}} & \shortstack[c]{88.08\\[-1pt]{\scriptsize (\textcolor{gain}{+0.06})}} & \shortstack[c]{55.41\\[-1pt]{\scriptsize (\textcolor{gain}{+1.62})}} & \shortstack[c]{9.9690\\[-1pt]{\scriptsize (\textcolor{gain}{-0.3610})}} & \shortstack[c]{29.18\\[-1pt]{\scriptsize (\textcolor{loss}{-0.24})}} & \shortstack[c]{81.81\\[-1pt]{\scriptsize (\textcolor{gain}{+0.13})}} & \shortstack[c]{63.02\\[-1pt]{\scriptsize (\textcolor{gain}{+0.16})}} & \shortstack[c]{0.5637\\[-1pt]{\scriptsize (\textcolor{gain}{-0.0111})}} & \shortstack[c]{79.61\\[-1pt]{\scriptsize (\textcolor{loss}{-0.05})}} & \shortstack[c]{85.26\\[-1pt]{\scriptsize (\textcolor{neutral}{+0.00})}} & \shortstack[c]{1.9057\\[-1pt]{\scriptsize (\textcolor{gain}{-0.0348})}} & \shortstack[c]{59.61\\[-1pt]{\scriptsize (\textcolor{gain}{+0.06})}} & \shortstack[c]{94.38\\[-1pt]{\scriptsize (\textcolor{gain}{+0.01})}} & \shortstack[c]{67.74\\[-1pt]{\scriptsize (\textcolor{gain}{+0.34})}} & \shortstack[c]{0.0789\\[-1pt]{\scriptsize (\textcolor{gain}{-0.0002})}} \\
SA-Solver / all & \shortstack[c]{48.17\\[-1pt]{\scriptsize (\textcolor{loss}{-0.02})}} & \shortstack[c]{88.03\\[-1pt]{\scriptsize (\textcolor{gain}{+0.01})}} & \shortstack[c]{56.19\\[-1pt]{\scriptsize (\textcolor{gain}{+2.40})}} & \shortstack[c]{9.8636\\[-1pt]{\scriptsize (\textcolor{gain}{-0.4664})}} & \shortstack[c]{27.98\\[-1pt]{\scriptsize (\textcolor{loss}{-1.44})}} & \shortstack[c]{81.97\\[-1pt]{\scriptsize (\textcolor{gain}{+0.29})}} & \shortstack[c]{62.52\\[-1pt]{\scriptsize (\textcolor{loss}{-0.34})}} & \shortstack[c]{0.5593\\[-1pt]{\scriptsize (\textcolor{gain}{-0.0155})}} & \shortstack[c]{79.56\\[-1pt]{\scriptsize (\textcolor{loss}{-0.10})}} & \shortstack[c]{85.27\\[-1pt]{\scriptsize (\textcolor{gain}{+0.01})}} & \shortstack[c]{1.9030\\[-1pt]{\scriptsize (\textcolor{gain}{-0.0375})}} & \shortstack[c]{58.47\\[-1pt]{\scriptsize (\textcolor{loss}{-1.08})}} & \shortstack[c]{94.19\\[-1pt]{\scriptsize (\textcolor{loss}{-0.18})}} & \shortstack[c]{66.63\\[-1pt]{\scriptsize (\textcolor{loss}{-0.77})}} & \shortstack[c]{0.0803\\[-1pt]{\scriptsize (\textcolor{loss}{+0.0012})}} \\
\rowcolor{blue!3}SA-Solver / last 2 & \shortstack[c]{48.07\\[-1pt]{\scriptsize (\textcolor{loss}{-0.12})}} & \shortstack[c]{88.08\\[-1pt]{\scriptsize (\textcolor{gain}{+0.06})}} & \shortstack[c]{55.39\\[-1pt]{\scriptsize (\textcolor{gain}{+1.60})}} & \shortstack[c]{9.9350\\[-1pt]{\scriptsize (\textcolor{gain}{-0.3950})}} & \shortstack[c]{29.21\\[-1pt]{\scriptsize (\textcolor{loss}{-0.21})}} & \shortstack[c]{81.82\\[-1pt]{\scriptsize (\textcolor{gain}{+0.14})}} & \shortstack[c]{63.14\\[-1pt]{\scriptsize (\textcolor{gain}{+0.28})}} & \shortstack[c]{0.5635\\[-1pt]{\scriptsize (\textcolor{gain}{-0.0113})}} & \shortstack[c]{79.61\\[-1pt]{\scriptsize (\textcolor{loss}{-0.05})}} & \shortstack[c]{85.26\\[-1pt]{\scriptsize (\textcolor{neutral}{+0.00})}} & \shortstack[c]{1.9392\\[-1pt]{\scriptsize (\textcolor{gain}{-0.0013})}} & \shortstack[c]{59.60\\[-1pt]{\scriptsize (\textcolor{gain}{+0.05})}} & \shortstack[c]{94.38\\[-1pt]{\scriptsize (\textcolor{gain}{+0.01})}} & \shortstack[c]{67.52\\[-1pt]{\scriptsize (\textcolor{gain}{+0.12})}} & \shortstack[c]{0.0791\\[-1pt]{\scriptsize (\textcolor{neutral}{+0.0000})}} \\
\bottomrule
\end{tabular}}
\end{table*}

\subsection{Backbones and Feedback Placement}
Table~\ref{tab:backbone_transfer_design} compares feedback in all global layers and the last two with Euler, UniPC2, and SA-Solver. Pi3 updates its local maps. VGGT back-projects the initial depth using the initial intrinsics and keeps these maps fixed. It transforms them with the current poses for feedback and the final poses for reconstruction.

\begin{figure*}[t]
\centering
\includegraphics[width=.96\textwidth]{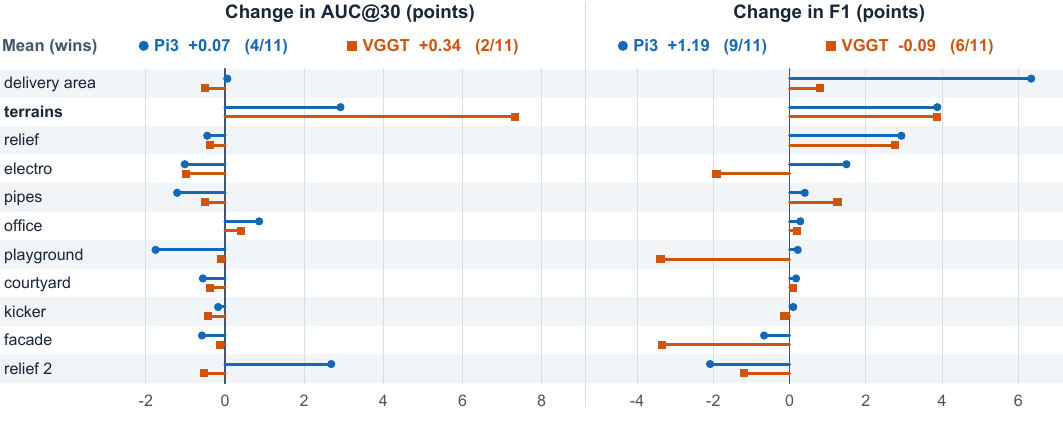}
\caption{\textbf{Uniform Euler on ETH3D (NFE=3).} Changes are relative to local native runs without looping. Headers report the mean change and the number of scenes that improve. Both models use feedback in all global layers.}
\label{fig:scenechanges}
\end{figure*}

\paragraph{Feedback depth in Pi3.}
Restricting feedback to the last two global layers improves both camera AUC thresholds and reconstruction on ScanNet++ for all three samplers. Euler raises F1 from 66.43\% to 67.05\%, while UniPC2 and SA-Solver reach 67.10\% and 67.06\%. All three give 0.0683\,m distance. The corresponding F1 gains over all-layer feedback are 0.62, 1.22, and 1.29 points.

The same restriction reduces reconstruction accuracy on HiRoom and ETH3D. On HiRoom, the F1 loss is 0.19 points for Euler, 1.09 for UniPC2, and 2.03 for SA-Solver. On ETH3D, AUC@3 increases by 0.71--0.83 points, but AUC@30 and both reconstruction metrics worsen. All-layer feedback also gives lower DTU Chamfer distance for every sampler, although the AUC@3 changes differ across samplers.

\begin{figure*}[t]
\centering
\includegraphics[width=.96\textwidth]{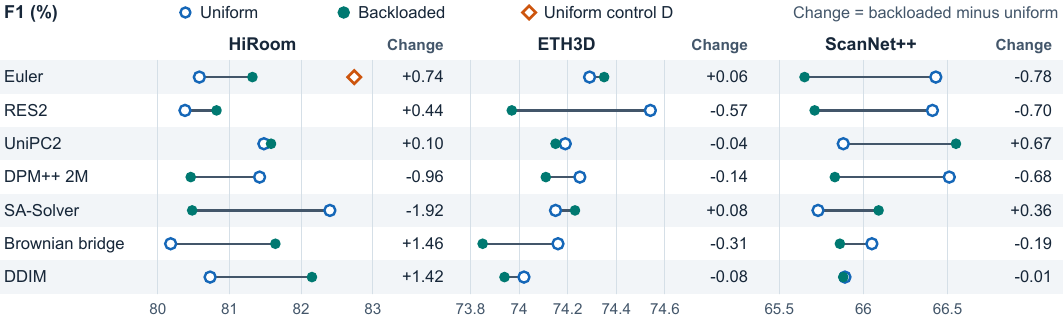}
\caption{\textbf{Time allocation at NFE=3.} Lines connect uniform and backloaded runs from the original paired sweep. Changes are in F1 points. The diamond marks the separate HiRoom Euler control used in Table~\ref{tab:main_reconstruction}. Stochastic samplers use one seed.}
\label{fig:timepairs}
\end{figure*}
\begin{figure*}[t]
\centering
\includegraphics[width=.96\textwidth]{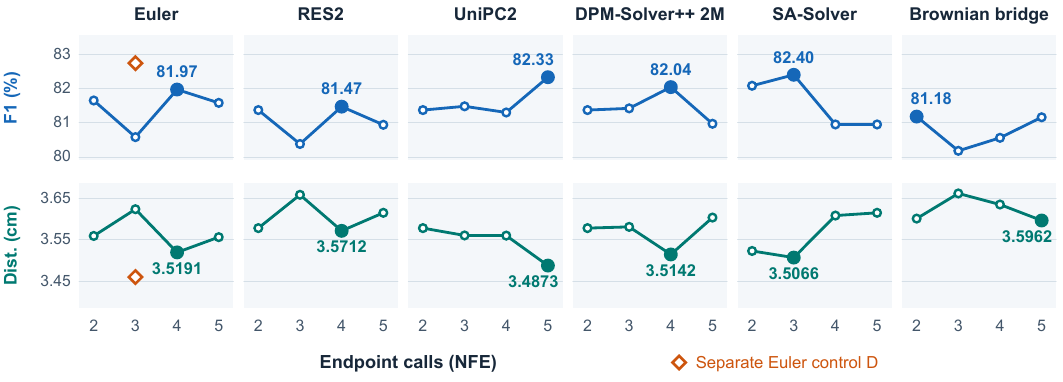}
\caption{\textbf{Uniform sampling on 30 HiRoom scenes.} Filled circles mark the best result for each sampler in the original sweep. The diamond shows the separate Euler control (Table~\ref{tab:pi3_core_design}, D). Stochastic samplers use one seed.}
\label{fig:uniform_budget_review}
\end{figure*}

\begin{table*}[t]
\centering\small
\setlength{\tabcolsep}{4pt}
\caption{Random-increment controls on HiRoom at NFE=3. U/N: uniform/backloaded. Drift settings are fixed within each off/on pair. On reports mean $\pm$ sample standard deviation over five sampling seeds; off is one deterministic run. F1 is in percent and distance in cm.}
\label{tab:noise_increment_main}
\fitmaintable{\begin{tabular}{@{}llrrrr@{}}\toprule
Sampler & Grid & F1 off & F1 on & Dist. off & Dist. on\\\midrule
Brownian & U & 82.25 & $81.32\pm0.89$ & 3.5127 & $3.5750\pm0.0675$\\
Brownian & N & 80.60 & $81.49\pm0.42$ & 3.6338 & $3.5712\pm0.0327$\\
SA-Solver & U & 80.61 & $81.78\pm0.29$ & 3.6548 & $3.5345\pm0.0240$\\
SA-Solver & N & 81.26 & $80.86\pm0.60$ & 3.5739 & $3.6154\pm0.0464$\\
\bottomrule\end{tabular}}
\end{table*}

\paragraph{Feedback depth in VGGT.}
With fixed initialization depth, all six VGGT configurations improve HiRoom F1 and distance over the published Native reference. Restricting feedback to the last two global layers raises F1 only for Euler (56.11\% to 56.45\%); it lowers F1 for UniPC2 and SA-Solver and increases distance for all three. The matched local baseline gives 55.87\% F1 without fusion. Both Euler configurations exceed this local baseline.

On ScanNet++, using the last two layers improves both AUC scores and both reconstruction metrics for all three samplers. Only this placement beats Native in F1 for all three. On ETH3D, it raises AUC@3 and F1 but lowers AUC@30. Distance improves for Euler and UniPC2. On DTU, all-layer feedback gives lower Chamfer distance, while the last two layers give slightly higher AUC@3.

\paragraph{Which scenes improve?}
Figure~\ref{fig:scenechanges} shows the changes on all 11 ETH3D scenes. Pi3 gains 1.19 F1 points on average and improves on nine scenes. VGGT improves on six, yet its mean F1 falls by 0.09 points. Its mean AUC@30 rises by 0.34 points, largely because it gains 7.33 points on \emph{terrains}. Across the other ten scenes, VGGT loses 0.36 AUC@30 points on average.

\paragraph{One prediction or three?}
We run uniform Euler separately at NFE=1 and NFE=3 with feedback in all global layers. The three-call Pi3 results are from control D (Table~\ref{tab:pi3_core_design}). On HiRoom, F1 rises from 81.68\% to 82.74\% for Pi3 and from 55.83\% to 56.11\% for VGGT. On ETH3D, F1 rises from 74.10\% to 74.28\% for Pi3 and falls from 62.62\% to 62.44\% for VGGT. All four paired 95\% bootstrap intervals for F1 changes include zero. AUC@3 changes by less than 0.13 points.

\subsection{Sampling Rules and Time Allocation}
We compare seven samplers with the same Pi3 predictor. Euler updates poses in the current body frame. The other six use the initial pose chart. For each sampler, we compare time grids at equal NFE.

\begin{table*}[t]\centering\small
\setlength{\tabcolsep}{4pt}
\caption{\textbf{Reconstruction with and without internal looping.} RAW and LoopVGGT changes use their respective published baselines~\cite{liu2026loopvggt}. Green denotes improvement and red degradation. RAW uses the original paired sweep.}
\label{tab:loop_backbone_reconstruction}
\fitmaintable{\begin{tabular}{@{}lllrrrrrrr@{}}\toprule
Base execution & Sampler & Grid & \multicolumn{2}{c}{HiRoom} & \multicolumn{2}{c}{ETH3D} & DTU & \multicolumn{2}{c}{ScanNet++} \\
\cmidrule(lr){4-5}\cmidrule(lr){6-7}\cmidrule(lr){8-8}\cmidrule(lr){9-10}
 & & & F1 (\%)$\uparrow$ & Dist.(cm)$\downarrow$ & F1 (\%)$\uparrow$ & Dist.(m)$\downarrow$ & CD(mm)$\downarrow$ & F1 (\%)$\uparrow$ & Dist.(m)$\downarrow$ \\\midrule
RAW & Euler & U & 80.58\,{\scriptsize (\textcolor{gain}{+0.17})} & 3.6235\,{\scriptsize (\textcolor{gain}{-0.0665})} & 74.29\,{\scriptsize (\textcolor{gain}{+0.88})} & 0.4480\,{\scriptsize (\textcolor{gain}{-0.0003})} & 2.8031\,{\scriptsize (\textcolor{gain}{-0.1902})} & 66.43\,{\scriptsize (\textcolor{gain}{+0.68})} & 0.0685\,{\scriptsize (\textcolor{gain}{-0.0016})} \\
\rowcolor{oursgray}
LoopVGGT & Euler & U & 82.12\,{\scriptsize (\textcolor{gain}{+0.42})} & 3.5677\,{\scriptsize (\textcolor{gain}{-0.1123})} & 73.35\,{\scriptsize (\textcolor{gain}{+1.99})} & 0.4498\,{\scriptsize (\textcolor{gain}{-0.0040})} & 2.5426\,{\scriptsize (\textcolor{gain}{-0.2277})} & 66.79\,{\scriptsize (\textcolor{gain}{+0.33})} & 0.0687\,{\scriptsize (\textcolor{gain}{-0.0011})} \\
RAW & Euler & N & 81.32\,{\scriptsize (\textcolor{gain}{+0.91})} & 3.5885\,{\scriptsize (\textcolor{gain}{-0.1015})} & 74.35\,{\scriptsize (\textcolor{gain}{+0.94})} & 0.4434\,{\scriptsize (\textcolor{gain}{-0.0049})} & 2.7230\,{\scriptsize (\textcolor{gain}{-0.2703})} & 65.63\,{\scriptsize (\textcolor{loss}{-0.12})} & 0.0694\,{\scriptsize (\textcolor{gain}{-0.0007})} \\
\rowcolor{oursgray}
LoopVGGT & Euler & N & 82.27\,{\scriptsize (\textcolor{gain}{+0.57})} & 3.5711\,{\scriptsize (\textcolor{gain}{-0.1089})} & 73.87\,{\scriptsize (\textcolor{gain}{+2.51})} & 0.4542\,{\scriptsize (\textcolor{loss}{+0.0004})} & 2.5633\,{\scriptsize (\textcolor{gain}{-0.2070})} & 66.99\,{\scriptsize (\textcolor{gain}{+0.53})} & 0.0685\,{\scriptsize (\textcolor{gain}{-0.0013})} \\
\addlinespace[2pt]
RAW & Brownian bridge & U & 80.18\,{\scriptsize (\textcolor{loss}{-0.23})} & 3.6616\,{\scriptsize (\textcolor{gain}{-0.0284})} & 74.16\,{\scriptsize (\textcolor{gain}{+0.75})} & 0.4547\,{\scriptsize (\textcolor{loss}{+0.0064})} & 2.7883\,{\scriptsize (\textcolor{gain}{-0.2050})} & 66.05\,{\scriptsize (\textcolor{gain}{+0.30})} & 0.0687\,{\scriptsize (\textcolor{gain}{-0.0014})} \\
\rowcolor{oursgray}
LoopVGGT & Brownian bridge & U & 81.40\,{\scriptsize (\textcolor{loss}{-0.30})} & 3.6472\,{\scriptsize (\textcolor{gain}{-0.0328})} & 73.23\,{\scriptsize (\textcolor{gain}{+1.87})} & 0.4516\,{\scriptsize (\textcolor{gain}{-0.0022})} & 2.4922\,{\scriptsize (\textcolor{gain}{-0.2781})} & 66.44\,{\scriptsize (\textcolor{loss}{-0.02})} & 0.0688\,{\scriptsize (\textcolor{gain}{-0.0010})} \\
RAW & Brownian bridge & N & 81.64\,{\scriptsize (\textcolor{gain}{+1.23})} & 3.5567\,{\scriptsize (\textcolor{gain}{-0.1333})} & 73.85\,{\scriptsize (\textcolor{gain}{+0.44})} & 0.4488\,{\scriptsize (\textcolor{loss}{+0.0005})} & 2.8046\,{\scriptsize (\textcolor{gain}{-0.1887})} & 65.86\,{\scriptsize (\textcolor{gain}{+0.11})} & 0.0690\,{\scriptsize (\textcolor{gain}{-0.0011})} \\
\rowcolor{oursgray}
LoopVGGT & Brownian bridge & N & 82.81\,{\scriptsize (\textcolor{gain}{+1.11})} & 3.5279\,{\scriptsize (\textcolor{gain}{-0.1521})} & 73.25\,{\scriptsize (\textcolor{gain}{+1.89})} & 0.4547\,{\scriptsize (\textcolor{loss}{+0.0009})} & 2.5588\,{\scriptsize (\textcolor{gain}{-0.2115})} & 66.87\,{\scriptsize (\textcolor{gain}{+0.41})} & 0.0687\,{\scriptsize (\textcolor{gain}{-0.0011})} \\
\addlinespace[2pt]
\midrule
Native (paper) & --- & --- & 80.41 & 3.69 & 73.41 & 0.4483 & 2.9933 & 65.75 & 0.0701 \\
LoopVGGT (paper) & --- & --- & 81.70 & 3.68 & 71.36 & 0.4538 & 2.7703 & 66.46 & 0.0698 \\
\bottomrule\end{tabular}}\end{table*}

\begin{table*}[t]\centering\small
\setlength{\tabcolsep}{4pt}
\caption{\textbf{Camera pose with and without internal looping.} RAW and LoopVGGT changes use their respective published baselines~\cite{liu2026loopvggt}. Green denotes improvement and red degradation. U and N denote uniform and backloaded grids.}
\label{tab:loop_backbone_pose}
\fitmaintable{\begin{tabular}{@{}lllrrrrrrrr@{}}\toprule
Base execution & Sampler & Grid & \multicolumn{2}{c}{HiRoom} & \multicolumn{2}{c}{ETH3D} & \multicolumn{2}{c}{DTU} & \multicolumn{2}{c}{ScanNet++} \\
\cmidrule(lr){4-5}\cmidrule(lr){6-7}\cmidrule(lr){8-9}\cmidrule(lr){10-11}
 & & & AUC@3$\uparrow$ & AUC@30$\uparrow$ & AUC@3$\uparrow$ & AUC@30$\uparrow$ & AUC@3$\uparrow$ & AUC@30$\uparrow$ & AUC@3$\uparrow$ & AUC@30$\uparrow$ \\\midrule
RAW & Euler & U & 67.45\,{\scriptsize (\textcolor{gain}{+0.65})} & 94.88\,{\scriptsize (\textcolor{gain}{+0.10})} & 29.77\,{\scriptsize (\textcolor{loss}{-2.18})} & 85.21\,{\scriptsize (\textcolor{gain}{+0.10})} & 62.45\,{\scriptsize (\textcolor{gain}{+0.09})} & 94.84\,{\scriptsize (\textcolor{gain}{+0.05})} & 54.62\,{\scriptsize (\textcolor{gain}{+0.51})} & 93.55\,{\scriptsize (\textcolor{gain}{+0.06})} \\
\rowcolor{oursgray}
LoopVGGT & Euler & U & 67.33\,{\scriptsize (\textcolor{gain}{+0.39})} & 94.85\,{\scriptsize (\textcolor{gain}{+0.06})} & 29.87\,{\scriptsize (\textcolor{loss}{-2.35})} & 85.92\,{\scriptsize (\textcolor{gain}{+0.12})} & 62.58\,{\scriptsize (\textcolor{gain}{+0.16})} & 94.94\,{\scriptsize (\textcolor{gain}{+0.04})} & 54.71\,{\scriptsize (\textcolor{gain}{+0.56})} & 93.83\,{\scriptsize (\textcolor{gain}{+0.03})} \\
RAW & Euler & N & 67.46\,{\scriptsize (\textcolor{gain}{+0.66})} & 94.89\,{\scriptsize (\textcolor{gain}{+0.11})} & 29.93\,{\scriptsize (\textcolor{loss}{-2.02})} & 85.25\,{\scriptsize (\textcolor{gain}{+0.14})} & 62.40\,{\scriptsize (\textcolor{gain}{+0.04})} & 94.82\,{\scriptsize (\textcolor{gain}{+0.03})} & 54.51\,{\scriptsize (\textcolor{gain}{+0.40})} & 93.54\,{\scriptsize (\textcolor{gain}{+0.05})} \\
\rowcolor{oursgray}
LoopVGGT & Euler & N & 67.28\,{\scriptsize (\textcolor{gain}{+0.34})} & 94.83\,{\scriptsize (\textcolor{gain}{+0.04})} & 29.85\,{\scriptsize (\textcolor{loss}{-2.37})} & 85.92\,{\scriptsize (\textcolor{gain}{+0.12})} & 62.48\,{\scriptsize (\textcolor{gain}{+0.06})} & 94.93\,{\scriptsize (\textcolor{gain}{+0.03})} & 54.67\,{\scriptsize (\textcolor{gain}{+0.52})} & 93.82\,{\scriptsize (\textcolor{gain}{+0.02})} \\
RAW & Brownian bridge & U & 67.34\,{\scriptsize (\textcolor{gain}{+0.54})} & 94.86\,{\scriptsize (\textcolor{gain}{+0.08})} & 29.97\,{\scriptsize (\textcolor{loss}{-1.98})} & 85.24\,{\scriptsize (\textcolor{gain}{+0.13})} & 62.47\,{\scriptsize (\textcolor{gain}{+0.11})} & 94.83\,{\scriptsize (\textcolor{gain}{+0.04})} & 54.58\,{\scriptsize (\textcolor{gain}{+0.47})} & 93.54\,{\scriptsize (\textcolor{gain}{+0.05})} \\
\rowcolor{oursgray}
LoopVGGT & Brownian bridge & U & 67.34\,{\scriptsize (\textcolor{gain}{+0.40})} & 94.85\,{\scriptsize (\textcolor{gain}{+0.06})} & 30.03\,{\scriptsize (\textcolor{loss}{-2.19})} & 85.94\,{\scriptsize (\textcolor{gain}{+0.14})} & 62.53\,{\scriptsize (\textcolor{gain}{+0.11})} & 94.94\,{\scriptsize (\textcolor{gain}{+0.04})} & 54.68\,{\scriptsize (\textcolor{gain}{+0.53})} & 93.82\,{\scriptsize (\textcolor{gain}{+0.02})} \\
RAW & Brownian bridge & N & 67.58\,{\scriptsize (\textcolor{gain}{+0.78})} & 94.91\,{\scriptsize (\textcolor{gain}{+0.13})} & 29.96\,{\scriptsize (\textcolor{loss}{-1.99})} & 85.26\,{\scriptsize (\textcolor{gain}{+0.15})} & 62.44\,{\scriptsize (\textcolor{gain}{+0.08})} & 94.83\,{\scriptsize (\textcolor{gain}{+0.04})} & 54.66\,{\scriptsize (\textcolor{gain}{+0.55})} & 93.55\,{\scriptsize (\textcolor{gain}{+0.06})} \\
\rowcolor{oursgray}
LoopVGGT & Brownian bridge & N & 67.50\,{\scriptsize (\textcolor{gain}{+0.56})} & 94.88\,{\scriptsize (\textcolor{gain}{+0.09})} & 29.86\,{\scriptsize (\textcolor{loss}{-2.36})} & 85.91\,{\scriptsize (\textcolor{gain}{+0.11})} & 62.57\,{\scriptsize (\textcolor{gain}{+0.15})} & 94.94\,{\scriptsize (\textcolor{gain}{+0.04})} & 54.69\,{\scriptsize (\textcolor{gain}{+0.54})} & 93.82\,{\scriptsize (\textcolor{gain}{+0.02})} \\
\midrule
Native (paper) & --- & --- & 66.80 & 94.78 & 31.95 & 85.11 & 62.36 & 94.79 & 54.11 & 93.49 \\
LoopVGGT (paper) & --- & --- & 66.94 & 94.79 & 32.22 & 85.80 & 62.42 & 94.90 & 54.15 & 93.80 \\
\bottomrule\end{tabular}}\end{table*}

\paragraph{Time grids.}
In the original paired sweep, backloading improves F1 for five of seven samplers on HiRoom and two each on ETH3D and ScanNet++ (Fig.~\ref{fig:timepairs}). No sampler improves on all three.
For the paired HiRoom Euler runs, backloading increases F1 from 80.58\% to 81.32\% and reduces distance from 3.6235 to 3.5885\,cm. Brownian bridge gains 1.46 F1 points and SA-Solver loses 1.92 in the single-seed comparison. Across five seeds, the mean changes are $+0.17$ and $-0.92$ points, respectively (Table~\ref{tab:noise_increment_main}).

The preferred grid also depends on the metric. With DDIM on HiRoom, backloading raises F1 from 80.73\% to 82.15\% and reduces distance from 3.6161 to 3.4972\,cm, while AUC@3 falls from 67.56\% to 67.38\%. On DTU, backloading reduces Chamfer distance for all samplers except Brownian bridge. Table~\ref{tab:ddim_budgets} compares five DDIM budgets.

\paragraph{Number of endpoint calls.}
HiRoom F1 peaks at three calls for SA-Solver, four for Euler and DPM-Solver++ 2M, and five for UniPC2 (Fig.~\ref{fig:uniform_budget_review}). With the Brownian bridge, increasing NFE from three to five improves both AUC scores, raises F1 from 80.18\% to 81.16\%, and lowers distance from 3.6616 to 3.5962\,cm (Fig.~\ref{fig:endpoint_budget_brownian}). Euler reaches 81.97\% F1 at four calls in the sweep and 82.74\% at three calls in control D.

On ETH3D, all six samplers in the budget sweep reach their highest F1 at NFE=3. RES2 gives the highest F1, 74.54\%, while Euler at NFE=3 gives the lowest distance, 0.4480\,m. RES2 and DPM-Solver++ 2M attain their lowest distances at NFE=5, and Brownian at NFE=4.

\paragraph{Effect of random increments.}
Table~\ref{tab:noise_increment_main} compares each drift with and without noise on 30 HiRoom scenes. We average noisy runs over five seeds. Noise improves F1 for backloaded Brownian bridge (80.60\% to 81.49\%) and uniform SA-Solver (80.61\% to 81.78\%). It lowers F1 for uniform Brownian bridge (82.25\% to 81.32\%) and backloaded SA-Solver (81.26\% to 80.86\%). Distance follows the same pattern. The variance in Section~\ref{sec:theory} measures the perturbation size. Its effect on accuracy depends on the grid.

\paragraph{Inference cost.}
We timed the first three ten-view HiRoom scenes in lexicographic order on an RTX 6000 Ada (BF16, PyTorch RoPE). With preprocessed images on the GPU, we timed initialization through point assembly. Two warm-ups and five synchronized runs per scene and method gave 15 timings per method. We report median latency and peak allocated memory.

Native Pi3 and three-stage LoopVGGT ($[4,8]$) took 485 and 655\,ms, both at 5.90\,GiB. At NFE=3, direct replacement and uniform body Euler took 2,221 and 2,229\,ms, both at 6.30\,GiB. Euler used $4.6\times$ the native time and 0.40\,GiB more memory.

\subsection{Internal Looping and Endpoint Updates}
We repeat layers $[4,8]$ three times during initialization and at every endpoint call with Euler and Brownian sampling (Tables~\ref{tab:loop_backbone_reconstruction} and~\ref{tab:loop_backbone_pose}). Looping changes both the initial maps and subsequent predictions. We compare against the original paired RAW runs, including the independent HiRoom Euler sweep. We evaluate pose and reconstruction on the same predictions for HiRoom, ETH3D, and ScanNet++. DTU uses a separate 13-scene pose protocol.

On HiRoom, looping improves F1 and distance in all four pairs. Backloaded Brownian raises F1 from 81.64\% to 82.81\% and reduces distance from 3.5567 to 3.5279\,cm. AUC@3 falls in three pairs and ties at the reported precision for uniform Brownian.

On DTU, all four configurations reduce Chamfer distance. Uniform Brownian lowers it from 2.7883 to 2.4922\,mm. All four exceed the published LoopVGGT scores by 0.06--0.16 points in AUC@3 and 0.03--0.04 in AUC@30.

On ETH3D, looping raises AUC@30 but lowers F1 in all four pairs. Only uniform Brownian reduces distance (0.4547 to 0.4516\,m). On ScanNet++, all four pairs gain in F1 and both AUC scores. Distance decreases with backloaded updates and increases slightly with uniform updates.

\section{Discussion}
\paragraph{Reusing pretrained geometric priors.}
In Pi3, we assemble the final cloud from the initial local maps. For two runs with the same initialization, the final poses therefore determine how the assembled clouds differ before evaluation. The later map predictions still matter. They change the 3D positions of the image patches and can influence the next pose prediction.

\paragraph{Image cues and geometric feedback.}
Even without geometric feedback, Pi3 recovers most of the accuracy lost to the injected pose perturbations (Table~\ref{tab:endpoint_response_results}). To test whether Pi3 also uses the geometry, we shift each pose and its local map together by one view while keeping the image order fixed. The predicted rotations change, and mean F1 falls on both datasets. With three Euler calls, the uniform and backloaded grids yield identical first predictions but different second predictions after the first pose update (Table~\ref{tab:iteration_trajectory_results}).

\paragraph{When feedback helps.}
On ETH3D, adding feedback to Euler raises reconstruction F1 and lowers camera AUC@3. F1 measures surface agreement after alignment at a distance threshold of 25\,cm. AUC@3 measures relative rotation and translation-direction errors up to $3^\circ$. The two metrics can thus favor different pose estimates. On HiRoom, the F1 gain is sensitive to camera alignment, and its paired confidence interval includes zero.

With Euler, three calls improve mean F1 over one call on HiRoom, but slightly lower AUC@3. With the Brownian bridge, AUC@3 rises with the call budget (Fig.~\ref{fig:endpoint_budget_brownian}). Pi3 has no explicit training objective for correcting its own intermediate predictions. Based on our experience, we expect that fine-tuning Pi3 on these intermediate predictions could substantially improve reconstruction accuracy, but limited GPU resources prevented us from testing this hypothesis.

\paragraph{Cost of repeated prediction.}
For ten views, native Pi3 takes 0.49\,s. Three Euler calls after initialization bring the total to 2.23\,s. Direct replacement takes about as long, since both methods repeat the predictor.

\section{Conclusion}
We show that pretrained geometry transformers can serve as endpoint predictors for iterative reconstruction by incorporating the current 3D geometry into their positional encodings. This simple modification allows different deterministic and stochastic samplers to reuse the same pretrained model without additional training. In Pi3, changing the first pose update can change the next prediction even when the images stay fixed. In the paired Euler experiments, geometric feedback raises mean reconstruction F1 on HiRoom and ETH3D, while camera AUC@3 falls on ETH3D. These results suggest that the same pretrained predictor can guide different refinement trajectories, with the preferred update rule and budget depending on the task.

{\fontsize{9}{10.5}\selectfont\setlength{\bibsep}{0pt}
}
\onecolumn
\appendix
\pdfbookmark[0]{Supplementary Material}{supplement}
\begingroup
\centering
{\Large\bfseries Supplementary Material\par}
\vspace{8pt}
{\fontsize{14}{17}\selectfont\bfseries \SupplementTitle\par}
\vspace{10pt}
{\SupplementAuthors\par}
\endgroup
\vspace{5pt}
\setlength{\intextsep}{7pt plus 1pt minus 1pt}
\setlength{\abovedisplayskip}{6pt plus 1pt minus 1pt}
\setlength{\belowdisplayskip}{6pt plus 1pt minus 1pt}
\section*{Appendix Overview}
\textbf{How GeoPilot works.}
Appendix~\ref{app:proofs} derives the update identities. Appendix~\ref{app:solvers} gives the seven sampling rules and shows how to count endpoint calls. Appendix~\ref{app:implementation} describes how Pi3 and VGGT use local maps for attention and reconstruction.

\textbf{How we evaluate it.}
Appendix~\ref{app:protocols} describes the benchmarks, pose perturbations, and alignment tests. Appendix~\ref{app:feedback} traces the effect of geometric feedback from one prediction to the next. Appendix~\ref{app:budgets} compares noise settings and call budgets, including a separate DDIM sweep.

\section{Mathematical Analysis}
\label{app:proofs}
\subsection{Pose Endpoint Updates}
\paragraph{Fixed pose endpoint.}
Let $\zeta=\operatorname{Log}(T^{-1}E)$. Since $T^{-1}E=\operatorname{Exp}(\zeta)$,
\begin{align}
(T^+)^{-1}E&=\operatorname{Exp}(-\alpha\zeta)T^{-1}E\\
&=\operatorname{Exp}(-\alpha\zeta)\operatorname{Exp}(\zeta)\\
&=\operatorname{Exp}((1-\alpha)\zeta).
\end{align}
The two exponents commute because both are scalar multiples of the same twist. Taking the logarithm on a common continuous branch gives Proposition~\ref{prop:contraction}. A relative rotation angle below $\pi$ suffices. Repeated steps toward a fixed endpoint multiply the contraction factors. At $\alpha=1$, the update reaches $E$ exactly.

\paragraph{Changing pose endpoints.}
Insert $\overline E^k(\overline E^k)^{-1}$ between $(T^{k+1})^{-1}$ and $\overline E^{k+1}$. Applying the fixed-endpoint product identity to the first factor gives
\begin{equation}
(T^{k+1})^{-1}\overline E^{k+1}
=\operatorname{Exp}((1-\alpha_k)\zeta_k)\operatorname{Exp}(\eta_k).
\end{equation}
Taking a defined logarithm gives Eq.~\eqref{eq:changing}. The product preserves the order of the two transformations. The endpoints in this expression are expressed in the same first-camera reference frame.

\subsection{Local-Map Updates}
For a pixel with finite current and predicted coordinates, optional interpolation gives
\begin{equation}
L^+-\overline L=(1-\alpha)(L-\overline L).
\end{equation}
Direct replacement sets $L^+=\overline L$ even when the pose moves partway to its endpoint. At $\alpha=1$ the two rules agree on jointly valid pixels. If just one input is finite, interpolation keeps that input. If neither is finite, the pixel stays invalid. Direct replacement always copies the endpoint validity mask.

\subsection{Norm Preservation of Rotary Encoding}
\begin{proposition}[Norm-preserving positional increment]
\label{prop:rotary}
If $N_p$ is orthogonal and the added phases are finite, Eq.~\eqref{eq:rotation} preserves the Euclidean norm of each query and key in exact arithmetic. At $\lambda=0$, it reduces to the native positional operator.
\end{proposition}

\begin{proof}
Each finite-phase rotary plane is a $2\times2$ orthogonal matrix. Both the native operator $N_p$ and the added $R_3$ are orthogonal, so
\begin{equation}
\|R_3N_pq\|_2^2=q^\top N_p^\top R_3^\top R_3N_pq=\|q\|_2^2.
\end{equation}
The proof is identical for keys and includes $N_p=I$. Special tokens and invalid patches retain $N_p$. Setting $\lambda=0$ makes $R_3=I$.

\end{proof}
The increment preserves individual norms but changes the relative phases of queries and keys, which can change their dot product.

\subsection{Stochastic-Increment Variance}
With a fixed endpoint $D$, set $e=u-D$. Multiplication by $(1-t)^{-1}$ gives $d(e/(1-t))=S\,dW_t/(1-t)$. Integrating from $t$ to $t+h$ yields Eq.~\eqref{eq:brownian_transition}, since
\begin{equation}
(1-t-h)^2\int_t^{t+h}\frac{ds}{(1-s)^2}
=\frac{h(1-t-h)}{1-t}.
\end{equation}

\section{Sampling Algorithms}
\label{app:solvers}
We give the updates for one camera, suppressing the view index. Camera 1 remains fixed. Each nonterminal interval starts at $t_k$ and ends at $t_{k+1}<1$. Write $\tau_k=-\log(1-t_k)$, $q=\tau_{k+1}-\tau_k$, and $A=1-e^{-q}$. Except for body Euler, the samplers express the current pose $u_k$ and predicted endpoint $D_k$ in the initial chart of Eq.~\eqref{eq:chart}.

\subsection{Deterministic Samplers}
\paragraph{Euler.}
With $h=t_{k+1}-t_k$, the fraction $h/(1-t_k)$ equals $A$. Body Euler applies Eq.~\eqref{eq:update} in the current camera frame. The corresponding fixed-chart step is $u_{k+1}=e^{-q}u_k+A D_k$.

\paragraph{Deterministic DDIM.}
In the initial chart, $u_0=0$. With $a_t=\sin(\pi t/2)$ and $b_t=\cos(\pi t/2)$, deterministic DDIM~\cite{song2021ddim} updates the pose for $t<s<1$ as
\[
 u_s=a_s D_t+b_s (u_t-a_t D_t)/b_t .
\]

\paragraph{RES2.}
For $c=1/2$, we predict $D_c$ at log-time $\tau_k+cq$ and intermediate state $u_c$:
\begin{align}
u_c&=e^{-cq}u_k+(1-e^{-cq})D_k,\\
u_{k+1}&=e^{-q}u_k+A D_k+\frac{1-A/q}{c}(D_c-D_k).
\end{align}
Both calls use the incoming local map. The accepted step uses the map from the intermediate call.

\paragraph{DPM-Solver++ 2M.}
We start with a fixed-chart Euler step. For $k>0$, let $q_-=\tau_k-\tau_{k-1}$. The two most recent endpoints give
\begin{equation}
u_{k+1}=e^{-q}u_k+A\left[D_k+\frac{q}{2q_-}(D_k-D_{k-1})\right].
\end{equation}

\paragraph{UniPC2.}
We integrate the interpolating polynomial through the available endpoint predictions. For a node set $J$, let $r_j=(\tau_j-\tau_k)/q$. The exponential update with rate $a$ is
\begin{equation}
\mathcal U_a(J)=e^{-aq}u_k+\sum_{j\in J}w_j D_j .
\end{equation}
We determine the weights by matching moments for $m=0,\ldots,|J|-1$:
\begin{equation}
\sum_{j\in J}w_j r_j^m=aq\int_0^1 e^{-aq(1-z)}z^m\,dz .
\end{equation}
We predict the next state with $\mathcal U_1(J)$, using $J=\{k-1,k\}$ after the first step and $\{0\}$ at startup. If another update follows, we evaluate $D_{k+1}$ at the predicted state. This single evaluation serves two purposes. It corrects the previous step through $\mathcal U_1(J\cup\{k+1\})$ and supplies $D_{k+1}$ to the next predictor. The terminal call returns the endpoint directly.

\subsection{Stochastic Samplers}
\paragraph{Brownian bridge.}
Holding the endpoint fixed over the interval gives
\begin{equation}
u_{k+1}=e^{-q}u_k+A D_k+
\sqrt{h(1-A)}\,S z_k,
\end{equation}
where $z_k$ is standard Gaussian and $S$ scales translation and rotation separately.

\paragraph{SA-Solver.}
We use the same predictor nodes $J$ as UniPC2 with $a=1+\eta^2$. Integrating the noise term in Eq.~\eqref{eq:sa} gives
\begin{align}
\epsilon_k&=e^{-\tau_{k+1}}\sqrt{1-e^{-2\eta^2q}}\,S z_k,\\
u_{k+1}^{\mathrm{pred}}&=\mathcal U_a(J)+\epsilon_k,\\
u_{k+1}^{\mathrm{corr}}&=\mathcal U_a(\{k,k+1\})+\epsilon_k.
\end{align}
The corrector uses the two endpoints of the interval and reuses the predictor's noise draw. As in UniPC2, we apply the correction when another update follows. We set $\eta=0.5$. Both stochastic samplers use a translation noise scale of 0.01 in normalized units and a rotation noise scale of 0.01 radians. We keep camera 1 fixed.

\subsection{Time Grids and Function Evaluations}
Of $K$ calls, we reserve one for readout. Single-call methods take $K-1$ steps. RES2 uses pairs of calls and takes a first-order step if one update call remains. For $K=3$, RES2 takes one two-stage step, while the other methods take two single-call steps. For $K=1$, all methods return the first endpoint after initialization.

We place the grid over $M$ intervals, counting each update and the final readout interval once. Uniform sampling sets $t_j=j/M$. The backloaded grid in Eq.~\eqref{eq:schedule} halves the fraction of remaining time used by each nonterminal step and assigns the remainder to readout.

\section{Implementation Details}
\label{app:implementation}
\subsection{Initialization and Coordinate Systems}
We initialize from the native reconstruction and retain the initial local maps $L^0$ for final assembly. In the LoopVGGT variant~\cite{liu2026loopvggt}, initialization and every endpoint call repeat layers $[4,8]$ for three stages. We count initialization separately from refinement.

We express each camera-to-world pose relative to the first camera. Body Euler multiplies the current pose on the right by the update. The other solvers work in the initial chart. We order each twist as translation followed by rotation. The $\mathrm{SE}(3)$ exponential applies the translation Jacobian, and the logarithm applies its inverse. When scale alignment is enabled, we scale the endpoint translation before taking the logarithm and leave the current pose unchanged.

\subsection{Geometry Construction and Rotary Encoding}
Each patch contributes the mean of its finite local points. We transform these means to the common frame and take their coordinatewise median as $c_0$. The median distance to $c_0$ gives $s_0$. We fix both quantities at initialization. If all patches are invalid, we set $c_0=0$ and $s_0=1$. We also set the radius to one if it is negligible or nonfinite. Invalid patches and special tokens keep their native positional encoding.

\paragraph{Angular calibration.}
For each valid adjacent-patch edge $e$ at initialization, let $r_e$ be the RMS 3D phase difference across native rotary planes, before applying $m_0$ or $\lambda$. Let $b_e$ be the native 2D phase RMS for the corresponding horizontal or vertical patch step. We set $m_0=\operatorname{median}_e(b_e/r_e)$ over finite positive ratios. Fewer than eight valid edges, degenerate initial geometry, or an invalid multiplier gives $m_0=1$. We keep this median calibration fixed as poses and local maps change.

\subsection{Backbone-Specific Implementation}
\begin{table}[H]
\centering\small
\caption{Geometry supplied to cross-view attention. Both models retain the initial maps for reconstruction.}
\label{tab:adapters}
\setlength{\tabcolsep}{3pt}
\begin{tabular}{@{}lll@{}}\toprule
Model & Local geometry & Feedback maps\\\midrule
Pi3 & Local point head & Updated\\
VGGT & Initial depth and intrinsics & Fixed\\\bottomrule
\end{tabular}
\end{table}

Table~\ref{tab:adapters} shows the two feedback policies. Pi3 caches image encoder features and predicts camera-local points directly. Its odd-indexed decoder blocks mix views, and its even-indexed blocks retain native frame attention (zero-based indexing). Evaluation uses initial confidence.

VGGT caches patch embeddings. We back-project initial depth $d_i^0$ with predicted intrinsics $K_i^0$ at homogeneous pixel $\bar u$:
\begin{equation}
L_i^0(u)=d_i^0(u)(K_i^0)^{-1}\bar u.
\end{equation}
At each call, the current poses transform these fixed maps into the common frame. The placement experiments apply the increment at all eligible global layers or the last two.

\subsection{Sampling and Reconstruction Settings}
Our main Pi3 configuration uses angular calibration, $\lambda=0.05$, direct local-map replacement, and $g_k=1$. We refresh the feedback maps after each accepted update. Both backbones assemble the final cloud as $X_i=T_i^{\rm final}L_i^0$.

\paragraph{Optional endpoint scale alignment.}
In the scale ablation, we align raw local predictions $\widehat L^k$ with the initial maps. We use corresponding finite pixels with both radii above $10^{-8}$ across the scene:
\begin{equation}
g_k=\operatorname{median}_{(i,u)\in\mathcal V_k}
\frac{\|L_{iu}^0\|_2}{\|\widehat L_{iu}^k\|_2}.
\label{eq:scale}
\end{equation}

Here $\mathcal V_k$ denotes the eligible pixels. For an empty set we take $g_k=1$. We write the first-camera-relative prediction as $(R_{E,i}^k,a_{E,i}^k)$. The aligned endpoints are
\begin{equation}
\overline L_i^k=g_k\widehat L_i^k,\qquad
\overline E_i^k=(R_{E,i}^k,g_k a_{E,i}^k).
\label{eq:aligned}
\end{equation}

This operation scales the predicted cloud consistently because $R(g\widehat L)+ga=g(R\widehat L+a)$. The current pose and the initial normalization remain fixed during scale estimation.

\section{Evaluation Protocols}
\label{app:protocols}
\subsection{Datasets and Metrics}
We follow LoopVGGT's Pi3 protocol~\cite{liu2026loopvggt} (Appendix~B). HiRoom uses all 400 images (10--23 per scene), ETH3D all 377 views, and ScanNet++ 100 fixed frames per scene (seed 42). DTU pose evaluation uses seven 49-view scenes and six 64-view scenes. Reconstruction uses 49 views for each of 22 scans. For NRGBD, Sintel, and TUM-Dynamic, we fix the same ten randomly ordered frames per sequence across methods (seed 42).

We average scene AUC at $3^\circ$ and $30^\circ$ over pairwise relative rotation and translation-direction errors. We align camera centers with Umeyama--RANSAC (seed 42). F1 uses 5\,cm on HiRoom and ScanNet++ and 25\,cm on ETH3D, where all finite positive ground-truth depths contribute. DTU Chamfer distance averages accuracy and completeness in millimeters.

\subsection{Pose Perturbations}
We keep the images, initial Pi3 maps, and first camera fixed. For each remaining camera, we multiply its camera-to-world pose on the right by a random rotation or translation. Table~\ref{tab:endpoint_response_results} lists the Gaussian standard deviation per tangent component. The scale $s$ is the median distance of valid initial patch points from their coordinatewise median. We reset the seed to zero for each scene and reuse the same draws at all noise levels. Native returns the original poses. No 3D reruns Pi3 with the increment disabled. Fixed and Current encode the original and perturbed poses, respectively.

We evaluate each view relative to the first camera. For rotation we average the geodesic error in degrees. For translation we fit a single least-squares scale from the native camera centers to the reference centers and reuse it for all variants. We divide the mean center error by the root-mean-square reference distance to the first camera. We exclude the anchor, average within each scene, then weight scenes equally. Ground-truth poses provide the evaluation reference.

\subsection{Geometric State Sensitivity}
After two uniform body-Euler updates we hold the image features fixed and vary the geometry for the final call. Current uses the accepted poses and maps. Initial restores both from initialization. No 3D sets $\lambda=0$. Rotated perturbs the current rotations with Gaussian noise of $5^\circ$ per axis (seed zero), keeping camera 1 fixed. Shifted assigns each image the preceding view's pose and map, wrapping the last view to the first.

We compare each direct pose prediction to Current in its first-camera frame. We average the relative rotation angle and the camera-center displacement divided by $s_0$ over non-anchor views, then over scenes. For reconstruction, each prediction places the same initial maps in the common frame. Applying the terminal Euler update to Current reproduces the saved poses in all 41 scenes. ETH3D F1 changes from 74.45 to 74.50 after this step.

\subsection{Statistical Evaluation}
We draw 50,000 bootstrap samples of scenes with replacement within each dataset (seed 1212). Each draw uses the same scene indices for both methods. We compute the mean paired difference from unrounded scores and take the 2.5th and 97.5th percentiles. These intervals describe variation across scenes. For random increments we separately compute the sample standard deviation of dataset scores over five sampling seeds.

\subsection{Sensitivity of Reconstruction Metrics to Camera Alignment}
We compared two Pi3 runs with the same weights, 400 input images, and uniform body Euler at NFE=3. Both used BF16. The sweep ran on an RTX 5090 with PyTorch 2.9.1 and the control on an RTX 6000 Ada with PyTorch 2.4.0. We evaluated both sets of predictions on the same machine. RANSAC used seed 42 and ten trials. The inlier threshold was the median nearest-camera distance after an initial similarity fit. The final fit used the selected camera centers.

The two HiRoom runs differ by 2.16 F1 points. Three scenes contribute 2.17 points to this gap. The two fits selected different inliers in eight of 30 scenes. In scenes 828763, 828805, and 828766, the predicted rotations differed by less than $0.06^\circ$ on average, but the alignment rotations differed by $3.04^\circ$, $1.06^\circ$, and $1.03^\circ$. We kept the sweep point clouds fixed and applied the control transforms. F1 changed from 59.05 to 88.63, 77.38 to 98.11, and 78.56 to 94.08, respectively. Conversely, applying the sweep transform to the control cloud on scene 828763 lowered F1 from 88.25\% to 59.23\%. On the remaining 27 scenes, mean F1 was 81.57 and 81.56. The benchmark tables use each run's own alignment.

\section{Geometric Feedback and Endpoints}
\label{app:feedback}
\subsection{Geometric Encoding and Calibration}
Which maps should guide the next prediction? We compare two choices in Table~\ref{tab:feedback_encoding_results}. One keeps the initial maps throughout refinement. The other replaces them after each accepted step. Both use the initial maps to assemble the final cloud. Frame attention uses camera-local coordinates and global attention uses the shared frame (Table~\ref{tab:core_geometry_placement}). We also vary rotary strength, angular calibration, and endpoint scale alignment individually.
\begin{table}[H]
\centering\small
\setlength{\tabcolsep}{5pt}
\caption{HiRoom ablations with Pi3, uniform body Euler and three calls after initialization. Each variant changes one setting.}
\label{tab:feedback_encoding_results}
\fitmaintable{\begin{tabular}{@{}lrrr@{}}\toprule
Configuration & AUC@3 & F1 & Dist. (cm)\\\midrule
Default: accepted endpoint maps & 67.42 & 82.74 & 3.4595\\
Fixed initial maps & 67.48 & 80.76 & 3.6457\\
Frame attention only & 51.70 & 75.58 & 3.9747\\
Frame and cross-view attention & 51.21 & 76.15 & 3.9641\\
Cross-view strength $\lambda=0.005$ & 67.23 & 81.70 & 3.5276\\
Cross-view strength $\lambda=0.01$ & 67.18 & 81.60 & 3.5499\\
Cross-view strength $\lambda=0.10$ & 66.48 & 78.40 & 3.7535\\
Angular calibration off & 66.97 & 81.84 & 3.5343\\
Endpoint scale alignment on & 67.29 & 81.67 & 3.5811\\
\bottomrule\end{tabular}}
\end{table}

On HiRoom, updating the maps gives 82.74\% F1 and a distance of 3.4595\,cm. Fixed maps give 80.76\% and 3.6457\,cm. Encoding geometry within frames alone yields 51.70\% AUC@3. Encoding it both within and across frames yields 51.21\%. Cross-view attention alone gives 67.42\%.

At rotary strengths of 0.005 and 0.01, F1 reaches 81.70\% and 81.60\%. It falls to 78.40\% at 0.10. The default strength of 0.05 gives the highest F1 (82.74\%) and lowest distance among the settings tested. Disabling angular calibration lowers F1 by 0.90 points to 81.84\% and raises distance to 3.5343\,cm. Enabling endpoint scale alignment lowers F1 by 1.07 points to 81.67\%.

\subsection{Endpoint Trajectories}
Figure~\ref{fig:endpoint_budget_brownian} compares final scores across runs. Here we track the input poses and predicted endpoints within each Euler run on the same 30 HiRoom scenes. Tables~\ref{tab:iteration_trajectory_results} and~\ref{tab:iteration_trajectory_results_higher} trace both time grids at NFE=3, 4, and 5 with current geometry. At NFE=3 we also test fixed initial geometry and disable the 3D increment in a separate control.
\begin{table}[H]
\centering\small
\setlength{\tabcolsep}{5pt}
\caption{HiRoom at NFE=3 with three geometric inputs. Body Euler on uniform (U) and backloaded (N) grids. State and End report camera AUC (\%) before and after each prediction.}
\label{tab:iteration_trajectory_results}
\fitmaintable{\begin{tabular}{@{}llrrrrrr@{}}\toprule
& & & & \multicolumn{2}{c}{AUC@3} & \multicolumn{2}{c}{AUC@30}\\
Encoding & Grid & NFE & Call & State & End & State & End\\\midrule
Current & N & 3 & 1 & 66.834 & 67.585 & 94.837 & 94.893\\
Current & N & 3 & 2 & 67.294 & 67.589 & 94.872 & 94.903\\
Current & N & 3 & 3 & 67.582 & 67.480 & 94.915 & 94.888\\
\addlinespace[2pt]
Current & U & 3 & 1 & 66.834 & 67.585 & 94.837 & 94.893\\
Current & U & 3 & 2 & 67.504 & 67.360 & 94.903 & 94.870\\
Current & U & 3 & 3 & 67.452 & 67.445 & 94.892 & 94.876\\
\addlinespace[2pt]
Fixed & N & 3 & 1 & 66.834 & 67.585 & 94.837 & 94.893\\
Fixed & N & 3 & 2 & 67.294 & 67.585 & 94.872 & 94.893\\
Fixed & N & 3 & 3 & 67.610 & 67.585 & 94.917 & 94.893\\
\addlinespace[2pt]
Fixed & U & 3 & 1 & 66.834 & 67.585 & 94.837 & 94.893\\
Fixed & U & 3 & 2 & 67.504 & 67.585 & 94.903 & 94.893\\
Fixed & U & 3 & 3 & 67.436 & 67.585 & 94.888 & 94.893\\
\addlinespace[2pt]
No 3D & N & 3 & 1 & 66.834 & 66.834 & 94.837 & 94.837\\
No 3D & N & 3 & 2 & 66.834 & 66.834 & 94.837 & 94.837\\
No 3D & N & 3 & 3 & 66.834 & 66.834 & 94.837 & 94.837\\
\addlinespace[2pt]
No 3D & U & 3 & 1 & 66.834 & 66.834 & 94.837 & 94.837\\
No 3D & U & 3 & 2 & 66.834 & 66.834 & 94.837 & 94.837\\
No 3D & U & 3 & 3 & 66.834 & 66.834 & 94.837 & 94.837\\
\bottomrule\end{tabular}}
\end{table}

\begin{table}[H]
\centering\small
\setlength{\tabcolsep}{5pt}
\caption{HiRoom at NFE=4 and 5 with current geometry. Body Euler on uniform (U) and backloaded (N) grids. State and End report camera AUC (\%) before and after each prediction.}
\label{tab:iteration_trajectory_results_higher}
\fitmaintable{\begin{tabular}{@{}llrrrrrr@{}}\toprule
& & & & \multicolumn{2}{c}{AUC@3} & \multicolumn{2}{c}{AUC@30}\\
Encoding & Grid & NFE & Call & State & End & State & End\\\midrule
\addlinespace[1pt]
Current & N & 4 & 1 & 66.834 & 67.585 & 94.837 & 94.893\\
Current & N & 4 & 2 & 67.048 & 67.500 & 94.844 & 94.893\\
Current & N & 4 & 3 & 67.440 & 67.464 & 94.890 & 94.881\\
Current & N & 4 & 4 & 67.614 & 67.493 & 94.920 & 94.888\\
\addlinespace[1pt]
Current & N & 5 & 1 & 66.834 & 67.585 & 94.837 & 94.893\\
Current & N & 5 & 2 & 67.016 & 67.556 & 94.843 & 94.909\\
Current & N & 5 & 3 & 67.406 & 67.640 & 94.884 & 94.921\\
Current & N & 5 & 4 & 67.536 & 67.496 & 94.912 & 94.896\\
Current & N & 5 & 5 & 67.662 & 67.400 & 94.919 & 94.893\\
\addlinespace[1pt]
Current & U & 4 & 1 & 66.834 & 67.585 & 94.837 & 94.893\\
Current & U & 4 & 2 & 67.464 & 67.506 & 94.891 & 94.905\\
Current & U & 4 & 3 & 67.489 & 67.625 & 94.898 & 94.912\\
Current & U & 4 & 4 & 67.560 & 67.594 & 94.898 & 94.894\\
\addlinespace[1pt]
Current & U & 5 & 1 & 66.834 & 67.585 & 94.837 & 94.893\\
Current & U & 5 & 2 & 67.329 & 67.626 & 94.874 & 94.907\\
Current & U & 5 & 3 & 67.554 & 67.409 & 94.906 & 94.878\\
Current & U & 5 & 4 & 67.426 & 67.501 & 94.883 & 94.884\\
Current & U & 5 & 5 & 67.495 & 67.593 & 94.889 & 94.913\\
\bottomrule\end{tabular}}
\end{table}

\subsection{Pose and Local-Map Contributions}
We save the initial and final poses and maps from a single three-call trajectory for each scene. Pairing each set of poses with each set of maps gives four clouds. We evaluate all four on the same pixels, retaining points that are finite in both maps.
\begin{table}[H]
\centering\footnotesize
\setlength{\tabcolsep}{5pt}
\caption{Four reconstructions from the same Pi3 trajectory per scene (uniform body Euler, NFE=3). F1 is in percent.}
\label{tab:readout_result_grid}
\fitmaintable{\begin{tabular}{@{}llrrrr@{}}\toprule
& & \multicolumn{2}{c}{HiRoom} & \multicolumn{2}{c}{ETH3D}\\
Poses & Maps & F1 & Dist.\ (cm) & F1 & Dist.\ (m)\\\midrule
Initial & Initial & 81.21 & 3.5516 & 73.33 & 0.4532\\
Initial & Final & 80.74 & 3.5991 & 73.40 & 0.4526\\
Final & Initial & 81.70 & 3.5505 & 74.52 & 0.4505\\
Final & Final & 81.19 & 3.5910 & 75.29 & 0.4452\\
\bottomrule\end{tabular}}
\end{table}

With initial maps, refined poses raise F1 on both datasets. With refined poses, initial maps give higher F1 on HiRoom (81.70 versus 81.19), while final maps give higher F1 on ETH3D (75.29 versus 74.52). The final-pose, initial-map combination scores 81.70 and 74.52 in this run and 82.74 and 74.28 in control D.

\subsection{Variation Across Scenes}
Table~\ref{tab:paired_uncertainty_results} compares current-state Euler (D) with no geometric feedback (B), direct replacement (C), and fixed initial encoding (E). Each contrast uses the paired runs in Table~\ref{tab:pi3_core_design}.
\begin{table}[H]
\centering\footnotesize\renewcommand{\arraystretch}{1.00}
\setlength{\tabcolsep}{5pt}
\caption{Paired scene differences and 95\% bootstrap intervals. AUC and F1 differences are in points. Negative distance differences favor D (cm on HiRoom, m on ETH3D).}
\label{tab:paired_uncertainty_results}
\fitmaintable{\begin{tabular}{@{}llrrr@{}}\toprule
Dataset & Contrast & AUC@3 & F1 & Distance\\\midrule
HiRoom & D$-$B & $+0.85$ & $+1.53$ & $-0.0948$\\
 & & $[-0.07,+1.95]$ & $[-0.52,+3.74]$ & $[-0.2655,+0.0717]$\\[1pt]
HiRoom & D$-$C & $-0.26$ & $+0.83$ & $-0.0855$\\
 & & $[-0.62,+0.06]$ & $[-0.75,+2.65]$ & $[-0.2428,+0.0365]$\\[1pt]
HiRoom & D$-$E & $-0.12$ & $+1.06$ & $-0.0992$\\
 & & $[-0.44,+0.17]$ & $[-0.49,+2.89]$ & $[-0.2378,+0.0090]$\\[1pt]
\midrule
ETH3D & D$-$B & $-1.88$ & $+1.57$ & $-0.0133$\\
 & & $[-3.68,-0.25]$ & $[+0.25,+3.03]$ & $[-0.0377,+0.0070]$\\[1pt]
ETH3D & D$-$C & $+0.07$ & $-0.08$ & $-0.0083$\\
 & & $[-0.06,+0.20]$ & $[-0.69,+0.56]$ & $[-0.0244,+0.0018]$\\[1pt]
ETH3D & D$-$E & $+0.02$ & $+0.21$ & $-0.0099$\\
 & & $[-0.13,+0.17]$ & $[-0.06,+0.45]$ & $[-0.0261,-0.0004]$\\[1pt]
\bottomrule\end{tabular}}
\end{table}

All three HiRoom F1 intervals include zero. On ETH3D, current geometry improves mean F1 over no feedback but reduces AUC@3. Relative to fixed encoding, current geometry lowers ETH3D distance by 0.0099\,m, while the F1 interval includes zero.

\section{Additional Sampling Experiments}
\label{app:budgets}
\subsection{Effects of Random Increments}
Table~\ref{tab:noise_coordinate_results} reports camera AUC for the runs in Table~\ref{tab:noise_increment_main}. We vary the random increment and keep the drift fixed in the initial chart, with $\eta=0.5$ for SA-Solver. We use all 30 HiRoom scenes (400 images) and seeds 0--4 for noisy runs. On the uniform grid, noise raises Brownian AUC@3 from 67.31\% to 67.47\% and lowers SA-Solver AUC@3 from 67.49\% to 67.37\%.

\noindent\begin{minipage}{\linewidth}
\vspace{0pt}
\centering\footnotesize\renewcommand{\arraystretch}{0.94}
\captionof{table}{HiRoom camera AUC (\%) at NFE=3 on uniform (U) and backloaded (N) grids. On gives the mean and sample standard deviation over five seeds.}
\label{tab:noise_coordinate_results}
\setlength{\tabcolsep}{3pt}
\begin{tabular}{@{}lllrr@{}}\toprule
Sampler & Grid & Noise & AUC@3 & AUC@30\\\midrule
Brownian & U & Off & 67.31 & 94.87\\
Brownian & U & On & $67.47\pm0.15$ & $94.89\pm0.03$\\
Brownian & N & Off & 67.59 & 94.91\\
Brownian & N & On & $67.51\pm0.12$ & $94.90\pm0.03$\\
SA-Solver & U & Off & 67.49 & 94.89\\
SA-Solver & U & On & $67.37\pm0.09$ & $94.88\pm0.01$\\
SA-Solver & N & Off & 67.48 & 94.89\\
SA-Solver & N & On & $67.48\pm0.16$ & $94.89\pm0.03$\\
\bottomrule\end{tabular}

\end{minipage}
\par
\subsection{Effect of the Number of Endpoint Evaluations}
Tables~\ref{tab:uniform_budget_hiroom} and~\ref{tab:uniform_budget_eth3d} use one fixed seed on uniform grids. Euler uses body coordinates and the other samplers use the initial chart. In Fig.~\ref{fig:endpoint_budget_brownian}, the Brownian bridge uses four updates at $t=0,0.2,0.4,0.6$ and reads out the final poses at $t=0.8$. All six samplers peak at NFE=3 in ETH3D F1.

\noindent
\begin{minipage}[t]{.477\linewidth}
\vspace{0pt}
\centering\small
\setlength{\tabcolsep}{2pt}
\renewcommand{\arraystretch}{0.91}
\captionof{table}{Uniform NFE=2--5 on HiRoom. All rows come from the original sweep. The separate Euler control at NFE=3 (Table~\ref{tab:pi3_core_design}, D) gives 82.74\% and 3.4595\,cm.}
\label{tab:uniform_budget_hiroom}
\resizebox{\linewidth}{!}{\begin{tabular}{@{}llrrrrr@{}}\toprule
Sampler & NFE & AUC@3 & AUC@30 & F1 & Dist. (cm) & Steps\\\midrule
Euler (body) & 2 & 67.39 & 94.88 & 81.65 & 3.5589 & 1\\
Euler (body) & 3 & 67.45 & 94.88 & 80.58 & 3.6235 & 2\\
Euler (body) & 4 & 67.60 & 94.89 & 81.97 & 3.5191 & 3\\
Euler (body) & 5 & 67.57 & 94.91 & 81.58 & 3.5560 & 4\\
\addlinespace[2pt]
RES2 & 2 & 67.55 & 94.90 & 81.37 & 3.5778 & 1\\
RES2 & 3 & 67.43 & 94.87 & 80.38 & 3.6583 & 1\\
RES2 & 4 & 67.47 & 94.89 & 81.47 & 3.5712 & 2\\
RES2 & 5 & 67.47 & 94.91 & 80.94 & 3.6148 & 2\\
\addlinespace[2pt]
UniPC2 & 2 & 67.55 & 94.90 & 81.37 & 3.5778 & 1\\
UniPC2 & 3 & 67.42 & 94.85 & 81.48 & 3.5601 & 2\\
UniPC2 & 4 & 67.34 & 94.88 & 81.30 & 3.5597 & 3\\
UniPC2 & 5 & 67.40 & 94.89 & 82.33 & 3.4873 & 4\\
\addlinespace[2pt]
DPM-Solver++ 2M & 2 & 67.55 & 94.90 & 81.37 & 3.5778 & 1\\
DPM-Solver++ 2M & 3 & 67.67 & 94.91 & 81.42 & 3.5808 & 2\\
DPM-Solver++ 2M & 4 & 67.65 & 94.91 & 82.04 & 3.5142 & 3\\
DPM-Solver++ 2M & 5 & 67.36 & 94.88 & 80.97 & 3.6033 & 4\\
\addlinespace[2pt]
SA-Solver & 2 & 67.27 & 94.88 & 82.08 & 3.5226 & 1\\
SA-Solver & 3 & 67.34 & 94.86 & 82.40 & 3.5066 & 2\\
SA-Solver & 4 & 67.62 & 94.90 & 80.95 & 3.6081 & 3\\
SA-Solver & 5 & 67.63 & 94.90 & 80.95 & 3.6148 & 4\\
\addlinespace[2pt]
Brownian bridge & 2 & 67.27 & 94.86 & 81.18 & 3.6008 & 1\\
Brownian bridge & 3 & 67.34 & 94.86 & 80.18 & 3.6616 & 2\\
Brownian bridge & 4 & 67.45 & 94.87 & 80.56 & 3.6348 & 3\\
Brownian bridge & 5 & 67.59 & 94.91 & 81.16 & 3.5962 & 4\\
\bottomrule\end{tabular}}

\end{minipage}\hfill
\begin{minipage}[t]{.477\linewidth}
\vspace{0pt}
\centering\small
\setlength{\tabcolsep}{2pt}
\renewcommand{\arraystretch}{0.91}
\captionof{table}{Uniform NFE=2--5 on ETH3D. Each row covers 11 scenes. NFE includes internal stages and the final readout, excluding initialization.}
\label{tab:uniform_budget_eth3d}
\resizebox{\linewidth}{!}{\begin{tabular}{@{}llrrrrr@{}}\toprule
Sampler & NFE & AUC@3 & AUC@30 & F1 & Dist. (m)\phantom{c} & Steps\\\midrule
Euler (body) & 2 & 30.04 & 85.28 & 74.23 & 0.4546 & 1\\
Euler (body) & 3 & 29.77 & 85.21 & 74.29 & 0.4480 & 2\\
Euler (body) & 4 & 29.87 & 85.25 & 73.91 & 0.4481 & 3\\
Euler (body) & 5 & 29.92 & 85.25 & 74.18 & 0.4559 & 4\\
\addlinespace[2pt]
RES2 & 2 & 29.92 & 85.21 & 74.02 & 0.4553 & 1\\
RES2 & 3 & 29.74 & 85.19 & 74.54 & 0.4559 & 1\\
RES2 & 4 & 29.94 & 85.25 & 74.04 & 0.4583 & 2\\
RES2 & 5 & 29.88 & 85.20 & 74.15 & 0.4481 & 2\\
\addlinespace[2pt]
UniPC2 & 2 & 29.92 & 85.21 & 74.01 & 0.4518 & 1\\
UniPC2 & 3 & 29.80 & 85.21 & 74.19 & 0.4553 & 2\\
UniPC2 & 4 & 29.98 & 85.26 & 73.81 & 0.4529 & 3\\
UniPC2 & 5 & 29.88 & 85.20 & 74.05 & 0.4560 & 4\\
\addlinespace[2pt]
DPM-Solver++ 2M & 2 & 29.92 & 85.21 & 74.06 & 0.4546 & 1\\
DPM-Solver++ 2M & 3 & 29.74 & 85.19 & 74.23 & 0.4517 & 2\\
DPM-Solver++ 2M & 4 & 29.94 & 85.25 & 74.00 & 0.4578 & 3\\
DPM-Solver++ 2M & 5 & 29.86 & 85.24 & 74.07 & 0.4511 & 4\\
\addlinespace[2pt]
SA-Solver & 2 & 29.96 & 85.22 & 73.99 & 0.4524 & 1\\
SA-Solver & 3 & 29.83 & 85.17 & 74.17 & 0.4508 & 2\\
SA-Solver & 4 & 29.94 & 85.25 & 74.06 & 0.4550 & 3\\
SA-Solver & 5 & 29.99 & 85.25 & 74.07 & 0.4560 & 4\\
\addlinespace[2pt]
Brownian bridge & 2 & 29.83 & 85.22 & 73.83 & 0.4568 & 1\\
Brownian bridge & 3 & 29.97 & 85.24 & 74.16 & 0.4547 & 2\\
Brownian bridge & 4 & 29.84 & 85.26 & 74.08 & 0.4543 & 3\\
Brownian bridge & 5 & 29.86 & 85.25 & 73.96 & 0.4574 & 4\\
\bottomrule\end{tabular}}

\end{minipage}

\subsection{DDIM on HiRoom}
We compare uniform and backloaded DDIM updates at five budgets. Loop-Pi3 repeats layers $[4,8]$ with $K=3$ during initialization and every endpoint call. Equal NFE therefore gives Loop-Pi3 more computation.
\par\begingroup\centering
\captionof{table}{DDIM on 30 HiRoom scenes. AUC and F1 in \%, distance in cm.}
\label{tab:ddim_budgets}
\small\setlength{\tabcolsep}{5pt}\renewcommand{\arraystretch}{0.96}
\begin{tabular}{llrrrrrrrr}\toprule
 & & \multicolumn{4}{c}{Uniform} & \multicolumn{4}{c}{Backloaded}\\
\cmidrule(lr){3-6}\cmidrule(lr){7-10}
Model & NFE & AUC@3 & AUC@30 & F1 & Dist. & AUC@3 & AUC@30 & F1 & Dist.\\\midrule
Pi3 & 3 & 67.56 & 94.88 & 80.73 & 3.6161 & 67.38 & 94.89 & 82.15 & 3.4972 \\
 & 5 & 67.23 & 94.88 & 80.70 & 3.6220 & 67.53 & 94.90 & 81.89 & 3.5263 \\
 & 10 & 67.38 & 94.88 & 81.44 & 3.5567 & 67.28 & 94.85 & 81.95 & 3.5148 \\
 & 15 & 67.26 & 94.86 & 81.86 & 3.5240 & 67.40 & 94.88 & 80.25 & 3.6609 \\
 & 20 & 67.62 & 94.91 & 81.06 & 3.5980 & 67.58 & 94.91 & 81.83 & 3.5651 \\
\midrule
Loop-Pi3 & 3 & 67.45 & 94.90 & 82.13 & 3.5837 & 67.58 & 94.89 & 81.72 & 3.6226 \\
 & 5 & 67.37 & 94.88 & 81.18 & 3.6568 & 67.31 & 94.86 & 81.90 & 3.5677 \\
 & 10 & 67.33 & 94.88 & 82.16 & 3.5813 & 67.46 & 94.88 & 81.92 & 3.5915 \\
 & 15 & 67.36 & 94.86 & 82.62 & 3.5499 & 67.37 & 94.87 & 82.40 & 3.5635 \\
 & 20 & 67.26 & 94.83 & 81.65 & 3.5946 & 67.43 & 94.86 & 81.26 & 3.6356 \\
\bottomrule\end{tabular}
\par\endgroup\smallskip
With native Pi3, backloading improves F1 and distance at four of five budgets. At NFE=15, F1 instead drops from 81.86\% to 80.25\%. Loop-Pi3 reaches its highest F1 (82.62\%) with 15 calls on the uniform grid. Native Pi3 achieves the lowest distance (3.4972\,cm) with three calls on the backloaded grid.

\end{document}